\pdfoutput=1

\documentclass[10pt,twocolumn,letterpaper]{article}

\usepackage[pagenumbers]{cvpr} %

\usepackage{cuted} %
\usepackage{multirow} %

\usepackage{currfile} %

\usepackage{caption} %

\definecolor{cvprblue}{rgb}{0.21,0.49,0.74}
\usepackage[pagebackref,breaklinks,colorlinks,allcolors=cvprblue]{hyperref}
\usepackage[normalem]{ulem}
\def\confName{}
\def\confYear{}

\title{TLK-Edit: Efficient Ultra-Resolution Video Editing Beyond Training Resolution}

\author{\normalsize\begin{tabular}[t]{c}
Ziyang Mai$^{1*}$\quad
Yijun Li$^{2\dagger}$\quad
Yifan Gong$^{2}$\quad
Soo Ye Kim$^{2}$\quad
Chongjian Ge$^{2}$\\
Weifeng Chen$^{2}$\quad
Yuqian Zhou$^{2}$\quad
Yan Kang$^{2}$\quad
Zhe Lin$^{2}$\quad
Yu-Wing Tai$^{1\ddagger}$\\[6pt]
{\small $^{1}$Dartmouth College\qquad
$^{2}$Adobe Research}
\end{tabular}}

\makeatletter
\patchcmd{\@maketitle}{\vspace*{12pt}}{\vspace*{-16pt}}{}{\PackageWarningNoLine{main}{maketitle spacing patch failed}}
\patchcmd{\@maketitle}{\vspace*{24pt}}{\vspace*{18pt}}{}{\PackageWarningNoLine{main}{maketitle spacing patch failed}}
\patchcmd{\@maketitle}{\vskip .375in}{\vspace*{-4pt}}{}{\PackageWarningNoLine{main}{maketitle spacing patch failed}}
\patchcmd{\abstract}{\vspace*{12pt}}{\vspace*{10pt}}{}{\PackageWarningNoLine{main}{maketitle spacing patch failed}}
\makeatother

\begin{document}

\newcommand{\ziyang}[1]{#1}

\newcommand{\colorsout}[1]{%
  \bgroup
  \markoverwith{\textcolor{#1}{\rule[.5ex]{2pt}{.4pt}}}%
  \ULon
}

\maketitle
{\renewcommand{\thefootnote}{}\footnotetext{\raggedright\hspace{-1.8em}$^{*}$Work done during an internship at Adobe.\quad $^{\dagger}$Project lead.\quad $^{\ddagger}$Corresponding author.}}
\begin{strip}
  \centering
  \includegraphics[width=\textwidth]{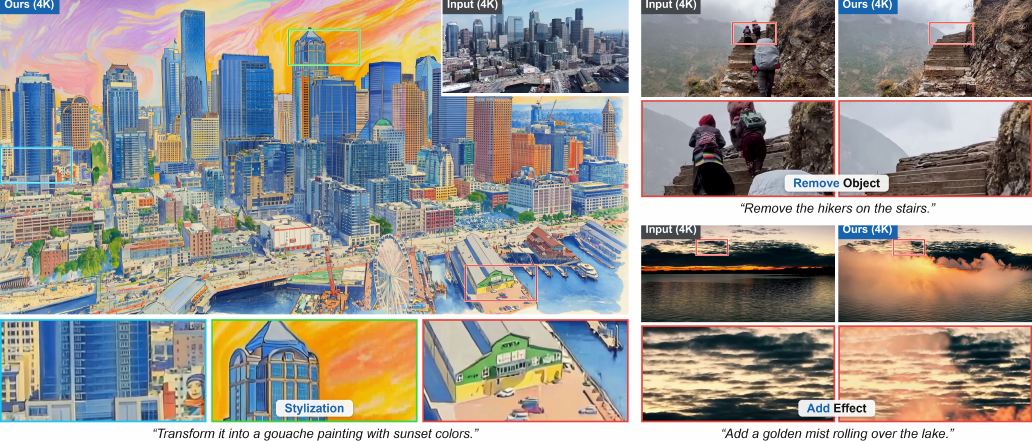}\\[4pt]
  \includegraphics[width=\textwidth]{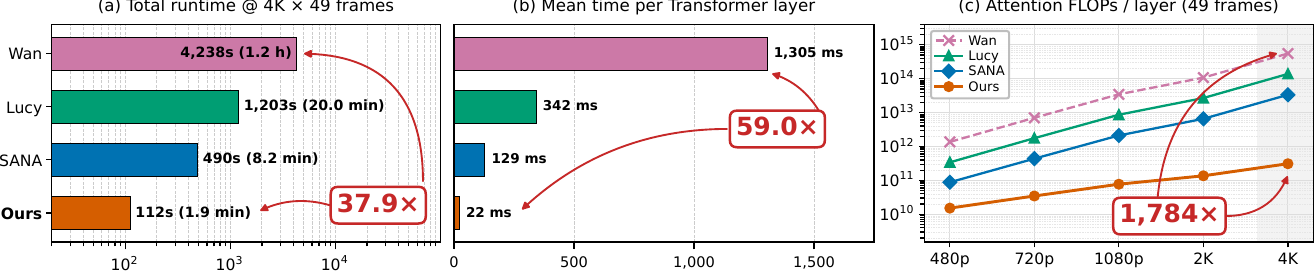}\\
  \vspace{-0.1in}
  \captionsetup{hypcap=false}
\captionof{figure}{\textbf{Native 4K video editing and efficiency.}
Top: Editing results at 4K ($2160\times3840$), covering global, local, and semi-global edits.
Bottom: Efficiency comparison among four $\sim$5B models.
(a)~End-to-end runtime for a 49-frame 4K video, including VAE encoding, Transformer inference, and decoding. Our runtime includes both inference passes and low-resolution source encoding.
(b)~Mean time per Transformer layer for one conditional 4K forward pass.
(c)~Average attention FLOPs per layer across video resolutions.
All results were obtained using a single B200 GPU with 50 denoising steps.}
  \captionsetup{hypcap=true}
  \vspace{-0.1in}
  \label{fig:teaser}%
\end{strip}

\begin{abstract}
Instruction-based video editing remains difficult to scale beyond training resolutions.
High-resolution paired editing data are scarce, while directly applying existing editors to 4K videos incurs substantial computation and can degrade editing quality.
We introduce \textbf{TLK-Edit}, a video editor that transfers editing capabilities learned at conventional resolutions to native 4K videos.
Our design combines \textbf{resolution-consistent local interactions} with \textbf{low-resolution editing guidance} to support transfer beyond the training resolution.
Built on a predominantly linear-attention diffusion transformer, TLK-Edit introduces a \textbf{Transferable Locality Kernel (TLK).}
TLK constrains interactions within the target and with its aligned source to fixed spatiotemporal neighborhoods, keeping the per-token interaction range and attention cost constant across resolutions.
To coordinate changes across the video, a shared-weight, two-pass procedure first generates a low-resolution edited preview and then uses it as global guidance for full-resolution editing.
Trained only on 540p and 1080p editing pairs, TLK-Edit outperforms existing editors in editing quality on our native 4K benchmark, TLK-4K Bench.
On a single NVIDIA B200 GPU, TLK-Edit edits a 49-frame 4K video in \textbf{111.87 seconds}, achieving a \textbf{37.9$\times$ speedup} over the full-attention Wan 2.2-5B baseline.
Project page: \url{https://ziyang1106.github.io/TLK-Edit/}.
\end{abstract}
    
\section{Introduction}
\label{sec:intro}
Instruction-based video editing enables flexible manipulation of visual content through natural-language instructions while preserving the spatial structure and temporal coherence of source videos~\cite{brooks2023instructpix2pix,cheng2024consistent,zi2025senorita,wu2025insvie,bai2026scaling,ju2026editverse}.
Despite recent progress, existing editors~\cite{lin2026kiwiedit,decart2025lucyedit,shao2026liveditor,jiang2025vace,zhang2025region,bai2026scaling} are typically trained at 1080p or below, since high-resolution paired training data remain scarce~\cite{xue2025ultravideo}.
Native 4K editing, where preserving fine-grained details is important, therefore follows one of two routes.
Editing at a lower resolution followed by video super-resolution~\cite{zhuang2026flashvsr,wang2025seedvr,zhou2024upscaleavideo,xie2025star} is computationally manageable, but cannot faithfully reconstruct the details of the original source.
Direct native-resolution editing can retain these details, yet existing editors either incur prohibitive computation or exhibit degraded editing behavior at 4K.
This motivates an efficient editor that transfers editing behavior learned from conventional-resolution paired data to native high-resolution videos.

Existing editors do not transfer well to higher resolutions, largely because they rely on global interactions.
As resolution increases, each token interacts with more tokens at larger positional offsets~\cite{su2024roformer}, which exceed the ranges encountered during training~\cite{he2024scalecrafter,zhao2025riflex}.
In contrast, fixed spatiotemporal neighborhoods~\cite{hassani2023nat,zhuang2026flashvsr} preserve the local interaction range across resolutions, keeping each token within its training range.
Such locality suits source-conditioned editing, because source and target videos are spatially aligned. A target region can often obtain its appearance details from the corresponding source neighborhood.
Applying this locality to both target tokens and their aligned high-resolution source allows the editor to directly access native-resolution details without expanding its learned interaction range.
This differs from coarse-to-fine generation~\cite{mai2026atlasvid} and video super-resolution~\cite{zhuang2026flashvsr}, which reconstruct fine details from lower-resolution inputs.
However, at 4K, local interactions alone cannot coordinate edits across distant regions, such as removing a large object or changing the style of an entire scene.
An edit at a lower resolution seen during training can provide this global coordination.
This motivates combining \textbf{resolution-consistent local interactions} with \textbf{low-resolution editing guidance} to support transfer beyond the training resolution.

To this end, we propose \textbf{TLK-Edit}.
It builds on SANA-Video~2~\cite{chen2026sanavideo2,chen2026sanavideo,xie2025sana}, a diffusion transformer with predominantly linear attention.
The remaining softmax attention blocks, however, incur quadratic costs, and all attention blocks rely on global interactions.
We therefore introduce the \textbf{Transferable Locality Kernel (TLK)}, which restricts interactions within the denoising target and with its aligned high-resolution source to fixed spatiotemporal neighborhoods.
This preserves the learned local interaction range while making each attention block scale linearly with the number of tokens.
To provide global guidance, we adopt a shared-weight, two-pass procedure.
The model first generates a low-resolution edited preview.
This step runs at a resolution seen during training, and can therefore coordinate edits across distant regions.
The model then edits the original video at native resolution, using the preview for global guidance and the source for local detail.
Together, these designs enable efficient editing across resolutions while preserving native-resolution details, as demonstrated by our diverse 4K editing results in \cref{fig:teaser}.

To address the absence of editing benchmarks beyond 720p, we introduce \textbf{TLK-4K Bench}, a native 4K benchmark on UltraVideo~\cite{xue2025ultravideo} and Inter4k~\cite{stergiou2022adapool} clips, covering six edit types.
Trained exclusively on paired editing data at conventional resolution 540p and 1080p, TLK-Edit achieves the highest average editing score on TLK-4K Bench.
It outperforms both existing editors run at 4K and low-resolution editing followed by super-resolution, and preserves source detail better than the super-resolution route.
It also achieves a \textbf{37.9$\times$ speedup} over the full-attention Wan 2.2-5B baseline when editing a 49-frame 4K video on a single NVIDIA B200 GPU.
At conventional resolution, TLK-Edit remains a competitive editor on EditVerseBench~\cite{ju2026editverse}.

Our main contributions are summarized as follows:
\begin{itemize}
    \item We propose \textbf{TLK-Edit}, a video editing framework that transfers editing capabilities learned at conventional resolutions to native 4K without 4K paired supervision.
    \item We introduce \textbf{Transferable Locality Kernel}, which constrains interactions within the target and with its aligned source to fixed neighborhoods, preserving local interaction ranges across resolutions with linear complexity.
    \item We develop a shared-weight, two-pass editing procedure that uses a low-resolution edited preview as global guidance for native-resolution editing, enabling coherent 4K editing across distant regions.
\end{itemize}

\section{Related Work}
\label{sec:related}

\noindent\textbf{Instruction-based video editing.}
Early text-driven video editing methods adapt pretrained diffusion models to a given video through one-shot tuning~\cite{wu2023tuneavideo}, attention or feature propagation~\cite{qi2023fatezero,geyer2024tokenflow}, and edited-frame propagation~\cite{ku2024anyv2v}. More recent feed-forward editors learn from source videos, editing instructions, and target videos. Starting from video extensions of image instruction tuning~\cite{brooks2023instructpix2pix,cheng2024consistent}, these approaches increasingly leverage synthetic editing pairs produced by specialized models~\cite{zi2025senorita,wu2025insvie}, keyframe propagation~\cite{huang2026ffp}, or video generation pipelines~\cite{bai2026scaling,jiang2025vace}. Source information can be incorporated through channel concatenation~\cite{cheng2024consistent,decart2025lucyedit}, token concatenation~\cite{ju2026editverse}, or separate conditioning branches~\cite{jiang2025vace}, each with different computational and modeling trade-offs~\cite{ju2025fulldit}. 
Recent editors~\cite{bai2026scaling,lin2026kiwiedit,zhang2025region,shao2026liveditor} further improve editing quality with larger training corpora.
Despite rapid progress, available paired editing corpora do not provide native 4K supervision at scale.
For example, recent corpora~\cite{bai2026scaling,huang2026ffp} contain 720p videos.
Existing editors are therefore typically trained at 1080p or below.
Our work is also trained at conventional resolutions, but transfers the learned editing to native 4K videos.

\noindent\textbf{High-resolution video generation.}
High-resolution video generation can be pursued through direct training at high resolution~\cite{wan2025wan,kong2024hunyuanvideo} or through coarse-to-fine pipelines that first establish global content at a lower resolution and subsequently refine local details~\cite{ho2022imagen,zhang2026flashvideo,mai2026atlasvid}. The former incurs substantial data and compute requirements~\cite{xue2025ultravideo}, while the latter reduces the burden of global high-resolution synthesis. Among the latter, AtlasVid~\cite{mai2026atlasvid} guides a high-resolution local branch with a low-resolution global proxy, synthesizing all fine detail. A related strategy for editing is to edit a downsampled video and then apply video super-resolution~\cite{zhuang2026flashvsr,wang2025seedvr,zhou2024upscaleavideo,xie2025star}. When refinement depends primarily on the low-resolution edited result, however, fine details already present in the original high-resolution source must be reconstructed rather than directly reused. Recent high-resolution editing systems also employ spatially selective conditioning or refinement, including mask-guided editing in EditCtrl~\cite{litman2026editctrl} and high-resolution refinement in SkyReels-V4~\cite{chen2026skyreels}. The masks they rely on, however, cannot delimit an edit that changes the entire frame. Inside the mask, fine details are synthesized rather than reused from the source. TLK-Edit takes a complementary approach: it accesses the original source at native resolution throughout the frame, while using a low-resolution edited preview to communicate the global transformation.

\noindent\textbf{Efficient and resolution-generalizable attention.}
The quadratic cost of full spatiotemporal attention motivates sparse and windowed attention~\cite{zhang2025sliding,li2025radial,xi2025sparse}, as well as linear and hybrid attention architectures~\cite{yang2024gated,chen2026sanavideo,chen2026sanavideo2}.
Although region-aware editing and caching~\cite{litman2026editctrl,wu2026yose,liu2026heterogeneous} can reduce redundant computation, they save little when an edit changes the entire frame.
Reducing cost alone, however, does not guarantee generalization to resolutions unseen during training, where generation is known to degrade~\cite{he2024scalecrafter,zhao2025riflex}.
Neighborhood attention~\cite{hassani2023nat} restricts each token to its nearest neighbors.
FlashVSR~\cite{zhuang2026flashvsr} demonstrates that such local neighborhoods can mitigate the mismatch between training and test resolutions in video super-resolution.
Instruction-based editing presents an additional challenge: source-aligned details must be preserved locally, yet these neighborhoods contain no high-resolution source.
In contrast, our TLK constrains interactions within the target and with its aligned high-resolution source to fixed neighborhoods.

\begin{figure*}[t]
  \centering
  \includegraphics[width=\linewidth]{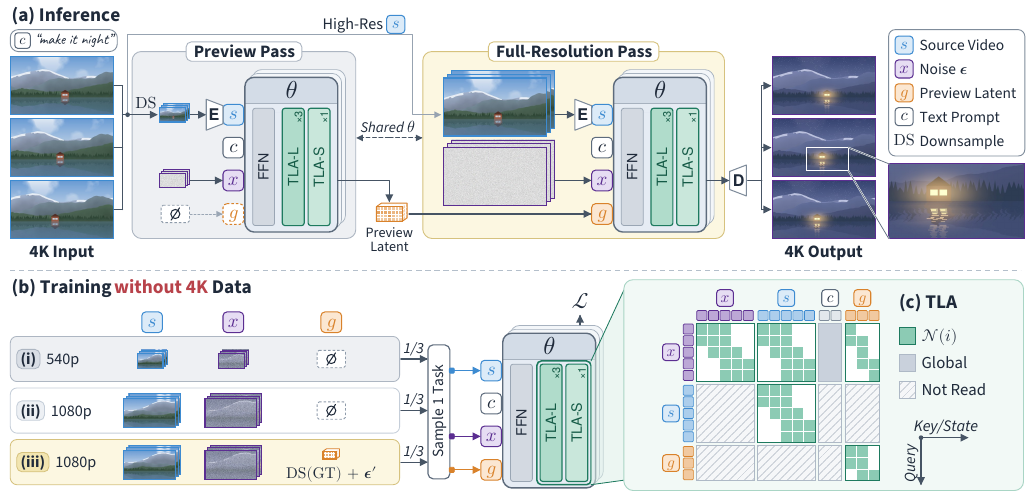}\\
  \vspace{-0.1in}
  \caption{\textbf{One model edits 4K videos in two passes without 4K training pairs.}
  (a)~The preview pass edits a downsampled source without guidance. The full-resolution pass edits the source $s$ with preview latent $g$ as guidance. \textbf{T}ransferable \textbf{L}ocality \textbf{A}ttention applies TLK to both linear (TLA-L) and softmax (TLA-S) attention.
  (b)~Training mixes three tasks equally: editing at 540p, editing at 1080p, and guided editing at 1080p with downsampled noisy Ground Truth.
  (c)~In TLA, each query reads only the keys inside its TLK neighborhood $\mathcal{N}(i)$.}
  \label{fig:method}
\end{figure*}

\section{Method}
\label{sec:method}

Given a 4K source video and an editing instruction, our goal is to edit the video at its native resolution with high fidelity and low computational cost.
To this end, we propose TLK-Edit, a two-pass editor built on a linear-attention video model.

\subsection{Preliminaries}
\label{sec:prelim}

We build on SANA-Video~2.0, a video diffusion transformer with linear and softmax attention blocks. %
Both compute the output of query $i$ as a weighted sum of values, $\mathbf{o}_i=\sum_{j\in\mathcal{A}(i)}w_{ij}\mathbf{v}_j$.
Here $\mathcal{A}(i)$ is the set of visible tokens, which is all tokens in the pretrained model.
The two differ in what a query reads.
In softmax attention, $w_{ij}=\operatorname{softmax}_j(\tilde{\mathbf{k}}_j^{\top}\tilde{\mathbf{q}}_i)$ is normalized over the keys for each query, so every query reads its keys one by one.
In linear attention, $w_{ij}=\tilde{\mathbf{k}}_j^{\top}\tilde{\mathbf{q}}_i$ is linear in the query, so the sum over keys can be taken first: %
\begin{equation}
  \mathbf{o}_i=\Big(\sum\nolimits_{j\in\mathcal{A}(i)}\mathbf{v}_j\tilde{\mathbf{k}}_j^{\top}\Big)\,\tilde{\mathbf{q}}_i=\mathbf{S}(\mathcal{A}(i))\,\tilde{\mathbf{q}}_i .
  \label{eq:linear}
\end{equation}
The state $\mathbf{S}$ accumulates the outer products of values and keys, and the query reads it with a single product.
The tilde marks rotary position embeddings (RoPE), which make both weights depend on token positions only through relative offsets. %
We omit the learned gates and the output normalization for brevity.

\subsection{Two-Pass Editing with a Shared Model}
\label{sec:model}

A straightforward way to edit a 4K video is to run the editor directly on the 4K grid.
However, the model must then make frame-wide decisions at a resolution for which no paired data exist.
Another option is to edit a downsampled video and upsample the result, which requires synthesizing details that the source already contains. %
To address both issues, we split editing into two passes with complementary roles, as shown in \cref{fig:method}(a).
The preview pass decides the edit at low resolution.
The full-resolution pass then applies it while reading fine-grained details from the source.

We adapt the pretrained text-to-video model into an editor by sequence concatenation, so that all conditions are processed by the same weights. %
Specifically, let $s$ denote the latent tokens of the source video and $x$ the noisy target tokens on the same grid.
Since the two grids are aligned, tokens at the same index depict the same image location.
The text prompt $c$ provides the instruction.
An optional stream $g$ holds the preview latent, whose grid is $4\times$ smaller in each spatial dimension, and serves as guidance.

Given a 4K source, the preview pass first downsamples it and edits it without guidance.
Note that this is standard editing at a resolution seen during training.
The full-resolution pass then edits the original source with the preview latent as $g$.
We pass the preview directly as a latent, without decoding and re-encoding it.
Since both passes perform the same task at different resolutions, they share the weights $\theta$.
The remaining challenge is that the 4K grid is larger than any grid seen during training, which we address next.

\subsection{Transferable Locality Kernel}
\label{sec:tlk}

Global attention ties two quantities to the grid size.
Given a 4K input, each query aggregates four times as many tokens as at 1080p.
In addition, relative offsets exceed the range seen during training, so RoPE must extrapolate.
We attribute the difficulty of editing beyond the training resolution largely to this training--inference gap.
To bridge this gap, we propose the \textbf{Transferable Locality Kernel (TLK)}, which makes both quantities independent of the grid size.

\vspace{0.5em}
\noindent\textbf{Fixed neighborhoods.}
Specifically, TLK restricts each query $i$ to a neighborhood $\mathcal{N}(i)$, a box of $\kappa_t\times\kappa_h\times\kappa_w$ tokens centered at the query and shifted inward near the borders~\cite{hassani2023nat}.
The key is that the box is defined in tokens, not as a fraction of the frame.
Therefore, every query reads the same number of tokens at the same relative offsets at any resolution.
This preserves the neighborhood size and bounds the relative positional offsets across resolutions, reducing changes in attention at inference.
Unlike fixed windows, the box moves with the query, so no token lies at a window boundary.

\vspace{0.5em}
\noindent\textbf{Transferable Locality Attention.}
We apply TLK to every attention layer and denote the result as Transferable Locality Attention (TLA), with TLA-L for linear blocks and TLA-S for softmax blocks.
\Cref{fig:method}(c) organizes TLA by which stream each query reads.
The target reads the target, the source, and the guidance within its neighborhood.
It reads the text globally, since text tokens have no location in the frame.
In contrast, the source and the guidance read only themselves.
We block the reverse paths because both are clean videos that stay fixed during sampling.
Information thus flows only from the conditions to the target.
The noise in the target cannot corrupt the source details or the guidance that the target reads.

\begin{figure}[t]
    \centering
    \includegraphics[width=\linewidth]{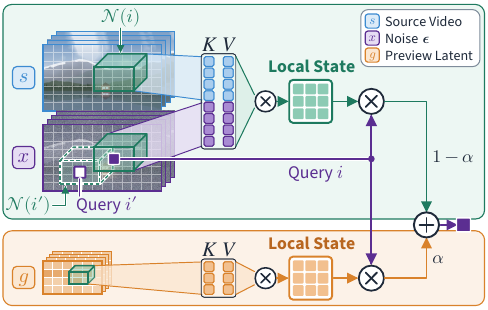}\\
    \caption{\textbf{TLA in a linear-attention block.}
    Each target query $i$ has a neighborhood $\mathcal{N}(i)$.
    The source and noisy target keys and values inside $\mathcal{N}(i)$ form a local state.
    A box of the preview latent $g$ around the same location forms a second local state.
    The query reads both and mixes them with a learnable weight $\alpha$.
    }
    \vspace{-0.15in}
    \label{fig:tlk}
\end{figure}

\vspace{0.5em}
\noindent\textbf{Local states.}
As shown in \cref{fig:tlk}, a target query in a TLA-L block no longer reads a global state but two local states.
The first is built from its own neighborhood.
Since the source and target share one grid, the source tokens in $\mathcal{N}(i)$ hold the fine-grained details of the same region.
To let the target read these details instead of synthesizing them, we add their keys and values to its state:
\begin{equation}
  \mathbf{o}^{\mathrm{x}}_i=\big(\mathbf{S}^{\mathrm{x}}(\mathcal{N}(i))+\gamma\,\mathbf{S}^{\mathrm{s}}(\mathcal{N}(i))\big)\,\tilde{\mathbf{q}}^{\mathrm{x}}_i,
  \label{eq:tlk}
\end{equation}
where $\mathbf{S}^{\mathrm{x}}$ and $\mathbf{S}^{\mathrm{s}}$ denote the states of the target and source tokens, and $\gamma=\tanh(a)$ is a per-head gate.
We initialize $a$ to zero, so that fine-tuning starts from the pretrained behavior.
The second local state comes from the preview, because locality alone is not sufficient.
For example, removing a large object spans several neighborhoods, which must all reach the same decision (\cref{fig:ablation_locality_global}).
The preview provides this global guidance, since the preview pass has already decided the edit at a resolution seen during training.
Each token therefore only requires the part of the preview around its own location.
Reading all of it would also be inconsistent with training, since the preview of a 4K video is larger than any guidance seen during training.
We therefore build this state from a box $\mathcal{N}^{\mathrm{g}}(i)$ of guidance tokens around the location of query $i$.
The box has the size of the training guidance, so it covers the entire guidance during training and contains the same number of tokens at 4K.
Guidance positions are scaled onto the target grid, so the offsets also stay in range.
The two reads are merged with a learnable weight $\alpha$:
\begin{equation}
  \begin{aligned}
    \hat{\mathbf{o}}^{\mathrm{x}}_i={}&(1-\alpha)\,\mathrm{RMSNorm}(\mathbf{o}^{\mathrm{x}}_i)\\
    &+\alpha\,\mathrm{RMSNorm}\big(\mathbf{S}^{\mathrm{g}}(\mathcal{N}^{\mathrm{g}}(i))\,\tilde{\mathbf{q}}^{\mathrm{x}}_i\big),
  \end{aligned}
  \label{eq:guidance}
\end{equation}
where RMSNorm is the output normalization of the pretrained block.
Each read is normalized separately because the two boxes contain different numbers of tokens.
Without guidance, we set $\alpha=0$, and the block reduces to \cref{eq:tlk}.
Guidance tokens attend to each other within boxes of the same size.

In softmax blocks, TLA-S follows the same design.
Since softmax attention reads keys rather than a state, restricting it to a box simply drops the keys outside, which also removes its quadratic cost.
The target attends to the source and guidance boxes with separate softmax operations, added through zero-initialized output projections.

\subsection{Training without 4K Data}
\label{sec:train_infer}

Both passes must be learned without 4K pairs.
Since TLK keeps what each query reads the same at any resolution, each pass can be trained at a resolution where pairs exist.
As shown in \cref{fig:method}(b), we train a single model on three tasks sampled with equal probability:
(i)~editing at 540p,
(ii)~editing at 1080p, and
(iii)~guided editing at 1080p.
Task~(i) corresponds to the preview pass of a 4K video.
Task~(ii) repeats this task at a higher resolution, which encourages resolution-independent behavior, as required for the transfer to 4K.
It also enables single-pass editing at conventional resolutions smaller than 1080p.
Task~(iii) corresponds to the full-resolution pass, with the same neighborhoods and the same ratio between target and guidance.

Rather than running the preview pass for every training pair, we construct the guidance by downsampling the ground-truth target.
Since the preview at inference contains errors that the ground truth does not, we perturb the training guidance with Gaussian noise $\boldsymbol{\epsilon}'$.

All tasks are trained with the flow-matching objective
\begin{equation}
  \mathcal{L}=\mathbb{E}_{t,\boldsymbol{\epsilon}}\big\|v_{\theta}(\mathbf{x}_t,t;\,\mathbf{s},\mathbf{g},c)-(\boldsymbol{\epsilon}-\mathbf{x}_0)\big\|_2^2,
  \label{eq:loss}
\end{equation}
where $\mathbf{x}_t=(1-t)\,\mathbf{x}_0+t\,\boldsymbol{\epsilon}$, $\mathbf{x}_0$ is the clean target latent, and $\mathbf{g}=\emptyset$ in tasks~(i) and~(ii).
In this way, a 4K query reads as many target, source, and guidance tokens as in task~(iii), without requiring any 4K pairs.

\begin{figure*}[t]
    \centering
    \includegraphics[width=1.0\linewidth]{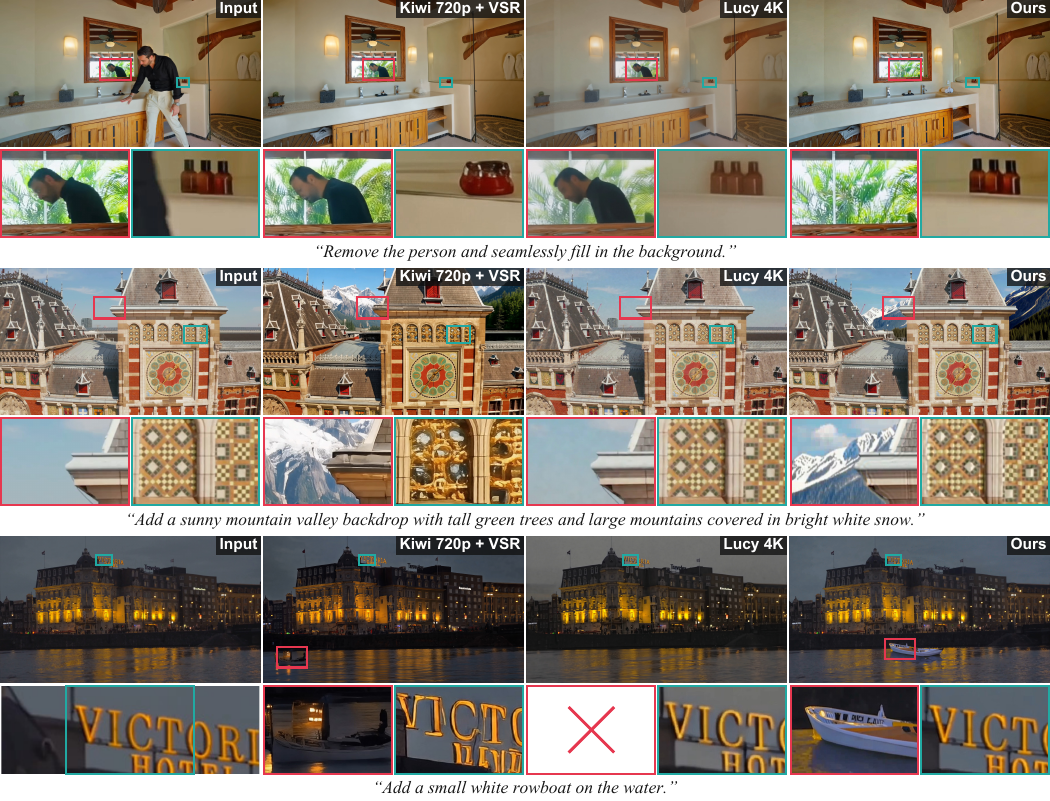}\\
    \vspace{-0.1in}
    \caption{\textbf{Qualitative comparison on native 4K videos.} Kiwi-Edit edits at 720p and FlashVSR~\cite{zhuang2026flashvsr} upsamples its output to 4K. Lucy Edit Dev runs directly at 4K.
    The crops below each frame show regions targeted for editing (red) and source details to preserve (green). The red cross marks the missing boat in Lucy's result.
    }
    \label{fig:4k_qual}
\end{figure*}

\section{Experiments}
\label{sec:exp}

\subsection{Experimental Setup}
\label{sec:exp_settings}

\noindent\textbf{Benchmarks.}
To address the absence of editing benchmarks beyond 720p, we introduce TLK-4K Bench, a native 4K benchmark, which contains 120 cases on UltraVideo~\cite{xue2025ultravideo} and Inter4K~\cite{stergiou2022adapool} clips uniformly across six edit types: add, remove, style, material, weather, and background.
Each case pairs a 4K source video with an instruction drawn at random from one edit type.
At conventional resolution, we evaluate on EditVerseBench~\cite{ju2026editverse}, using all 60 editing pairs from the six categories that match the edit types of TLK-4K Bench: add object, change background, change material, change weather, remove object, and stylization.

\vspace{2mm}
\noindent\textbf{Model.}
We fine-tune all parameters of SANA-Video~2.0~\cite{chen2026sanavideo2} with a total batch size of 32 on 32 NVIDIA A100 GPUs.
The training set includes 1.5M video pairs from open-sourced dataset ~\cite{lin2026kiwiedit, he2026openve, zhang2025region} and 40K in-house data.
We set the TLK neighborhood to $7\times12\times20$ tokens.
At 540p, it covers about half of the frame.
In time, it spans all latent frames of a 49-frame clip.
The downsample rate is $4$ in each spatial dimension.
During training, the guidance is perturbed with Gaussian noise at a level sampled from $[0.1,0.3]$.
At inference, TLK-Edit generates 49-frame videos at $2160\times3840$ from a $544\times960$ preview, using 50 sampling steps in both passes.

\begin{table}[t]
  \centering
  \begingroup 
  \footnotesize
  \setlength{\tabcolsep}{2pt}
  \renewcommand{\arraystretch}{1.05}
  \newcommand{\gr}[1]{\textcolor{gray}{#1}}%
  \caption{\textbf{Quantitative comparison on EditVerseBench.} Higher is better for all metrics. Params counts the denoising network only.}
  \vspace{-0.1in}
  \begin{tabular*}{\columnwidth}{@{\extracolsep{\fill}}lc*{6}{c}@{}}
    \toprule
    & & Editing & Quality & \multicolumn{2}{c}{Text align.} & \multicolumn{2}{c}{Temporal} \\
    \cmidrule(lr){3-3} \cmidrule(lr){4-4} \cmidrule(lr){5-6} \cmidrule(l){7-8}
    Method & Params & VLM & Pick & Frame & Video & CLIP & DINO \\
    \midrule
    Editto & 17.3B & 3.90 & 19.08 & 23.32 & 18.64 & \underline{98.86} & \underline{98.72} \\
    LIVEditor & 14.3B & 4.42 & 19.51 & 26.22 & 21.54 & 98.62 & 98.54 \\
    Kiwi-Edit & 5.0B & \underline{5.17} & \underline{19.69} & \textbf{27.80} & \textbf{24.45} & 98.58 & 98.53 \\
    Lucy Edit Dev & 5.0B & 3.85 & 18.96 & 23.63 & 20.94 & 98.10 & 97.74 \\
    \midrule
    \textbf{Ours} & 5.0B & \textbf{7.13} & \textbf{19.78} & \underline{26.95} & \underline{23.49} & \textbf{99.17} & \textbf{99.12} \\
    \bottomrule
  \end{tabular*}
  \label{tab:editverse}%
  \endgroup
  \vspace{-0.15in}
\end{table}

\begin{table*}[t]
  \centering
  \begingroup
  \footnotesize
  \setlength{\tabcolsep}{3pt}
  \renewcommand{\arraystretch}{1.05}
  \caption{\textbf{Quantitative comparison on TLK-4K Bench.} Editing scores are capped VLM scores per edit type and averaged over all cases (BG: background). \emph{Ours (preview) + VSR} and \emph{Ours} share the same preview. OOM: out of memory on one 80\,GB GPU.}
  \vspace{-0.1in}
  \begin{tabular*}{\textwidth}{@{\extracolsep{\fill}}ll*{7}{c}ccc@{}}
    \toprule
    & & \multicolumn{7}{c}{Editing (capped VLM score $\uparrow$)} & \multicolumn{3}{c}{Detail and consistency} \\
    \cmidrule(lr){3-9} \cmidrule(l){10-12}
    Route & Method & Avg. & Add & Remove & Style & Material & Weather & BG & \shortstack{Src\\LPIPS $\downarrow$} & \shortstack{MUSIQ\\Gap $\downarrow$} & \shortstack{Warp Error\\($\times10^{-3}$) $\downarrow$} \\
    \midrule
    \multirow{4}{*}{Run at 4K}
    & Editto & \multicolumn{10}{c}{OOM} \\
    & LIVEditor & \multicolumn{10}{c}{OOM} \\
    & Kiwi-Edit & 4.22 & 1.26 & 4.81 & 3.79 & 6.51 & \underline{6.19} & 2.75 & 0.072 & \underline{3.56} & \underline{12.98} \\
    & Lucy Edit Dev & 2.11 & 1.98 & 0.30 & 0.11 & 1.46 & 4.31 & 4.51 & \textbf{0.041} & 4.03 & \textbf{12.74} \\
    \midrule
    \multirow{5}{*}{\shortstack[l]{Low-res edit\\+ VSR}}
    & Editto + VSR & 4.44 & 3.23 & 1.24 & \underline{7.56} & 6.51 & 3.76 & 4.36 & 0.116 & 16.51 & 14.23 \\
    & LIVEditor + VSR & 4.97 & 5.19 & 0.35 & 7.49 & 6.50 & 4.65 & 5.62 & 0.114 & 16.79 & 17.98 \\
    & Kiwi-Edit + VSR & 5.45 & 5.31 & 3.38 & 5.54 & \underline{6.92} & 5.10 & 6.46 & 0.117 & 15.02 & 19.66 \\
    & Lucy Edit Dev + VSR & 2.65 & 4.10 & 0.00 & 0.15 & 1.27 & 4.80 & 5.55 & 0.107 & 15.81 & 17.57 \\
    & Ours (preview) + VSR & \underline{6.62} & \textbf{6.03} & \underline{6.92} & 6.74 & 6.89 & 5.94 & \textbf{7.21} & 0.132 & 12.80 & 14.71 \\
    \midrule
    Two-pass & \textbf{Ours} & \textbf{7.34} & \underline{6.01} & \textbf{8.31} & \textbf{8.56} & \textbf{7.74} & \textbf{6.40} & \underline{7.04} & \underline{0.064} & \textbf{2.39} & 13.04 \\
    \bottomrule
  \end{tabular*}
  \label{tab:4k}%
  \endgroup
\end{table*}

\vspace{2mm}
\noindent\textbf{Baselines.}
We compare with open-source instruction-based editors: Kiwi-Edit~\cite{lin2026kiwiedit}, Lucy Edit Dev~\cite{decart2025lucyedit}, LIVEditor~\cite{shao2026liveditor}, and Editto~\cite{bai2026scaling}.
On TLK-4K Bench, each editor is evaluated on two routes: running directly at 4K, and editing at low resolution followed by video super-resolution with FlashVSR~\cite{zhuang2026flashvsr}.
All baselines are reproduced with their official weights and default settings.

\vspace{2mm}
\noindent\textbf{Metrics.}
On both benchmarks, we follow the official protocol of EditVerseBench and use GPT-6.1 Sol for VLM judge.
The VLM score sums Prompt Following (PF), Edit Quality (EQ), and Background Consistency (BC), each rated from 0 to 3.
On TLK-4K Bench, we additionally cap EQ and BC by PF following OpenVE-Bench~\cite{he2026openve}.
We additionally report three measures on native-resolution $512\times512$ crops.
Src-LPIPS is the LPIPS~\cite{zhang2018lpips} distance to the source in unedited regions, excluding videos with global edits such as style transfer.
MUSIQ Gap is the absolute MUSIQ~\cite{ke2021musiq} difference between output and source.
Warp Error~\cite{lai2018blind} measures temporal consistency.

\subsection{Editing at Conventional Resolution}
\label{sec:exp_editverse}

As shown in \cref{tab:editverse}, TLK-Edit achieves the best results on four of the six metrics on EditVerse Bench\cite{ju2026editverse}, including the VLM editing score, Pick Score, and both temporal consistency metrics. In particular, it obtains a VLM score of 7.13, substantially outperforming the other reproduced editors, while using only 5B parameters. 
Its CLIP and DINO scores further indicate that these improvements do not come at the expense of temporal consistency. Although Kiwi-Edit obtains slightly higher frame- and video-level text alignment scores, TLK-Edit remains competitive across all metrics. These results demonstrate that our fixed-neighborhood design preserves strong editing capabilities at conventional resolutions.

\subsection{Editing Native 4K Video}
\label{sec:exp_4k}

\noindent\textbf{Quantitative comparison.}
\cref{tab:4k} compares TLK-Edit with both routes on TLK-4K Bench.
On the direct route, LIVEditor and Editto run out of memory on an 80\,GB GPU, while Kiwi-Edit and Lucy Edit Dev operate beyond their training resolution and obtain low editing scores.
On the upsampling route, the super-resolver has no access to the 4K source, leading to markedly higher Src-LPIPS and MUSIQ Gap than either editor run at 4K.
In contrast, TLK-Edit achieves the best overall editing score together with the lowest MUSIQ Gap, demonstrating that it transfers editing behavior learned at 1080p to 4K without sacrificing source detail.
Notably, \emph{Ours} and \emph{Ours (preview) + VSR} share the same preview, so their difference isolates the full-resolution pass.
Our full-resolution pass improves the average editing score from 6.62 to 7.34 and reduces Src-LPIPS from 0.132 to 0.064 on unedited regions of local-edit videos, supporting better preservation of source content. It also reduces the MUSIQ Gap from 12.80 to 2.39.
Although Lucy Edit Dev attains the lowest Src-LPIPS and Warp Error, it often returns the source nearly unchanged, as reflected in its near-zero scores on remove, style, and material edits.

\vspace{2mm}
\noindent\textbf{Qualitative comparison.}
\cref{fig:4k_qual} compares TLK-Edit with one baseline from each route.
Operating far beyond its training resolution, Lucy Edit Dev either blurs the entire frame (top) or performs no edit at all and returns the source video essentially unchanged (middle and bottom).
Consistent with \cref{tab:4k}, Kiwi-Edit with FlashVSR carries out the additions at 720p, but the super-resolver must re-synthesize the 4K detail from the low-resolution edit, which alters source content that should be preserved, such as the bottles on the counter (top), the tiled facade (middle), and the lettering on the hotel sign (bottom).
In contrast, TLK-Edit completes all three edits while keeping these details faithful to the source, showing that the preview supplies the global intent and TLK reads the fine detail directly from the aligned 4K source.

\vspace{2mm}
\noindent\textbf{Robustness to fine-detail distortions.}
The full-resolution pass does not simply upsample the preview. As shown in \cref{fig:two_pass}, the 540p preview distorts the lettering on the sign, which is too fine to be resolved at that resolution. The 4K output restores it in agreement with the source. This indicates that the preview serves as global guidance, while fine detail is read from the aligned 4K source through TLK.

\subsection{Ablation}
\label{sec:exp_ablation}

To isolate the effects of TLK and preview guidance, we retrain the full configuration and two ablated variants on the same object-removal training subset with an identical training schedule.
We evaluate on 50 native 4K removal cases including additional cases beyond TLK-4K Bench.
Object removal tests whether the model can erase the target while keeping the rest of the video unchanged.
We also report the VLM score at 1080p, where all models edit in a single pass.
All models achieve comparably high VLM scores at 1080p, a resolution seen during training.
The transfer to 4K, however, succeeds only when both designs are combined.

\vspace{0.5em}
\noindent\textbf{Effectiveness of TLK.}
To verify the effectiveness of TLK, we replace it with global attention.
As shown in \cref{tab:ablation}, all three metrics degrade at 4K, with the largest drop in the VLM score.
Src-LPIPS also increases, indicating that the degradation extends beyond the removed object.
In \cref{fig:ablation_locality_global}(c), the man is removed, but the entire frame becomes blurred.
We attribute this to the training--inference gap of global attention (\cref{sec:tlk}).
At 4K, every query aggregates substantially more tokens than during training, so the blur is not confined to the edited region.

\vspace{0.5em}
\noindent\textbf{Effectiveness of the preview pass.}
We further train a variant without task~(iii) (\cref{sec:train_infer}).
It directly edits the video at native resolution without the preview latent.
The VLM score at 4K then drops considerably, whereas Src-LPIPS remains close to that of the full model.
This indicates that the preview determines whether the edit is completed, while TLK preserves the unedited regions regardless of the guidance.
In \cref{fig:ablation_locality_global}(b), part of the man's body remains.
The man spans several neighborhoods, which must all reach the same decision.
Without the preview, the neighborhoods decide independently, and some of them retain the man.

\vspace{0.5em}
\noindent\textbf{Effectiveness of the guidance box.}
Finally, we remove the guidance box, so each query reads the entire preview (\cref{sec:tlk}).
This variant requires no retraining, since the box covers the entire guidance during training.
The VLM score at 4K decreases only slightly, indicating that the edit is still completed.
However, Warp Error is the highest among all variants, and Src-LPIPS also increases.
The output exhibits severe temporal jitter, including in regions outside the removed object.
We attribute this to the same gap between training and inference.
The preview of a 4K video is larger than any guidance seen during training.
The guidance box maintains a fixed number of visible preview tokens across training and inference.

\begin{figure}
    \centering
    \includegraphics[width=\linewidth]{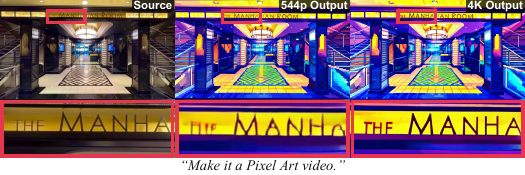}\\
    \caption{\textbf{The full-resolution pass corrects local errors of the preview.} The preview (middle) distorts the lettering. The 4K output (right) restores it in agreement with the source.}
    \vspace{-0.1in}
    \label{fig:two_pass}
\end{figure}

\begin{table}[t]
  \centering
  \begingroup
  \footnotesize
  \setlength{\tabcolsep}{2pt}
  \renewcommand{\arraystretch}{1.05}
  \caption{\textbf{Ablation} on native 4K removal clips. The VLM score is reported at 1080p and at 4K; Src-LPIPS and Warp Error at 4K. Red numbers denote the change relative to the full model.}
  \vspace{-0.1in}
  \newcommand{\dchg}[2][red]{{\tiny\textcolor{#1}{#2}}}%
  \begin{tabular*}{\columnwidth}{@{\extracolsep{\fill}}l*{4}{r@{\extracolsep{0pt}\hspace{1.5pt}}l@{\extracolsep{\fill}}}}
    \toprule
    & \multicolumn{4}{c}{VLM $\uparrow$} & \multicolumn{2}{c}{Src} & \multicolumn{2}{c}{Warp Error} \\
    \cmidrule(lr){2-5}
    Variant & \multicolumn{2}{c}{1080p} & \multicolumn{2}{c}{4K} & \multicolumn{2}{c}{LPIPS $\downarrow$} & \multicolumn{2}{c}{($\times10^{-3}$) $\downarrow$} \\
    \midrule
    \textbf{Full model} & 8.15 & & 8.34 & & 0.076 & & 12.62 & \\
    \midrule
    w/o TLK  & 8.03 & \dchg{$-$0.12} & 3.82 & \dchg{$-$4.52} & 0.251 & \dchg{$+$0.175} & 13.91 & \dchg{$+$1.29} \\
    w/o preview pass & 8.09 & \dchg{$-$0.06} & 5.19 & \dchg{$-$3.15} & 0.084 & \dchg{$+$0.008} & 13.27 & \dchg{$+$0.65} \\
    w/o guidance box & 8.15 & \dchg[gray]{0.00} & 7.92 & \dchg{$-$0.42} & 0.172 & \dchg{$+$0.096} & 27.88 & \dchg{$+$15.26} \\
    \bottomrule
  \end{tabular*}
  \label{tab:ablation}%
  \endgroup
  \vspace{-0.10in}
\end{table}

\begin{figure}[t]
  \centering
  \includegraphics[width=\columnwidth]{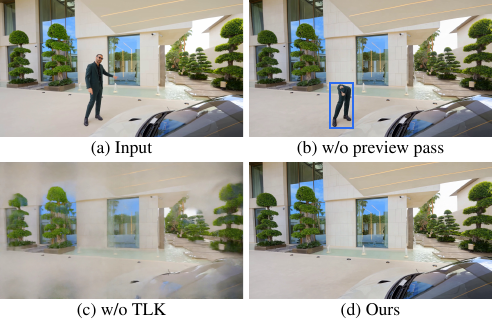}\\
  \vspace{-0.05in}
  \caption{\textbf{Effectiveness of TLK and the preview pass on 4K editing.}
  Instruction: remove the man in the green suit.
  (b)~Without preview pass, part of the body remains (blue box).
  (c)~Without TLK, the whole frame becomes blurry.
  (d)~Our full model removes the whole person while preserving the detail of the source.}
  \vspace{-0.15in}
  \label{fig:ablation_locality_global}
\end{figure}

\subsection{Computational Cost}
\label{sec:exp_cost}

For the computational cost comparison in \cref{fig:teaser}, we use token-concatenated source conditioning for Wan2.2-5B~\cite{wan2025wan} and SANA-Video~2.0~\cite{chen2026sanavideo2}, following common practice in video editors~\cite{yang2026videocof,zhang2026sama,liu2026bernini,xiao2026relitlive}.
Both models are used for cost measurement only, since neither provides a video-to-video editing model.
As shown in \cref{fig:teaser}(c), the attention FLOPs of the three baselines increase quadratically with the number of tokens, since their softmax attention is global.
In contrast, the cost of TLK-Edit increases linearly.
With TLK, every query reads the same number of tokens at any resolution (\cref{sec:tlk}).
The advantage of TLK-Edit therefore increases with resolution.

\section{Conclusion}
\label{sec:conclusion}

We presented TLK-Edit, an efficient framework for native 4K video editing that generalizes beyond its training resolution. By combining resolution-consistent local interactions with global editing guidance, TLK-Edit preserves fine-grained source details while maintaining coherent edits at high resolutions. The proposed Transferable Locality Kernel constrains interactions within the target and with its aligned source to fixed spatiotemporal neighborhoods. A shared-weight, two-pass procedure uses a low-resolution edited preview as global guidance for full-resolution editing. TLK-Edit achieves the highest average editing score on TLK-4K Bench with lower computational cost. Training on native 4K editing pairs could further improve quality, but requires substantially more data collection and computation, which we leave to future work. Our work provides a practical path toward scalable, high-fidelity video editing without relying on costly high-resolution paired supervision.

{
    \small
    \bibliographystyle{ieeenat_fullname}
    \bibliography{main}
}

\clearpage
\maketitlesupplementary

\setcounter{section}{0}
\setcounter{table}{0}
\setcounter{figure}{0}
\setcounter{equation}{0}
\renewcommand{\thesection}{S\arabic{section}}
\renewcommand{\thetable}{S\arabic{table}}
\renewcommand{\thefigure}{S\arabic{figure}}
\renewcommand{\theequation}{S\arabic{equation}}
\renewcommand{\theHsection}{S\arabic{section}}
\renewcommand{\theHtable}{S\arabic{table}}
\renewcommand{\theHfigure}{S\arabic{figure}}
\renewcommand{\theHequation}{S\arabic{equation}}

Unless stated otherwise, all settings are those of the main paper: 49 frames, a $2160\times3840$ output, a $544\times960$ preview and 50 sampling steps per pass on one B200 GPU.

\section{Relation to the Closest Work}
\label{sec:supp_position}
Neighborhood attention~\cite{hassani2023nat} and CLEAR~\cite{liu2025clear} move a softmax box with the query, and FlashVSR~\cite{zhuang2026flashvsr} keeps offsets in range with a local window; UltraImageGen~\cite{zhang2025scaledit} generates 4K images with fixed windows that read a low-resolution guidance latent, FreeSwim~\cite{wu2026freeswim}, CineScale~\cite{chen2025cinescale} and UltraGen~\cite{hu2026ultragen} keep a global path, and HierEdit~\cite{zhang2026hieredit} refines a low-resolution image edit inside a derived region.
TLK-Edit differs in three respects: (i)~every target query reads the clean, aligned 4K source inside its box, in linear and softmax blocks, so source detail is copied wherever the edit keeps it, without region or mask; (ii)~every query has its own linear-attention state, an exact box sum of key-value products (as summed-area tables in Ripple~\cite{zheng2022ripple} and Area Attention~\cite{li2019area}; LinFusion~\cite{liu2024linfusion} shares one global state); (iii)~the preview is read through a query-centered box of fixed size, with no window boundary.
Training on noisy, downsampled ground truth follows cascaded diffusion~\cite{ho2022cascaded,ho2022imagenvideo}; here the same weights produce and consume the preview. None of these methods edits video from an instruction.

\section{Efficiency}
\label{sec:supp_runtime}
For every head, TLA-L forms the products $\mathbf{v}_j\tilde{\mathbf{k}}_j^\top$ of values and gated, RoPE-rotated keys, takes their 2D prefix sums over the $68\times120$ latent grid at 4K, and reads the state of each query as the four-corner difference over its $12\times20$ box, clamped at the borders (5{,}757 distinct states at 4K); time is handled by temporal prefix sums.
The cost is linear in the number of tokens and independent of the box size; sums are accumulated in FP32 and stored in BF16, so each box state differs from a direct FP32 sum only by BF16 rounding.
The state is applied without a normalizing denominator, followed by RMSNorm and a sigmoid gate; source and guidance enter through per-head gates $\gamma$ and $\alpha$, the instruction is read globally inside TLA, and the clean source and preview streams use $t=0$, do not read the target and are cached (104.9M new parameters, 2.1\%).
All configurations run in BF16 on one B200 with the same stack: TLA-S uses the TLK block mask on a custom Blackwell kernel whose output equals FlexAttention~\cite{dong2025flexattention}, and every global configuration uses the same kernel family with a dense mask.

\begin{table*}[t]
  \centering
  \begingroup
  \scriptsize
  \setlength{\tabcolsep}{2pt}
  \renewcommand{\arraystretch}{1.0}
  \caption{\textbf{Efficiency at 4K} (49 frames, one B200). (a)~Time per stage. (b)~Speedups; FLOPs: denoised self-attention / all reads. (c)~Against our own upsampling routes; LPIPS: Src-LPIPS of \cref{tab:4k} of the main paper.}
  \vspace{-0.1in}
  \label{tab:supp_eff}
  \begin{minipage}[t]{0.33\textwidth}
  \centering (a) Stages\par\smallskip
  \begin{tabular*}{\linewidth}{@{\extracolsep{\fill}}lc@{}}
    \toprule
    Stage & s \\
    \midrule
    VAE encoding & 8.38 \\
    Preview pass & 12.61 \\
    Condition streams & 0.94 \\
    Full-res.\ pass & 81.12 \\
    VAE decoding & 8.81 \\
    \midrule
    Total & 111.87 \\
    \bottomrule
  \end{tabular*}
  \end{minipage}\hfill
  \begin{minipage}[t]{0.32\textwidth}
  \centering (b) Speedups\par\smallskip
  \begin{tabular*}{\linewidth}{@{\extracolsep{\fill}}lcc@{}}
    \toprule
    Against & Time (s) & Ratio \\
    \midrule
    Wan~2.2-5B, token concat. & 4{,}238.31 & $37.9\times$ \\
    Lucy Edit Dev & 1{,}202.76 & $10.8\times$ \\
    SANA-Video~2.0, token concat. & 490.31 & $4.38\times$ \\
    \midrule
    Attn.\ FLOPs vs.\ Wan & \multicolumn{2}{r}{$1{,}784\times$ / $730\times$} \\
    Attn.\ FLOPs vs.\ same backbone & \multicolumn{2}{r}{$108\times$ / $44.3\times$} \\
    \bottomrule
  \end{tabular*}
  \end{minipage}\hfill
  \begin{minipage}[t]{0.33\textwidth}
  \centering (c) Upsampling routes\par\smallskip
  \begin{tabular*}{\linewidth}{@{\extracolsep{\fill}}lccc@{}}
    \toprule
    Route & s & VLM & LPIPS \\
    \midrule
    TLK-Edit & 111.87 & 7.34 & 0.064 \\
    \quad 20 full-res.\ steps & 63.19 & 7.23 & 0.066 \\
    \quad 10 full-res.\ steps & 46.96 & 6.91 & 0.070 \\
    \midrule
    Ours 1080p + VSR & 68.0 & 6.82 & 0.101 \\
    Ours 540p + VSR & 50.87 & 6.62 & 0.132 \\
    \bottomrule
  \end{tabular*}
  \end{minipage}
  \endgroup
  \vspace{-0.15in}
\end{table*}

The $37.9\times$ of \cref{fig:teaser} is the cost of the token-concatenation recipe of open editors on Wan~2.2-5B.
With 20 instead of 50 full-resolution steps, TLK-Edit runs faster than our own 1080p route and still scores higher; with 10 steps it is faster than every VSR route and still ahead of all of them, with far better source preservation (\cref{tab:supp_eff}(c)).

\section{Evaluation}
\label{sec:supp_stats}
Edit types follow a rule fixed before any output was generated: \emph{style} applies an artistic or rendering style, including painting media, and \emph{material} changes what the scene is made of, such as iron, ice or chocolate.
TLK-4K Bench has 20 native 4K clips per type from UltraVideo~\cite{xue2025ultravideo} and Inter4K~\cite{stergiou2022adapool}, never seen in training, with instructions fixed before any output existed; the box size was chosen on a disjoint 24-clip selection set.
The judge (\texttt{gpt-6.1-sol}, temperature 0) scores frames 1, 17, 33 and 49 with the EditVerseBench rubric at a long edge of 2{,}000 pixels, with EQ and BC capped by PF as in OpenVE-Bench~\cite{he2026openve}.
Upsampling routes are named by the resolution at which the edit is made (Editto 480p, LIVEditor and our preview 540p, Kiwi-Edit and Lucy Edit Dev 720p, our model 1080p); FlashVSR~\cite{zhuang2026flashvsr} then brings every edit to 4K.
In \cref{tab:4k} of the main paper, Src-LPIPS covers the 23 local-edit cases with crops for all eight methods, and MUSIQ Gap the 60 local-edit cases; warp error is computed on all 120 cases, over the whole frame for global edits and, for local edits, only outside the edited content, which SAM~2~\cite{ravi2025sam2} segments and masks out.

\begin{table*}[t]
  \centering
  \begingroup
  \scriptsize
  \setlength{\tabcolsep}{2.5pt}
  \renewcommand{\arraystretch}{1.0}
  \caption{\textbf{Reliability on TLK-4K Bench.} $\Delta$: paired difference to TLK-Edit with 95\% bootstrap CIs. Qwen: Qwen2.5-VL-72B judge. Crop: Sol on native $1024^2$ crops. LPIPS, DISTS: pre-marked must-keep regions.}
  \vspace{-0.1in}
  \label{tab:supp_rel}
  \begin{tabular*}{\textwidth}{@{\extracolsep{\fill}}lcccccccc@{}}
    \toprule
    & \multicolumn{4}{c}{Sol judge} & & & \multicolumn{2}{c}{Marked regions} \\
    \cmidrule(lr){2-5} \cmidrule(lr){8-9}
    Method & Score & $\Delta$ & 95\% CI, cases & 95\% CI, masters & Qwen & Crop & LPIPS $\downarrow$ & DISTS $\downarrow$ \\
    \midrule
    \textit{Source, VAE round trip (ours / Wan~2.2)} & & & & & & & 0.058 / 0.047 & 0.049 / 0.040 \\
    \midrule
    Kiwi-Edit (4K) & 4.22 & $+$3.12 & [2.47, 3.78] & [2.41, 3.85] & 4.63 & 4.05 & 0.091 & 0.078 \\
    Lucy Edit Dev (4K) & 2.11 & $+$5.23 & [4.62, 5.81] & [4.55, 5.87] & 2.71 & 2.02 & 0.052 & 0.044 \\
    Editto 480p + VSR & 4.44 & $+$2.90 & [2.27, 3.52] & [2.20, 3.59] & 4.92 & 3.91 & 0.163 & 0.142 \\
    LIVEditor 540p + VSR & 4.97 & $+$2.37 & [1.76, 2.99] & [1.69, 3.06] & 5.31 & 4.48 & 0.149 & 0.131 \\
    Kiwi-Edit 720p + VSR & 5.45 & $+$1.89 & [1.35, 2.44] & [1.29, 2.51] & 5.79 & 5.02 & 0.158 & 0.137 \\
    Lucy Edit Dev 720p + VSR & 2.65 & $+$4.69 & [4.10, 5.26] & [4.03, 5.33] & 3.24 & 2.31 & 0.147 & 0.128 \\
    Ours 540p (preview) + VSR & 6.62 & $+$0.72 & [0.45, 1.00] & [0.42, 1.04] & 6.81 & 6.12 & 0.166 & 0.145 \\
    Ours 1080p + VSR & 6.82 & $+$0.52 & [0.29, 0.76] & [0.25, 0.80] & 7.00 & 6.29 & 0.121 & 0.104 \\
    \midrule
    \textbf{Ours} & \textbf{7.34} & & & & \textbf{7.42} & \textbf{7.08} & 0.073 & 0.061 \\
    \bottomrule
  \end{tabular*}
  \endgroup
  \vspace{-0.15in}
\end{table*}

\begin{table}[t]
  \centering
  \begingroup
  \scriptsize
  \setlength{\tabcolsep}{1pt}
  \renewcommand{\arraystretch}{1.0}
  \caption{\textbf{TLK-Edit against our 1080p edit + FlashVSR.} Crops and LPIPS as in \cref{tab:supp_rel}; moving: source flow above 8 px/frame; warp $\times10^{-3}$.}
  \vspace{-0.1in}
  \label{tab:supp_vs1080}
  \begin{tabular*}{\columnwidth}{@{\extracolsep{\fill}}lccc@{}}
    \toprule
    Measure & Ours & 1080p route & $\Delta$ \\
    \midrule
    VLM, whole frames (120) & 7.34 & 6.82 & $+$0.52 [0.29, 0.76] \\
    Crops, all (120) & 7.08 & 6.29 & $+$0.79 [0.50, 1.08] \\
    \quad added objects (20) & 6.21 & 5.92 & $+$0.29 [$-$0.17, 0.75] \\
    \quad new backgrounds (20) & 6.62 & 6.22 & $+$0.40 [0.02, 0.78] \\
    \quad removals (20) & 7.63 & 7.12 & $+$0.51 [0.22, 0.80] \\
    \quad global edits (60) & 7.34 & 6.15 & $+$1.19 [0.80, 1.58] \\
    LPIPS, marked regions $\downarrow$ & 0.073 & 0.121 & $-$0.048 [$-$0.058, $-$0.038] \\
    LPIPS, moving regions $\downarrow$ & 0.081 & 0.129 & $-$0.048 [$-$0.066, $-$0.031] \\
    Warp $\downarrow$ & 13.04 & 14.12 & $-$1.08 [$-$1.52, $-$0.66] \\
    \bottomrule
  \end{tabular*}
  \endgroup
  \vspace{-0.15in}
\end{table}

\begin{table}[t]
  \centering
  \begingroup
  \scriptsize
  \setlength{\tabcolsep}{3pt}
  \renewcommand{\arraystretch}{1.0}
  \caption{\textbf{User study (A/B test).} Share of choices for each side of the pair; the two shares of a row sum to 1.}
  \vspace{-0.1in}
  \label{tab:supp_user}
  \begin{tabular*}{\columnwidth}{@{\extracolsep{\fill}}llcc@{}}
    \toprule
    Pair & Question & TLK-Edit & Baseline \\
    \midrule
    vs.\ Lucy Edit Dev (4K) & Better edit & 0.91 & 0.09 \\
     & More detail & 0.58 & 0.42 \\
    \midrule
    vs.\ Kiwi-Edit 720p + VSR & Better edit & 0.82 & 0.18 \\
     & More detail & 0.84 & 0.16 \\
    \bottomrule
  \end{tabular*}
  \endgroup
  \vspace{-0.15in}
\end{table}

\begin{table}[t]
  \centering
  \begingroup
  \scriptsize
  \setlength{\tabcolsep}{2pt}
  \renewcommand{\arraystretch}{1.0}
  \caption{\textbf{Commercial and closed-source editors on EditVerseBench} (60 pairs of \cref{tab:editverse}), scored from their released outputs with the same judge.}
  \vspace{-0.1in}
  \label{tab:supp_commercial}
  \begin{tabular*}{\columnwidth}{@{\extracolsep{\fill}}lcccccc@{}}
    \toprule
    Method & VLM & Pick & Frame & Video & CLIP & DINO \\
    \midrule
    Runway Aleph~\cite{runway2025aleph} (commercial) & 6.12 & 20.20 & 28.05 & 24.61 & 98.81 & 98.34 \\
    EditVerse~\cite{ju2026editverse} (closed-source) & 7.25 & 20.10 & 28.15 & 25.21 & 98.57 & 98.63 \\
    \midrule
    \textbf{Ours} & 7.13 & 19.78 & 26.95 & 23.49 & 99.17 & 99.12 \\
    \bottomrule
  \end{tabular*}
  \endgroup
  \vspace{-0.15in}
\end{table}

Every paired interval of \cref{tab:supp_rel} excludes zero, also when masters are resampled, and the ranking is unchanged under Qwen2.5-VL, which compresses scores toward the top of the scale; on the 420 user-study choices of the better edit, Sol scores the chosen video higher in 0.80 [0.73, 0.86] of cases and Qwen2.5-VL in 0.67.
Under the same judge, TLK-Edit scores well above the commercial Runway Aleph~\cite{runway2025aleph} and close to the closed-source EditVerse, while running at 4K (\cref{tab:supp_commercial}). Scores of \cref{tab:editverse} are lower than published ones because Sol is stricter: released Runway Aleph outputs score 7.44 under GPT-4o~\cite{ju2026editverse} and 6.12 under Sol, and Lucy Edit Dev, reported at 5.89 under GPT-4o, scores 3.85 under Sol (\cref{tab:editverse} of the main paper; the published value covers all categories).
The full-resolution pass helps most where the content exists in the source: removal, global appearance edits and everything the edit keeps (\cref{tab:supp_vs1080}); for added objects it is on par with the strongest route, and for new backgrounds slightly ahead.
Preserved-region fidelity is bounded by the $32\times$ VAE (floor 0.058), which TLK-Edit approaches within 0.015.
In a user study run as an A/B test, 21 participants each compared 20 pairs of full videos; a pair shows TLK-Edit and one baseline, Lucy Edit Dev at 4K or Kiwi-Edit 720p + VSR, on the same source and instruction, and the participant picks one video for each of two questions: which carries out the edit better, and which keeps more detail (\cref{tab:supp_user}).
Against Kiwi-Edit 720p + VSR, participants prefer TLK-Edit on both questions (0.82 to 0.18 for the edit, 0.84 to 0.16 for detail).
Against Lucy Edit Dev at 4K, they prefer the edit of TLK-Edit by 0.91 to 0.09, but its detail only by 0.58 to 0.42, because Lucy Edit Dev often leaves the source nearly unchanged and so keeps the source detail.
For the LPIPS and DISTS crops, two annotators marked must-keep regions before any output existed (IoU 0.87).
We will release the code, the weights, the public-data model, both benchmarks with annotations, the judge prompts, and all per-case outputs and scores.

\section{Strongest Alternatives and Ablations}
\label{sec:supp_ablation}

\begin{table}[t]
  \centering
  \begingroup
  \scriptsize
  \setlength{\tabcolsep}{1.2pt}
  \renewcommand{\arraystretch}{1.0}
  \caption{\textbf{Alternatives on TLK-4K Bench.} Local: add, remove, BG; Global: style, material, weather. LPIPS: Src-LPIPS of \cref{tab:4k} of the main paper. Text: character accuracy (\%) of the text recognized by OCR in the output against that in the source, on the 17 global-edit cases with legible text. Comp.: source pasted outside the edit mask. --: not applicable, as the guided filter handles only global edits and compositing only local ones.}
  \vspace{-0.1in}
  \label{tab:supp_alt}
  \begin{tabular*}{\columnwidth}{@{\extracolsep{\fill}}lcccccc@{}}
    \toprule
    Route & Local & Global & LPIPS & Warp & Text & s \\
    \midrule
    Kiwi-Edit 720p + FlashVSR & 5.05 & 5.85 & 0.117 & 19.66 & 57.9 & 94.7 \\
    Ours 540p + bicubic & 6.52 & 6.42 & 0.089 & 9.87 & 38.4 & 14.3 \\
    Ours 540p + FlashVSR & 6.72 & 6.52 & 0.132 & 14.71 & 52.7 & 50.87 \\
    Ours 540p + SeedVR2 & 6.69 & 6.47 & 0.121 & 15.93 & 55.8 & 142.5 \\
    Ours 1080p + FlashVSR & 6.86 & 6.78 & 0.101 & 14.12 & 68.4 & 68.0 \\
    Trainable guided filter~\cite{wu2018fast} & -- & 6.53 & -- & -- & 86.3 & 17.9 \\
    HierEdit refinement~\cite{zhang2026hieredit} & 6.74 & 6.13 & 0.014 & 24.87 & 87.9 & 1{,}268.5 \\
    \midrule
    Ours 540p + FlashVSR + comp. & 6.88 & -- & 0.009 & -- & -- & 53.1 \\
    Ours 1080p + FlashVSR + comp. & 6.97 & -- & 0.009 & -- & -- & 70.2 \\
    TLK-Edit + comp. & 7.16 & -- & 0.008 & -- & -- & 114.2 \\
    Kiwi-Edit 540p + our 4K pass & 6.26 & 6.94 & 0.067 & 13.31 & 89.4 & 131.8 \\
    \midrule
    \textbf{Ours} & \textbf{7.12} & \textbf{7.57} & 0.064 & 13.04 & 91.6 & 111.87 \\
    \bottomrule
  \end{tabular*}
  \endgroup
  \vspace{-0.15in}
\end{table}

\begin{table}[t]
  \centering
  \begingroup
  \scriptsize
  \setlength{\tabcolsep}{0.9pt}
  \renewcommand{\arraystretch}{1.0}
  \caption{\textbf{Kernel ablations} (protocol of \cref{tab:ablation}, retrained on removal and on style). Seam: boundary energy relative to the source; --: not defined under global softmax. UltraImageGen-like: fixed windows reading $9\times15$ preview tokens. RIFLEx~\cite{zhao2025riflex}, entropy~\cite{jin2023training} and YaRN~\cite{peng2024yarn} scaling give 4.24 to 4.57.}
  \vspace{-0.1in}
  \label{tab:supp_abl}
  \begin{tabular*}{\columnwidth}{@{\extracolsep{\fill}}lcccccc@{}}
    \toprule
    Variant & Removal & LPIPS & Warp & Style & Seam & s \\
    \midrule
    \textbf{TLK} ($7\times12\times20$; guid.\ $9\times15$) & 8.34 & 0.076 & 12.62 & 8.47 & 1.01 & 111.87 \\
    \midrule
    Global linear states, local softmax & 6.58 & 0.118 & 13.46 & 6.91 & 1.04 & 93.6 \\
    \quad only the target state global & 6.91 & 0.104 & 13.12 & 7.12 & 1.03 & 105.8 \\
    \quad only the source state global & 7.95 & 0.112 & 13.27 & 8.03 & 1.03 & 106.4 \\
    Local linear states, global softmax & 4.71 & 0.164 & 13.74 & 5.12 & -- & 288.3 \\
    Global attention (w/o TLK) & 3.82 & 0.251 & 13.91 & 4.26 & -- & 289.5 \\
    \quad + RoPE rescaled to the training range & 4.63 & 0.207 & 14.38 & 5.02 & -- & 289.5 \\
    \quad + tuned on native 4K (source$\to$source) & 5.36 & 0.142 & 13.87 & 5.71 & -- & 289.5 \\
    Tiled 1080p inference + preview & 7.58 & 0.085 & 14.36 & 7.83 & 1.14 & 219.8 \\
    Fixed windows & 7.66 & 0.082 & 13.38 & 7.74 & 1.27 & 101.6 \\
    Shifted windows & 7.84 & 0.081 & 13.21 & 7.96 & 1.17 & 102.5 \\
    UltraImageGen-like windows & 7.71 & 0.091 & 13.62 & 7.84 & 1.06 & 128.6 \\
    Box $7\times9\times15$ & 8.17 & 0.077 & 12.81 & 8.29 & 1.02 & 106.5 \\
    Box $7\times17\times30$ & 8.29 & 0.078 & 12.70 & 8.51 & 1.01 & 125.6 \\
    Guidance: whole preview & 7.92 & 0.172 & 27.88 & 7.71 & 1.02 & 143.6 \\
    Guidance noise: none & 7.89 & 0.113 & 12.98 & 8.02 & 1.02 & 111.87 \\
    w/o preview pass & 5.19 & 0.084 & 13.27 & 6.07 & 1.03 & 98.1 \\
    \bottomrule
  \end{tabular*}
  \endgroup
  \vspace{-0.15in}
\end{table}

All upsampling routes in \cref{tab:supp_alt} start from a low-resolution decision; the strongest is our own model editing at 1080p, which TLK-Edit leads mostly on global edits.
Compositing brings local edits of that route close to TLK-Edit (6.97 against 7.12) but needs a mask and does not apply to global edits; guided upsamplers keep structure but not the requested texture.
In \cref{tab:supp_abl}, local linear states add 1.76 on removal and 1.56 on style over global ones, remedies for global attention that keep every key stay far below TLK, and reading the whole preview more than doubles the warp error.
Trained with the full recipe, the moving box leads shifted windows by 0.38 [0.22, 0.55] on TLK-4K Bench, removes their seams (1.01 against 1.17) and leads by 0.58 at 8K.
Detail comes from the native source: with preview, weights and noise fixed, a source limited to 1080p lowers text accuracy from 91.6\% to 71.3\%.
The full model scores higher at 4K than at 1080p (8.34 against 8.15) because the judge sees both at about 2K and the fixed $32\times$ VAE keeps more of the preserved content at 4K: EQ and BC rise (2.62 to 2.70, 2.69 to 2.78), PF does not.
Without retraining, the same model edits TLK-4K Bench resized to 1440p (7.31) and 5K (7.29), center-cropped to 21:9 (7.30), and 30 portrait clips (7.12); 8K uses the 12 clips whose masters exceed 4K (7.02). On 97 and 145 frames of the same masters (judge frames 1, 33, 65, 97 or 1, 49, 97, 145) it scores 7.27 and 7.16, above editing overlapping 49-frame chunks (7.12, 6.95); with the preview zeroed at inference it scores 5.62.
The same backbone with global attention, trained identically, scores 7.05 on EditVerseBench against 7.13, so TLK keeps the editing quality of the backbone at conventional resolution, and Wan~2.2-5B fine-tuned with our data, recipe and token-sized boxes scores 6.91 on TLK-4K Bench with TLK against 3.64 with global attention.

\section{Implementation and Data}
\label{sec:supp_train}
Training starts from SANA-Video 2.0 (5B, 720p) and updates all parameters with AdamW at $2\times10^{-5}$ (BF16), batch 32 on 32 A100 GPUs for 10{,}000 steps, flow shift 6, tasks (i) to (iii) with probability $\frac13$ each, and guidance noise $\mathcal{U}[0.1,0.3]$ with probability 0.75; inference uses DPM-Solver with 50 / 50 steps, flow shift 12 and CFG 4.5.
The data are pairs from Kiwi-Edit, OpenVE-3M and Zhang \etal~\cite{zhang2025region}, and 38.9K in-house licensed native 1080p pairs; the 1080p tasks draw from the in-house pairs and from resized public pairs.
Trained on public data only, TLK-Edit scores 7.02 on TLK-4K Bench and 7.04 on EditVerseBench, and still leads its own 1080p route by 0.45 [0.20, 0.70].

\section{Limitations}
\label{sec:supp_failures}
TLK-Edit is limited by the absence of native 4K training data. Native 4K edit pairs would likely improve it further, but building them takes considerable effort: licensed 4K footage, edits that hold up at 4K, and checking every pair at full resolution.
Under large motion, preserved content can smear where the motion is largest (\cref{fig:supp_failure_motion}).

\clearpage

\begin{figure*}[p]
  \centering
  \begin{minipage}[t]{0.495\textwidth}\centering
    \includegraphics[width=\linewidth]{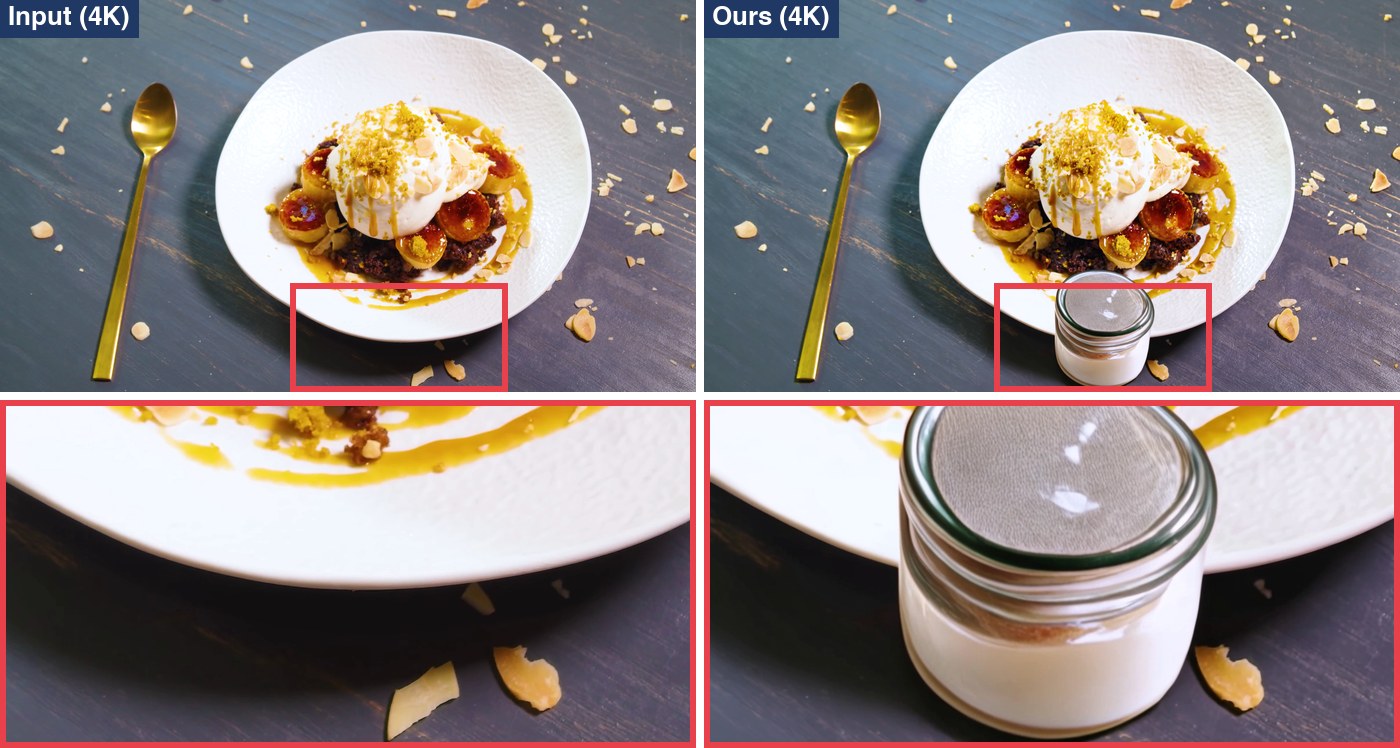}\\[1pt]
    {\footnotesize\itshape ``Place a small glass jar next to the dessert plate.''}
  \end{minipage}\hfill
  \begin{minipage}[t]{0.495\textwidth}\centering
    \includegraphics[width=\linewidth]{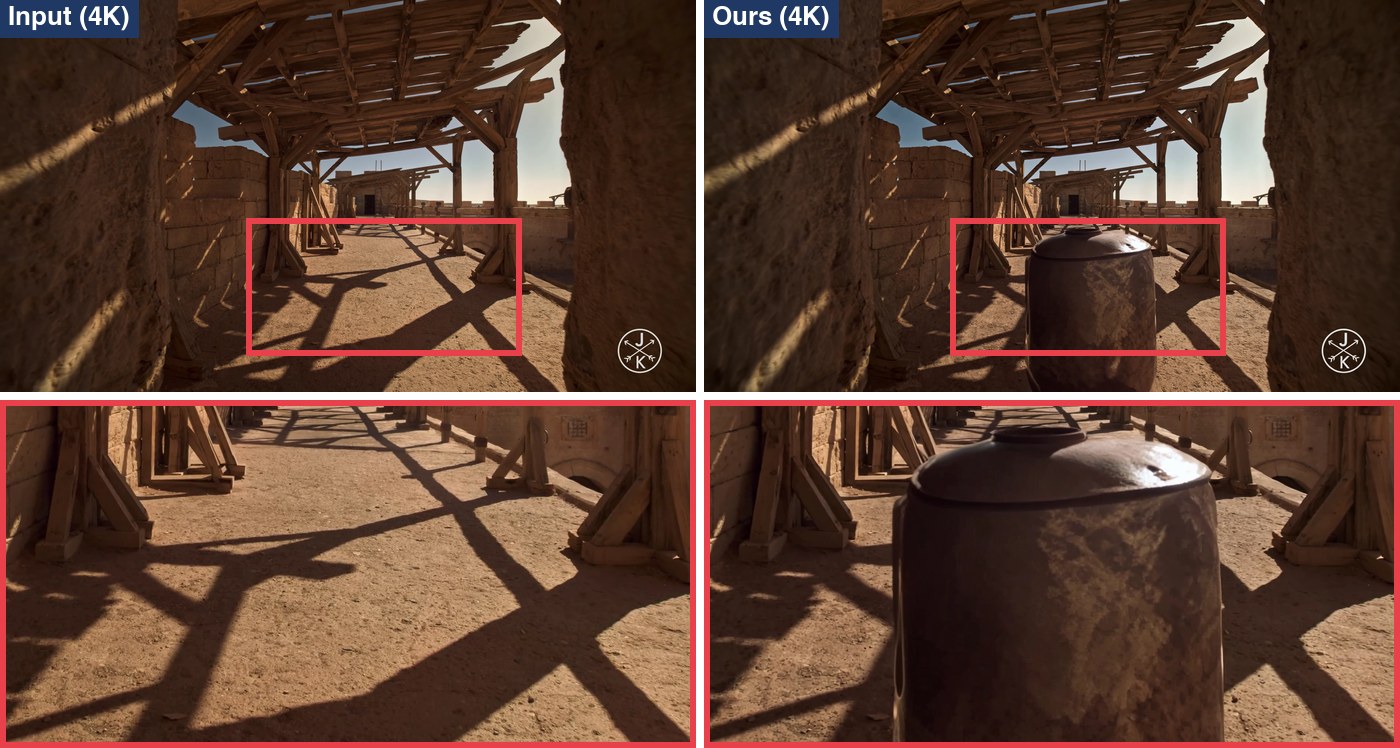}\\[1pt]
    {\footnotesize\itshape ``Set a large clay jar in the middle of the covered path.''}
  \end{minipage}
  \\[6pt]
  \begin{minipage}[t]{0.495\textwidth}\centering
    \includegraphics[width=\linewidth]{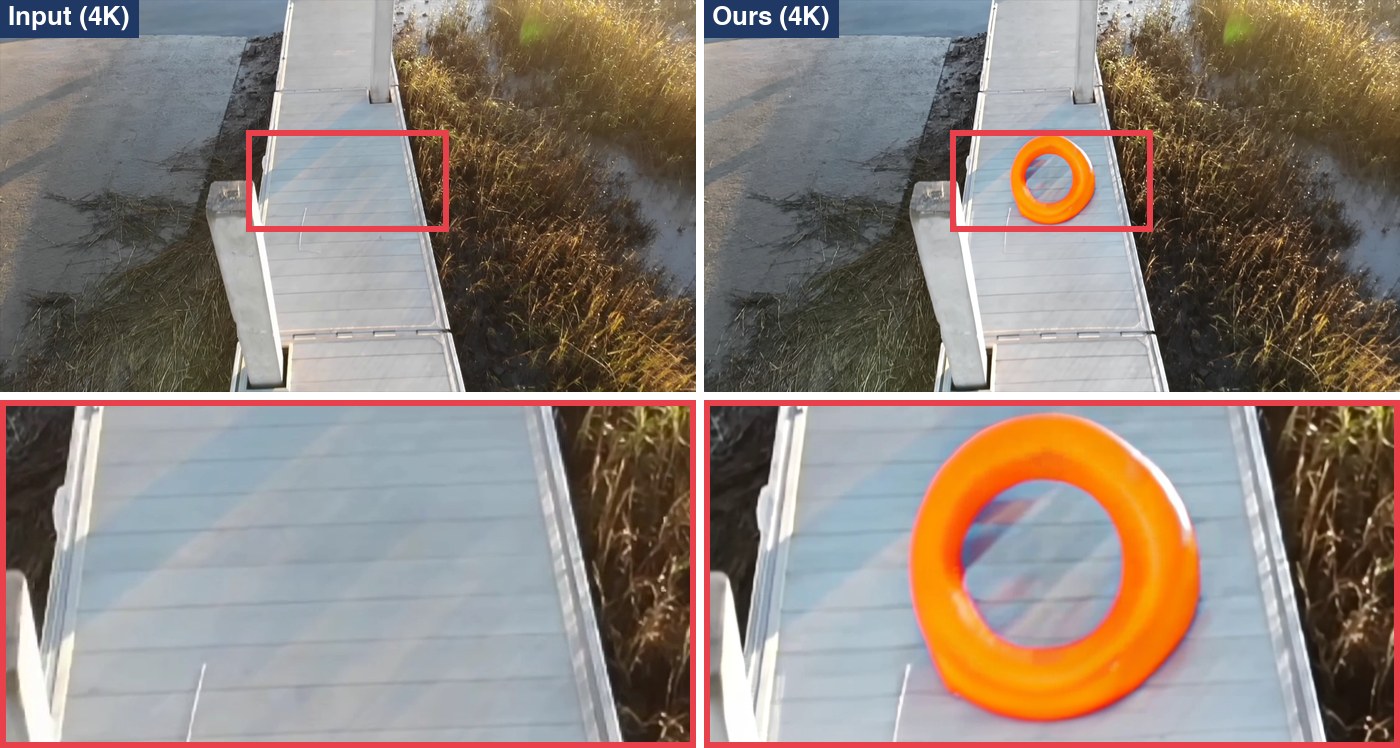}\\[1pt]
    {\footnotesize\itshape ``Lay an orange life ring flat on the boardwalk.''}
  \end{minipage}\hfill
  \begin{minipage}[t]{0.495\textwidth}\centering
    \includegraphics[width=\linewidth]{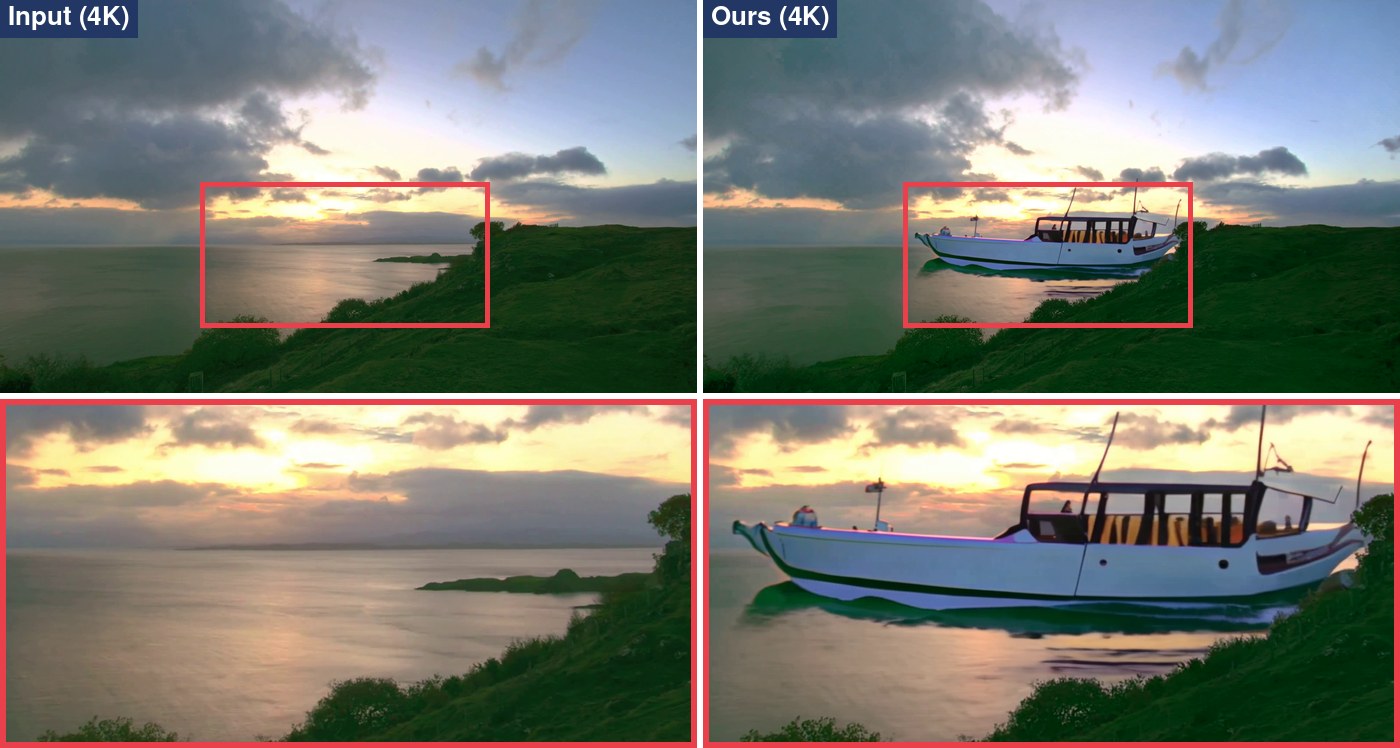}\\[1pt]
    {\footnotesize\itshape ``Bring a small cruise boat into the bay at sunset.''}
  \end{minipage}
  \\[6pt]
  \begin{minipage}[t]{0.495\textwidth}\centering
    \includegraphics[width=\linewidth]{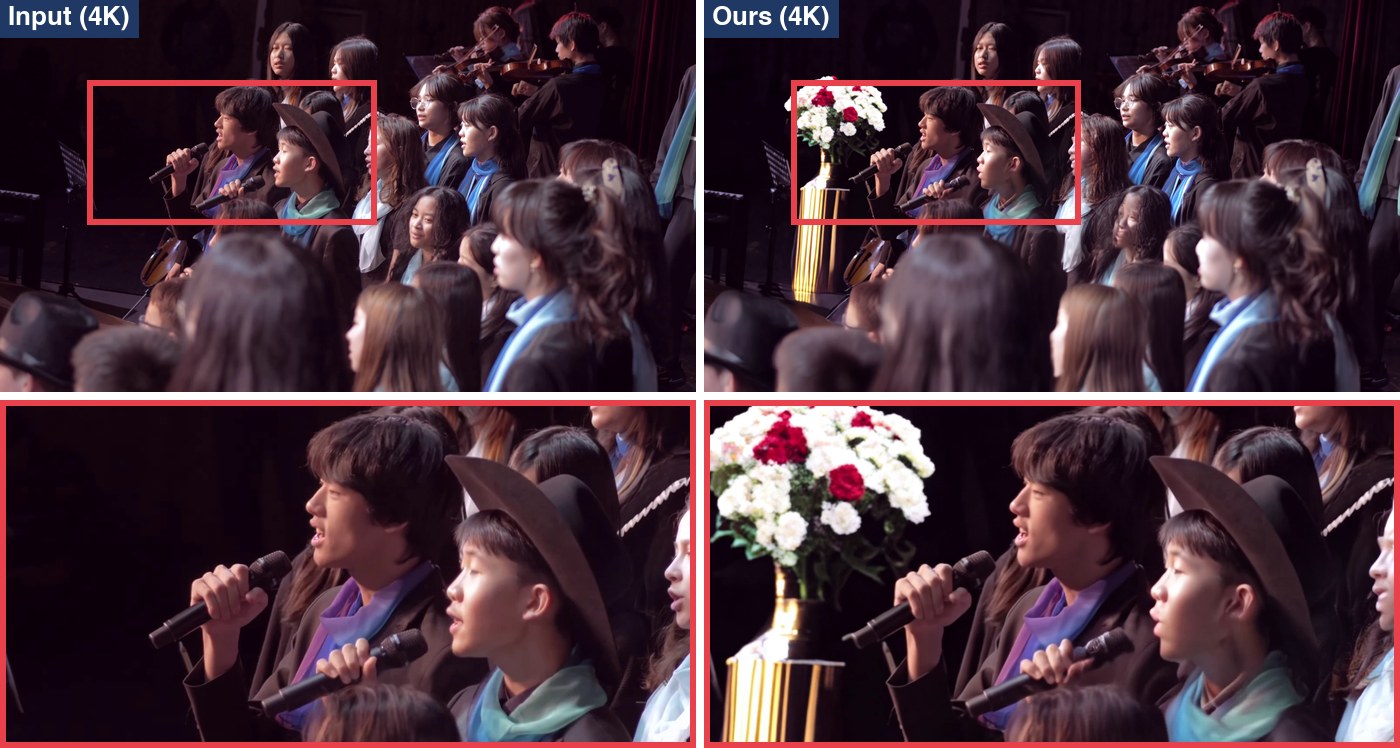}\\[1pt]
    {\footnotesize\itshape ``Add a tall gold vase of red and white flowers beside the singers.''}
  \end{minipage}\hfill
  \begin{minipage}[t]{0.495\textwidth}\centering
    \includegraphics[width=\linewidth]{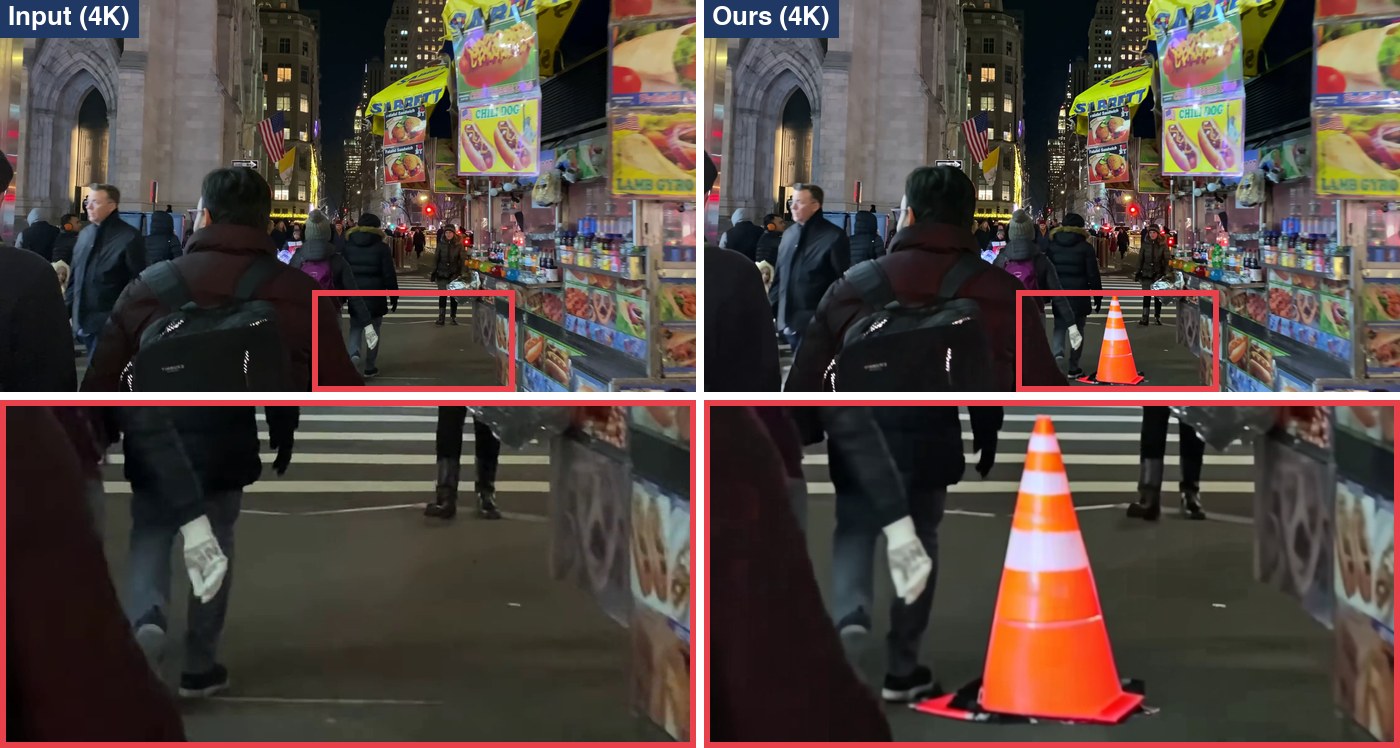}\\[1pt]
    {\footnotesize\itshape ``Stand an orange traffic cone on the busy street at night.''}
  \end{minipage}

  \caption{\textbf{Additional results: add edits (1/2).} Results from our 4K evaluation pool; frame 25 of 49. Input and our output at 4K, with native-resolution zoom-ins of the red box below.}
  \label{fig:supp_gallery_add_1}
\end{figure*}

\begin{figure*}[p]
  \centering
  \begin{minipage}[t]{0.495\textwidth}\centering
    \includegraphics[width=\linewidth]{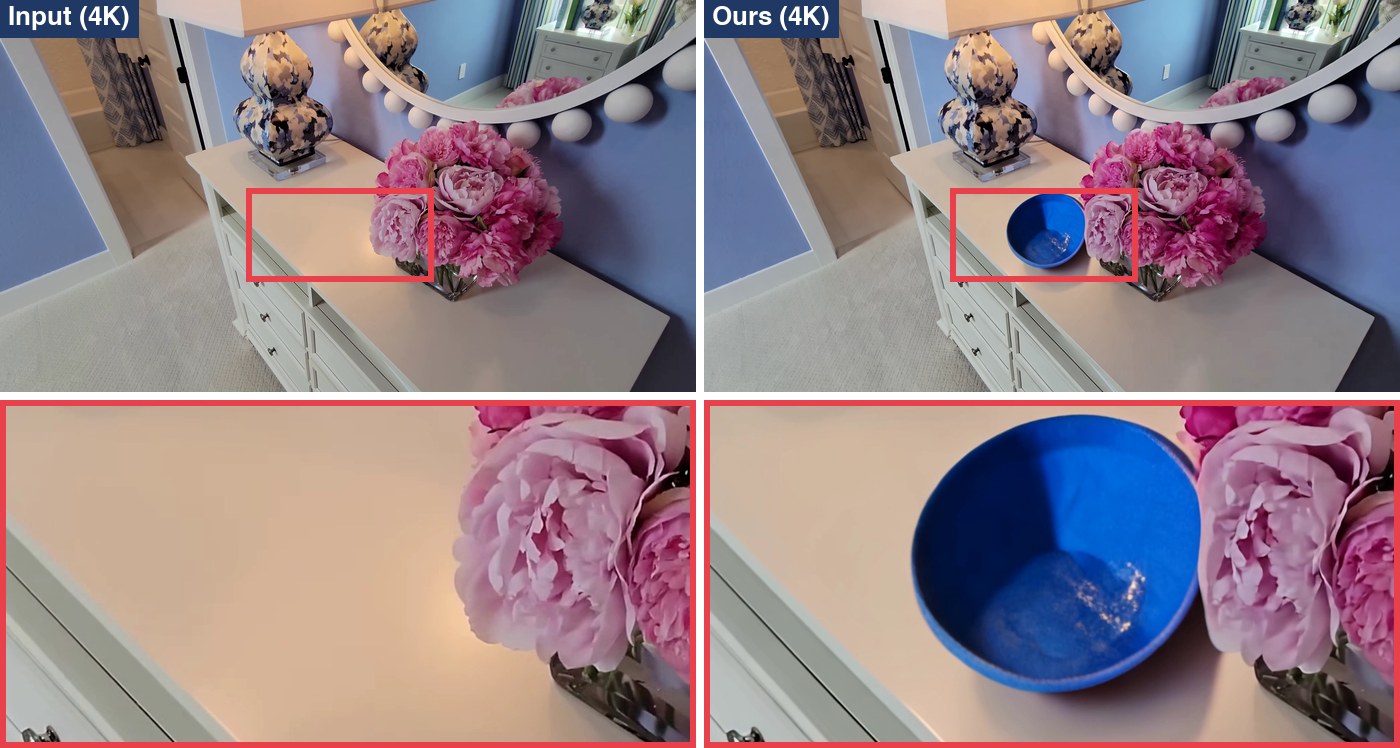}\\[1pt]
    {\footnotesize\itshape ``Put a blue bowl on the white cabinet next to the flowers.''}
  \end{minipage}\hfill
  \begin{minipage}[t]{0.495\textwidth}\centering
    \includegraphics[width=\linewidth]{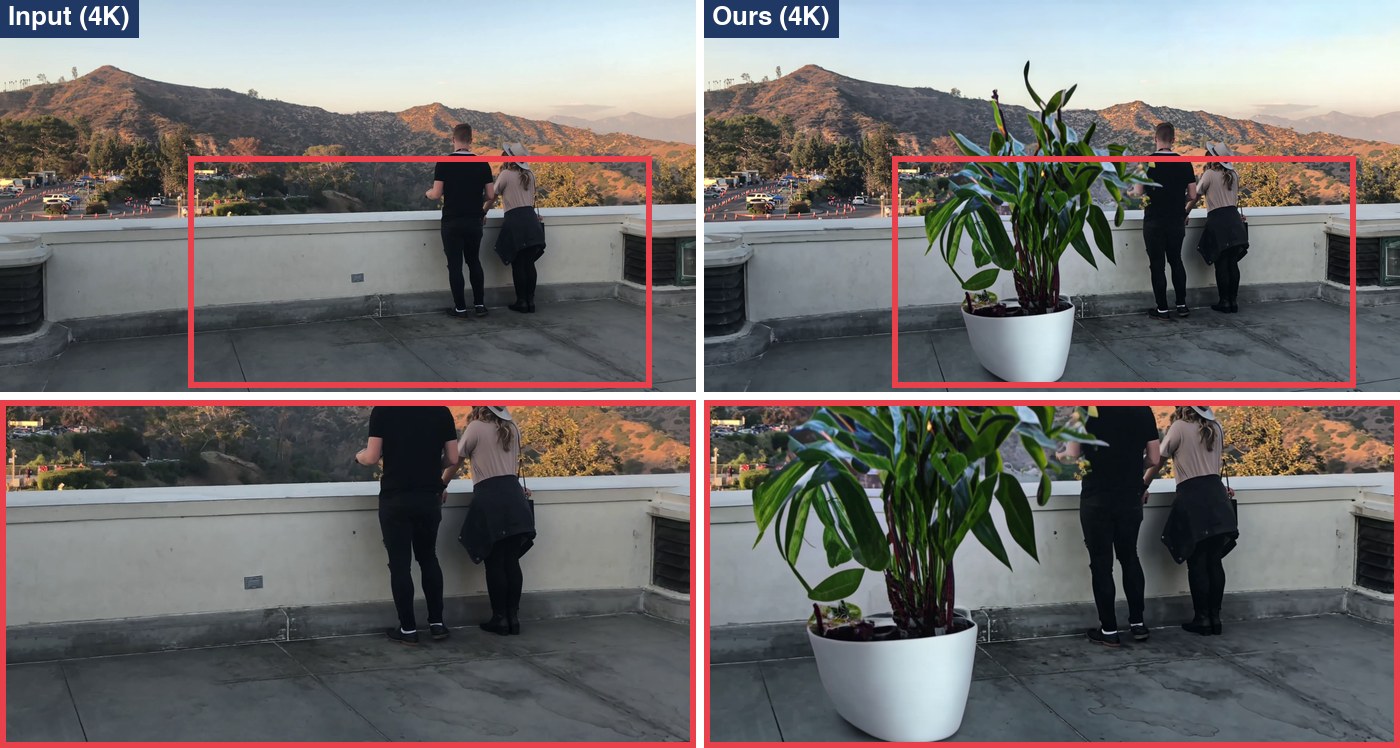}\\[1pt]
    {\footnotesize\itshape ``Insert a potted plant on the rooftop next to the couple.''}
  \end{minipage}
  \\[6pt]
  \begin{minipage}[t]{0.495\textwidth}\centering
    \includegraphics[width=\linewidth]{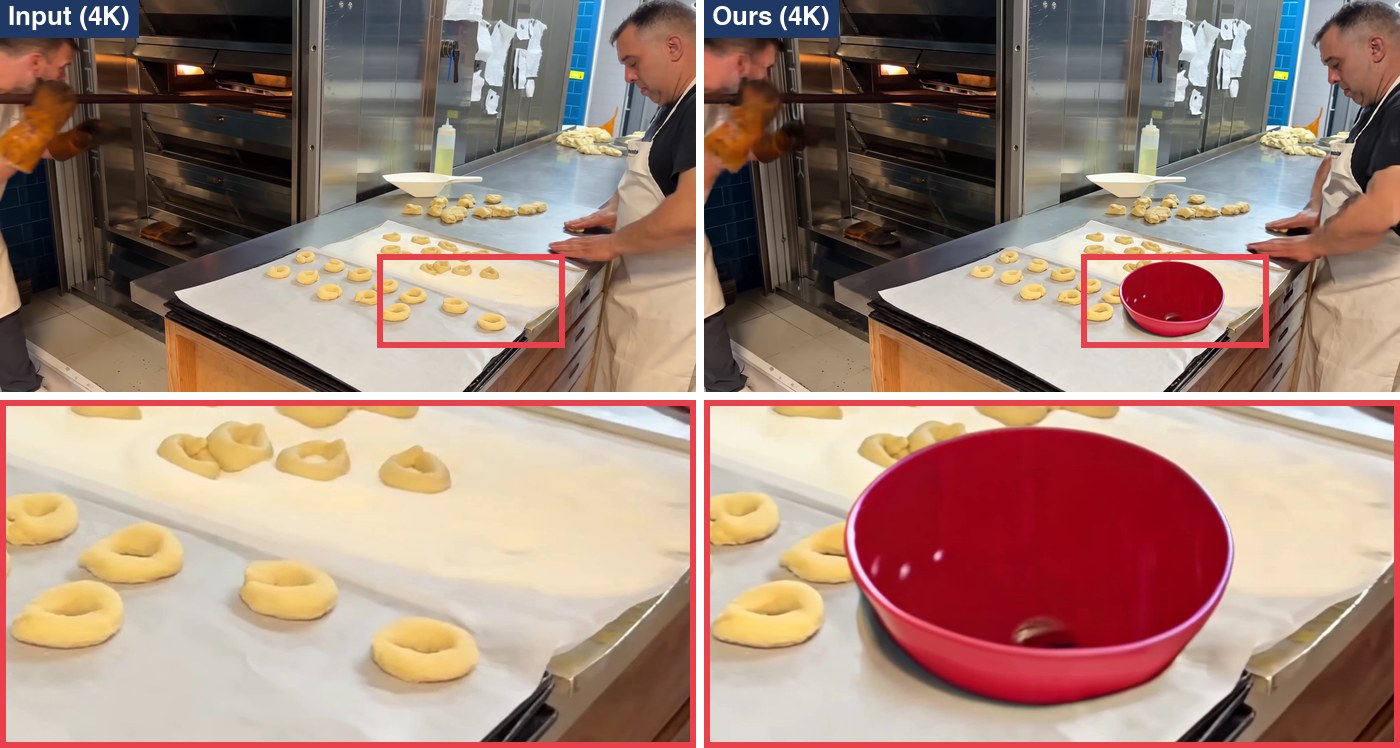}\\[1pt]
    {\footnotesize\itshape ``Set a red mixing bowl on the baking tray.''}
  \end{minipage}\hfill
  \begin{minipage}[t]{0.495\textwidth}\centering
    \includegraphics[width=\linewidth]{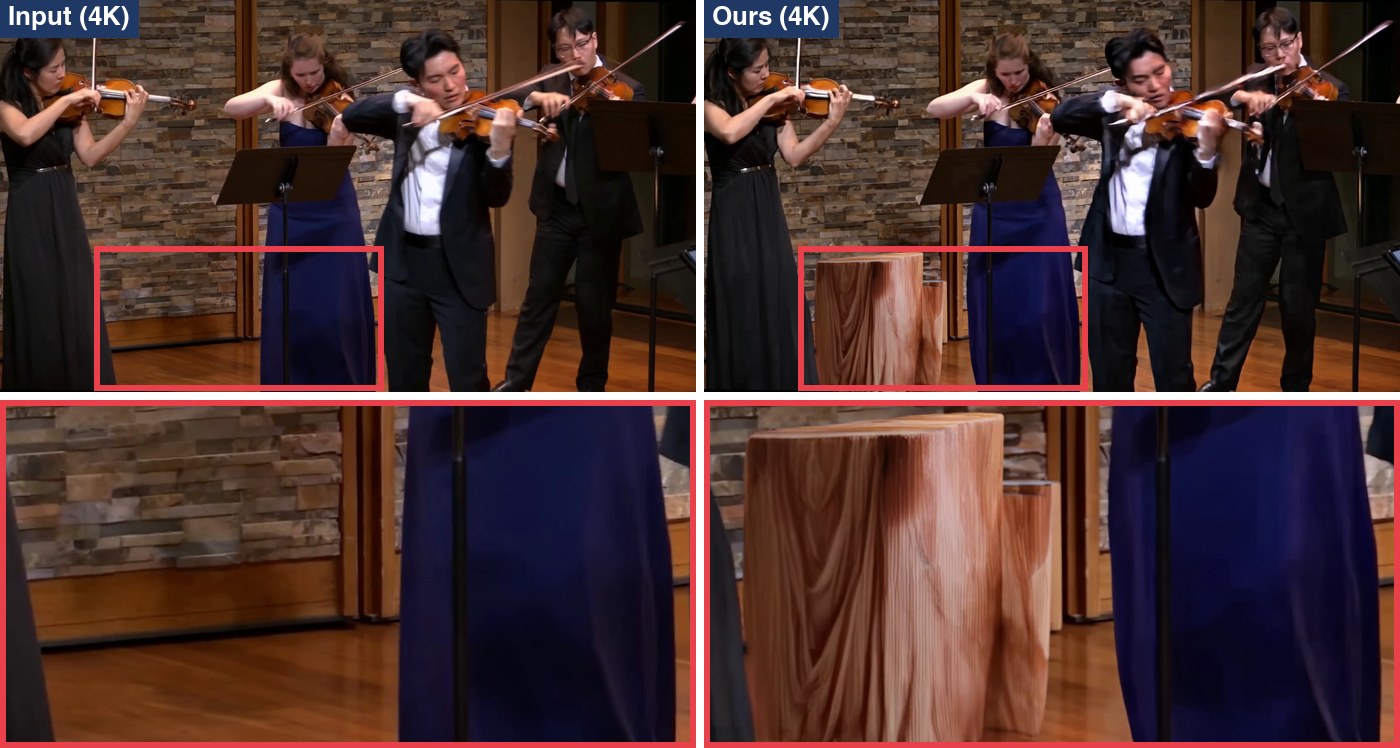}\\[1pt]
    {\footnotesize\itshape ``Place a small wooden stool beside the violinists.''}
  \end{minipage}
  \\[6pt]
  \begin{minipage}[t]{0.495\textwidth}\centering
    \includegraphics[width=\linewidth]{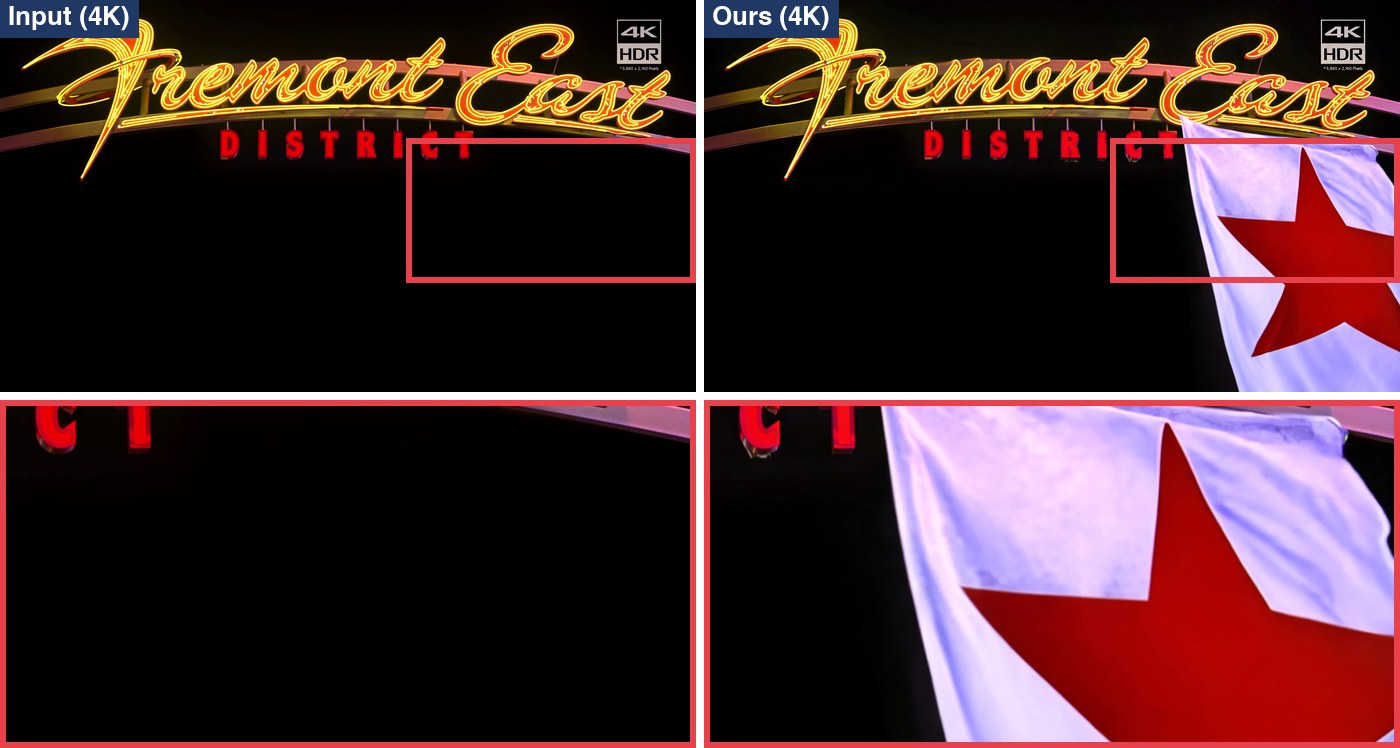}\\[1pt]
    {\footnotesize\itshape ``Add a flag.''}
  \end{minipage}\hfill
  \begin{minipage}[t]{0.495\textwidth}\centering
    \includegraphics[width=\linewidth]{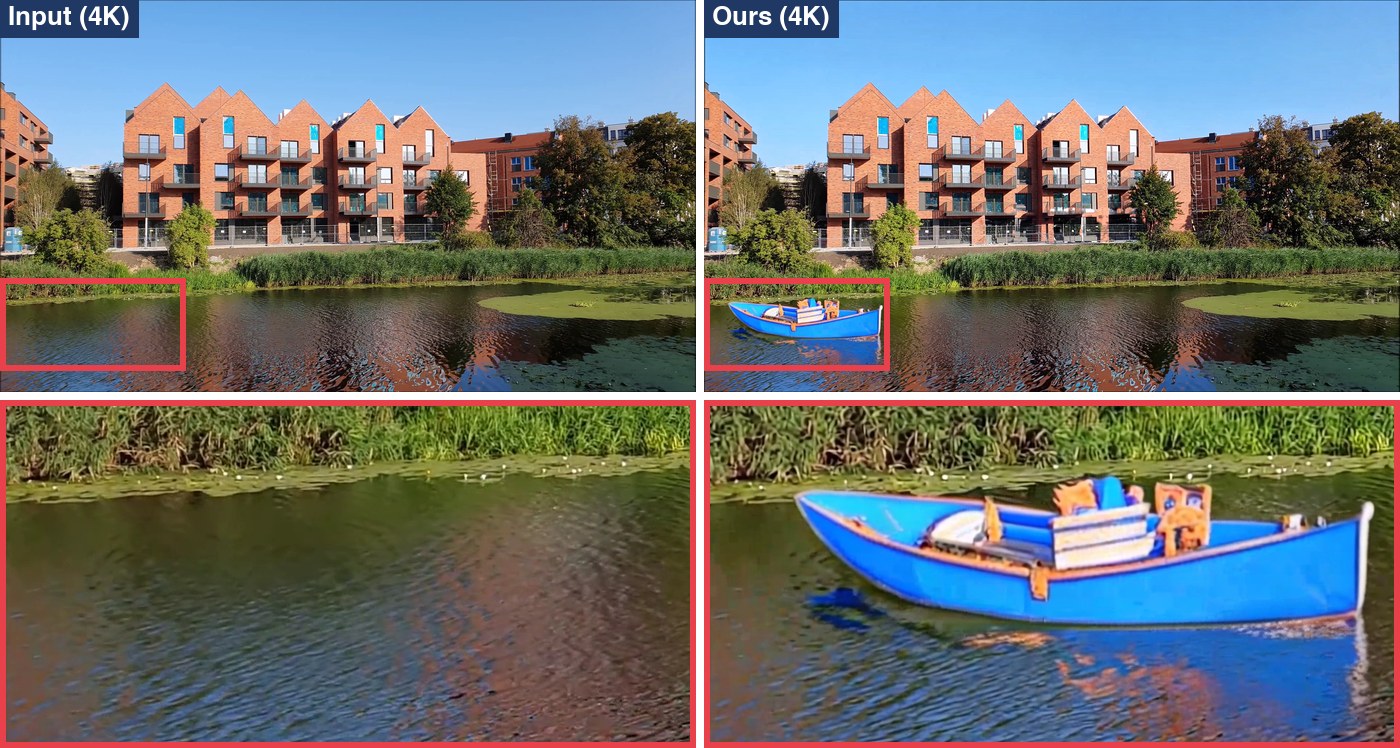}\\[1pt]
    {\footnotesize\itshape ``Add a small blue boat on the left side of the water.''}
  \end{minipage}

  \caption{\textbf{Additional results: add edits (2/2).} Input and our output at 4K, with native-resolution zoom-ins of the red box below.}
  \label{fig:supp_gallery_add_2}
\end{figure*}

\begin{figure*}[p]
  \centering
  \begin{minipage}[t]{0.495\textwidth}\centering
    \includegraphics[width=\linewidth]{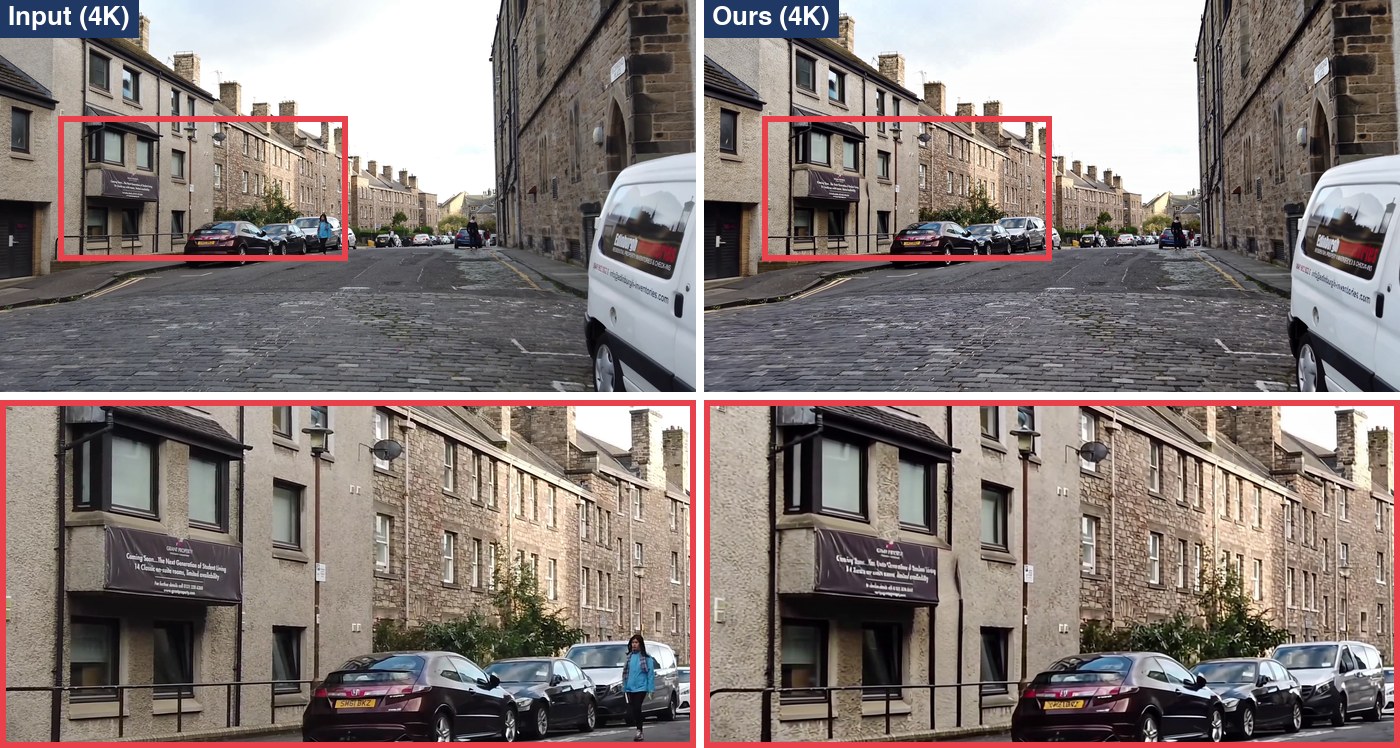}\\[1pt]
    {\footnotesize\itshape ``Erase the distant walker in the blue jacket from the street.''}
  \end{minipage}\hfill
  \begin{minipage}[t]{0.495\textwidth}\centering
    \includegraphics[width=\linewidth]{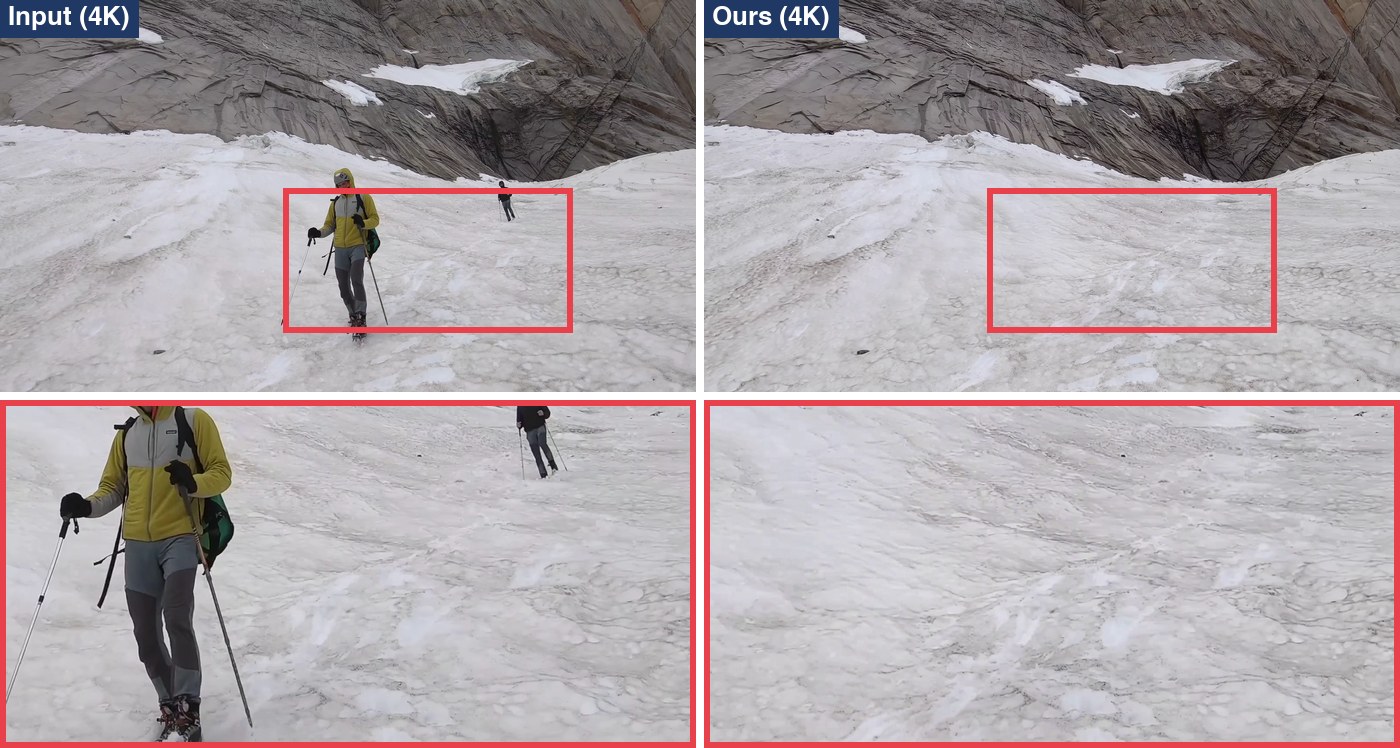}\\[1pt]
    {\footnotesize\itshape ``Get rid of both hikers and their poles on the snow.''}
  \end{minipage}
  \\[6pt]
  \begin{minipage}[t]{0.495\textwidth}\centering
    \includegraphics[width=\linewidth]{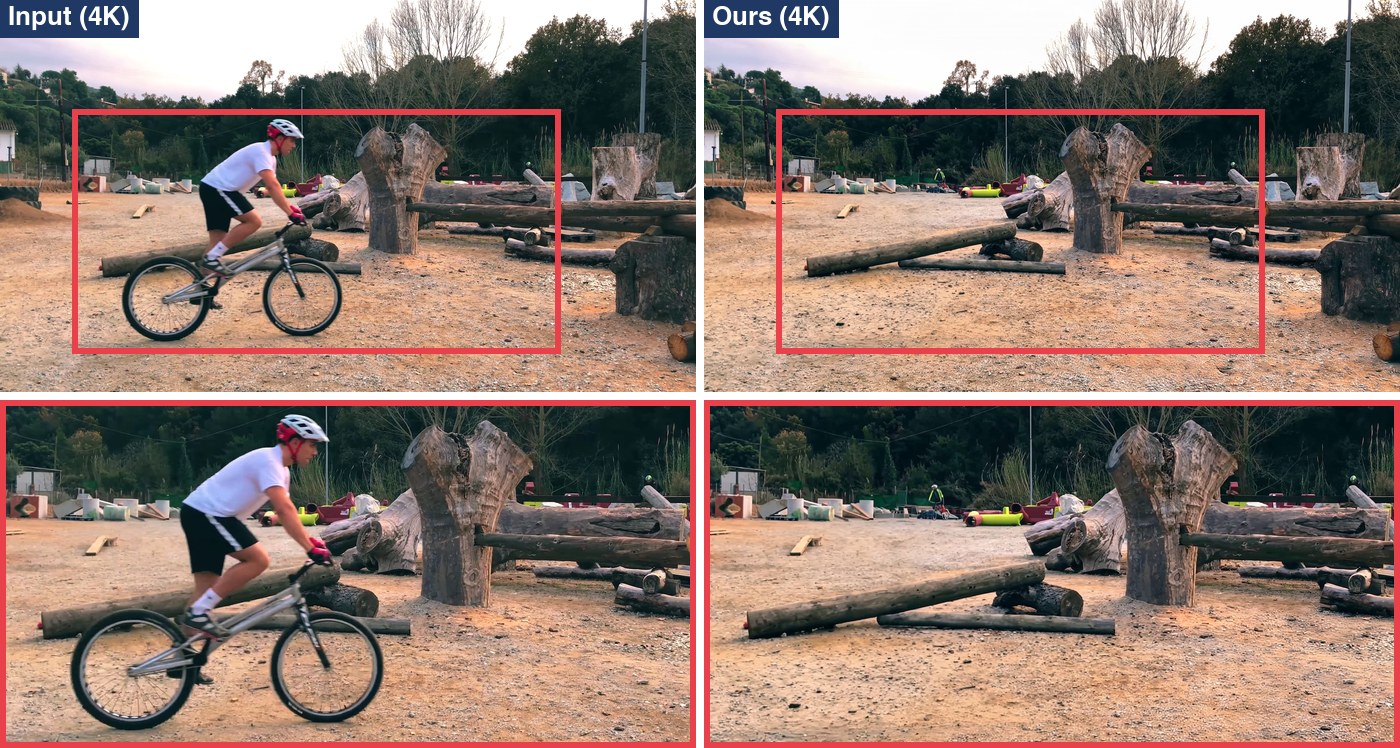}\\[1pt]
    {\footnotesize\itshape ``Take out the rider in the white shirt and his bike.''}
  \end{minipage}\hfill
  \begin{minipage}[t]{0.495\textwidth}\centering
    \includegraphics[width=\linewidth]{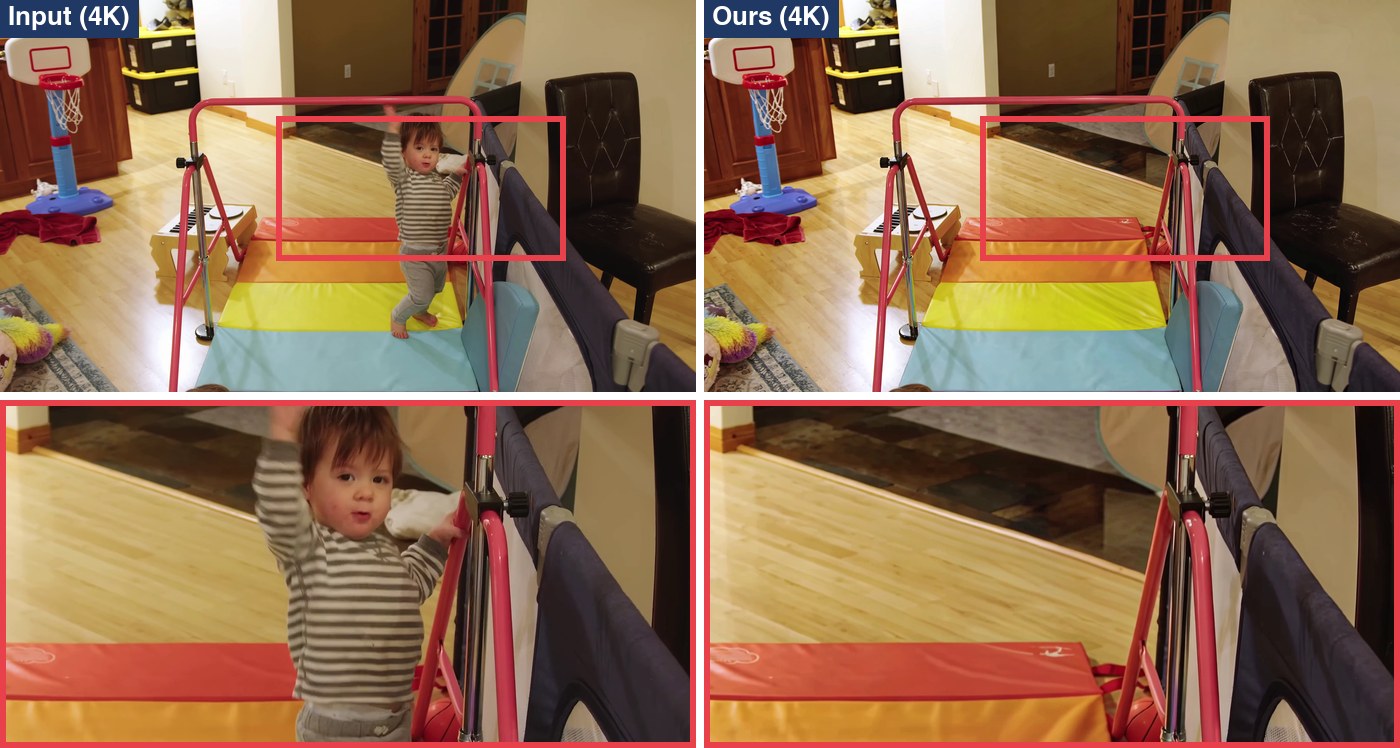}\\[1pt]
    {\footnotesize\itshape ``Remove the toddler standing inside the pink play frame.''}
  \end{minipage}
  \\[6pt]
  \begin{minipage}[t]{0.495\textwidth}\centering
    \includegraphics[width=\linewidth]{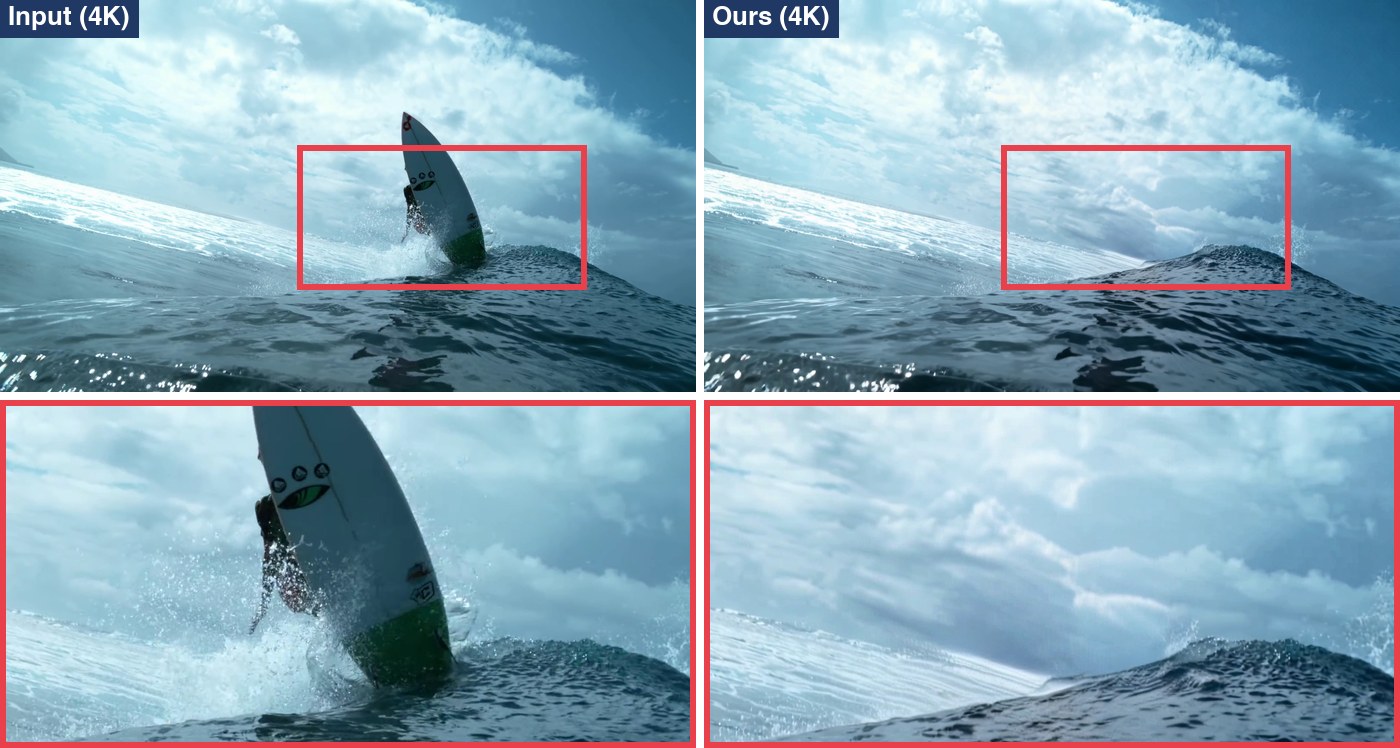}\\[1pt]
    {\footnotesize\itshape ``Remove the surfer and the board from the wave.''}
  \end{minipage}\hfill
  \begin{minipage}[t]{0.495\textwidth}\centering
    \includegraphics[width=\linewidth]{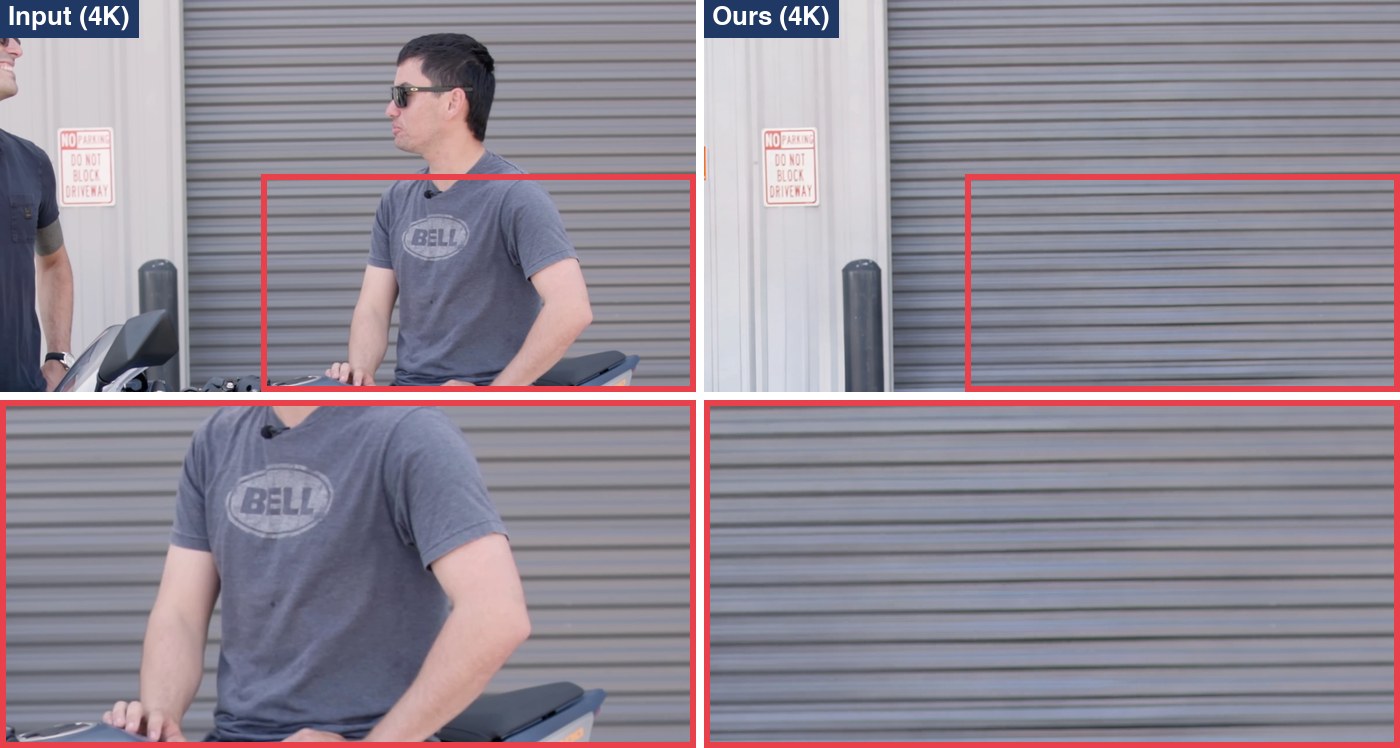}\\[1pt]
    {\footnotesize\itshape ``Take away the two men and the motorbike in front of the garage door.''}
  \end{minipage}

  \caption{\textbf{Additional results: remove edits (1/2).} Input and our output at 4K, with native-resolution zoom-ins of the red box below.}
  \label{fig:supp_gallery_remove_1}
\end{figure*}

\begin{figure*}[p]
  \centering
  \begin{minipage}[t]{0.495\textwidth}\centering
    \includegraphics[width=\linewidth]{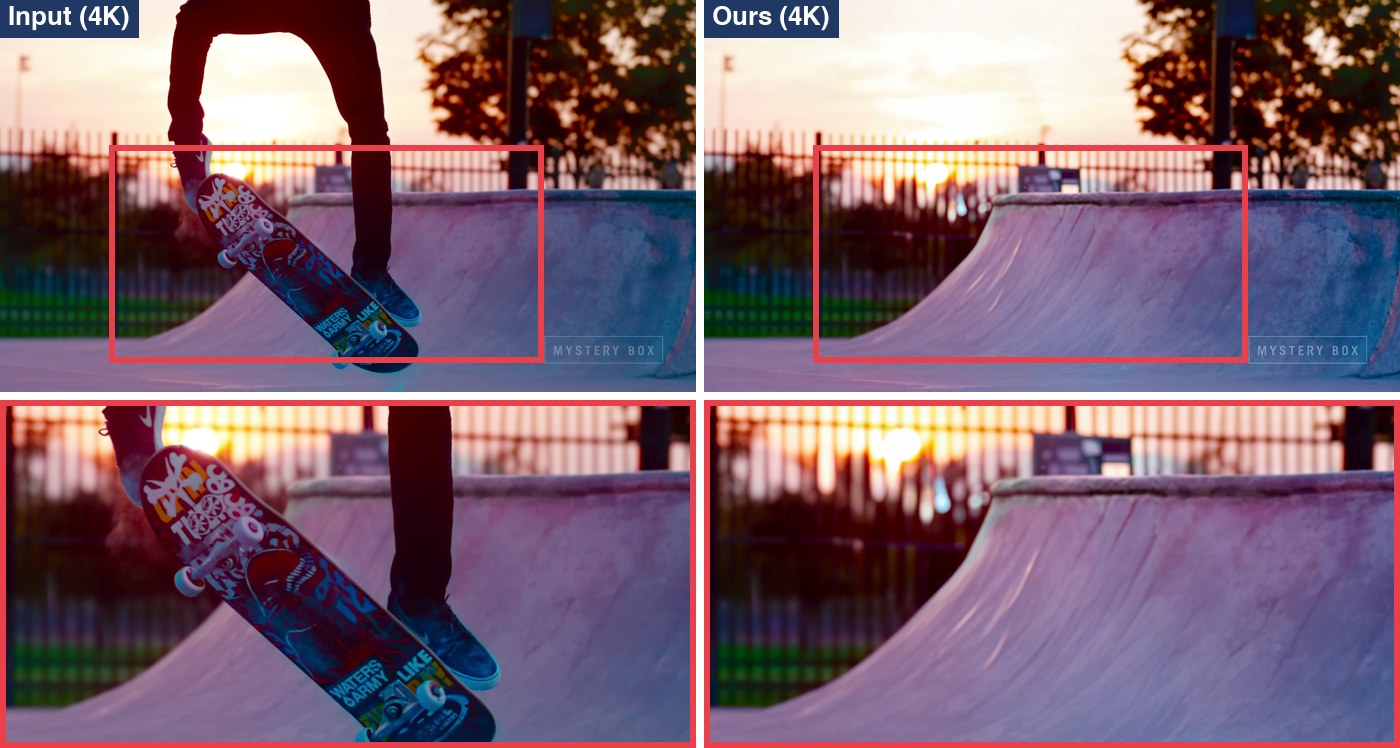}\\[1pt]
    {\footnotesize\itshape ``Delete the skater and the skateboard at the top left.''}
  \end{minipage}\hfill
  \begin{minipage}[t]{0.495\textwidth}\centering
    \includegraphics[width=\linewidth]{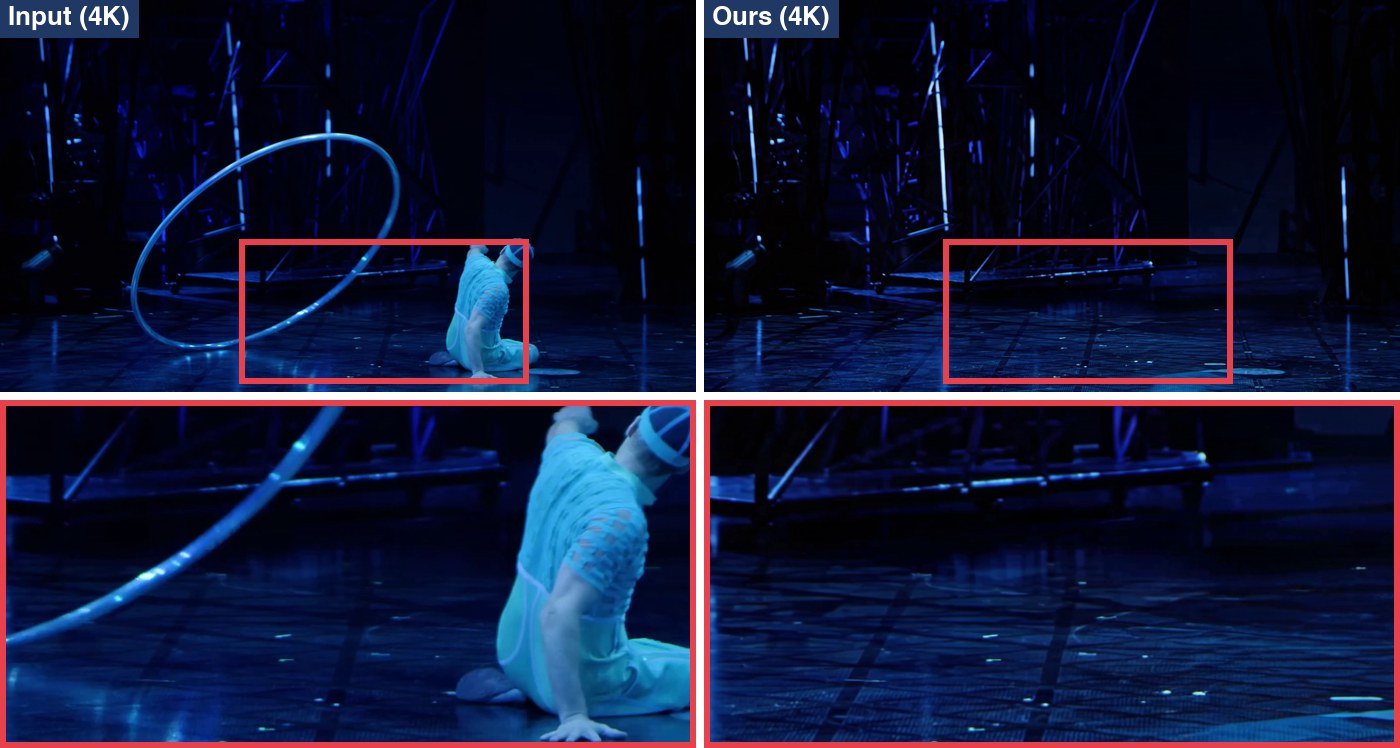}\\[1pt]
    {\footnotesize\itshape ``Clear the dancer and the large hoop from the stage.''}
  \end{minipage}
  \\[6pt]
  \begin{minipage}[t]{0.495\textwidth}\centering
    \includegraphics[width=\linewidth]{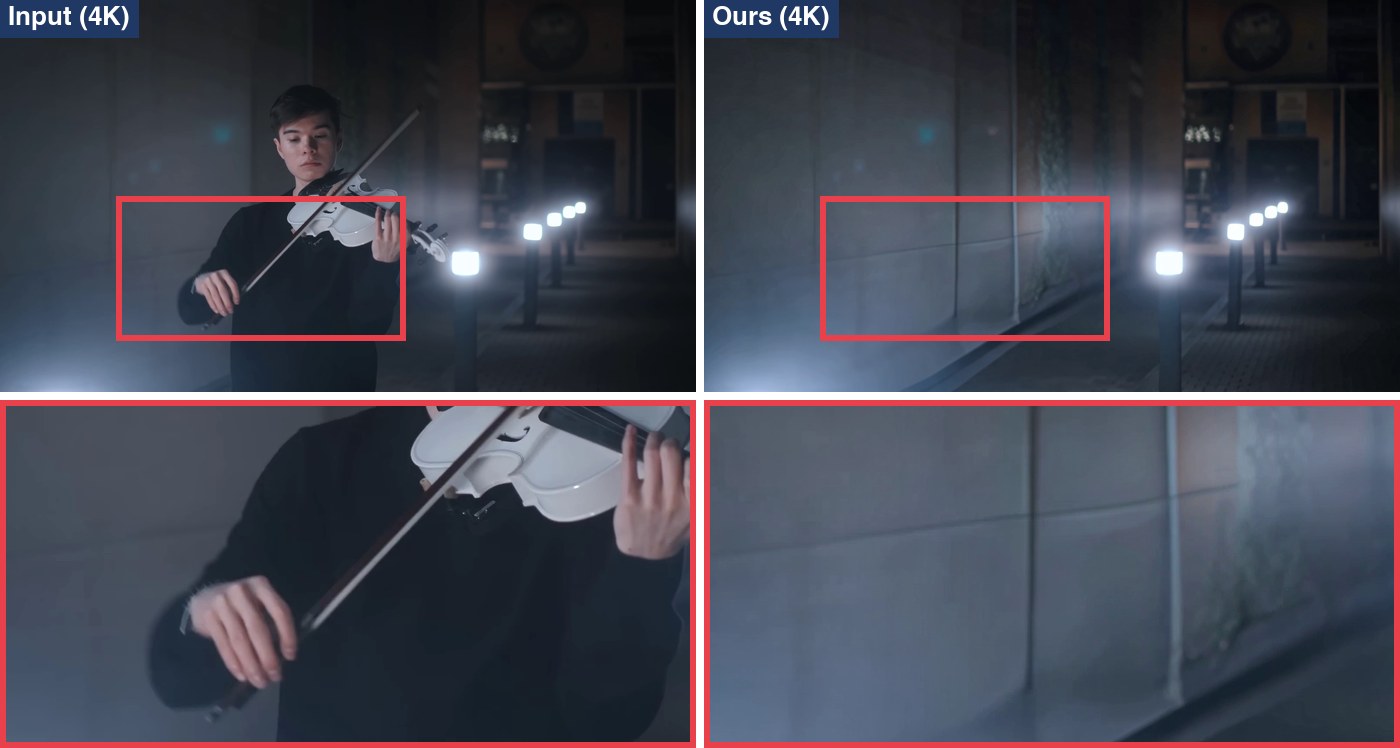}\\[1pt]
    {\footnotesize\itshape ``Cut the young violinist and his violin out of the night scene.''}
  \end{minipage}\hfill
  \begin{minipage}[t]{0.495\textwidth}\centering
    \includegraphics[width=\linewidth]{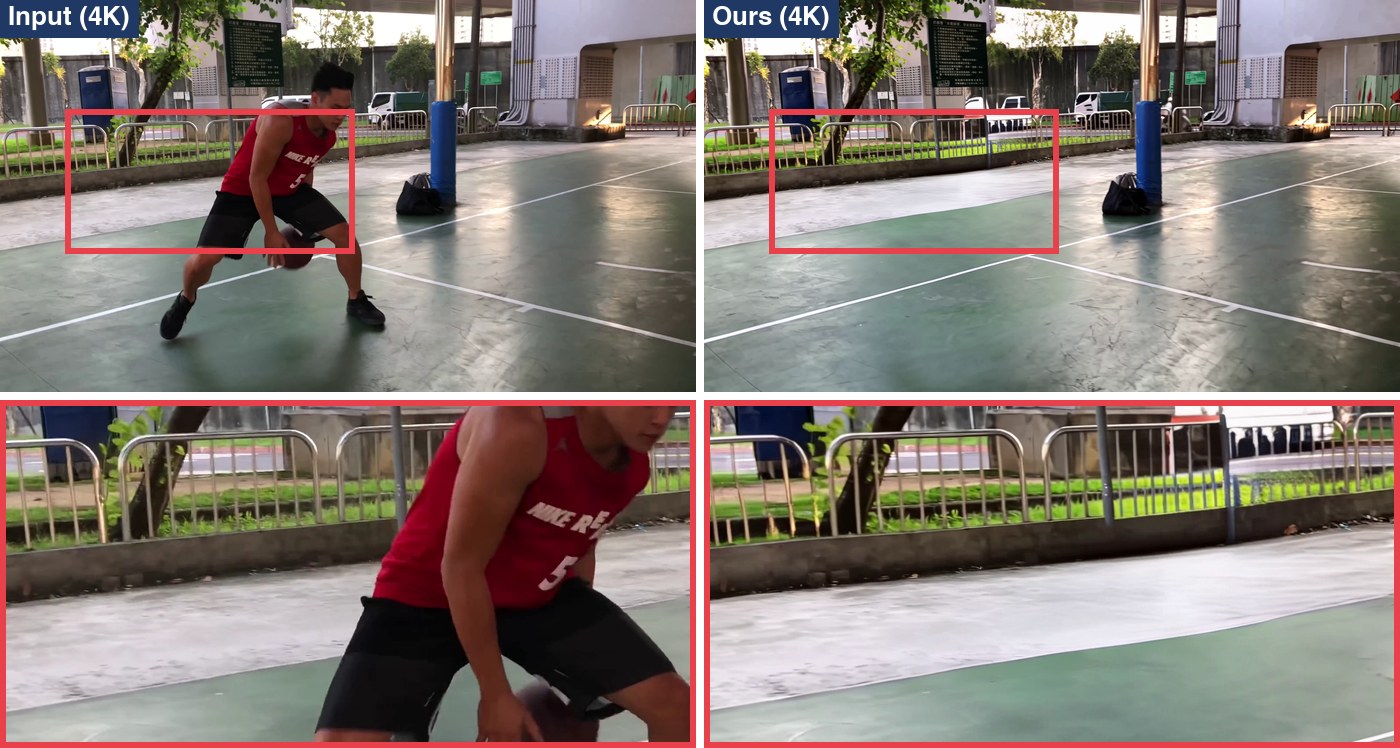}\\[1pt]
    {\footnotesize\itshape ``Erase the basketball player and the ball from the court.''}
  \end{minipage}
  \\[6pt]
  \begin{minipage}[t]{0.495\textwidth}\centering
    \includegraphics[width=\linewidth]{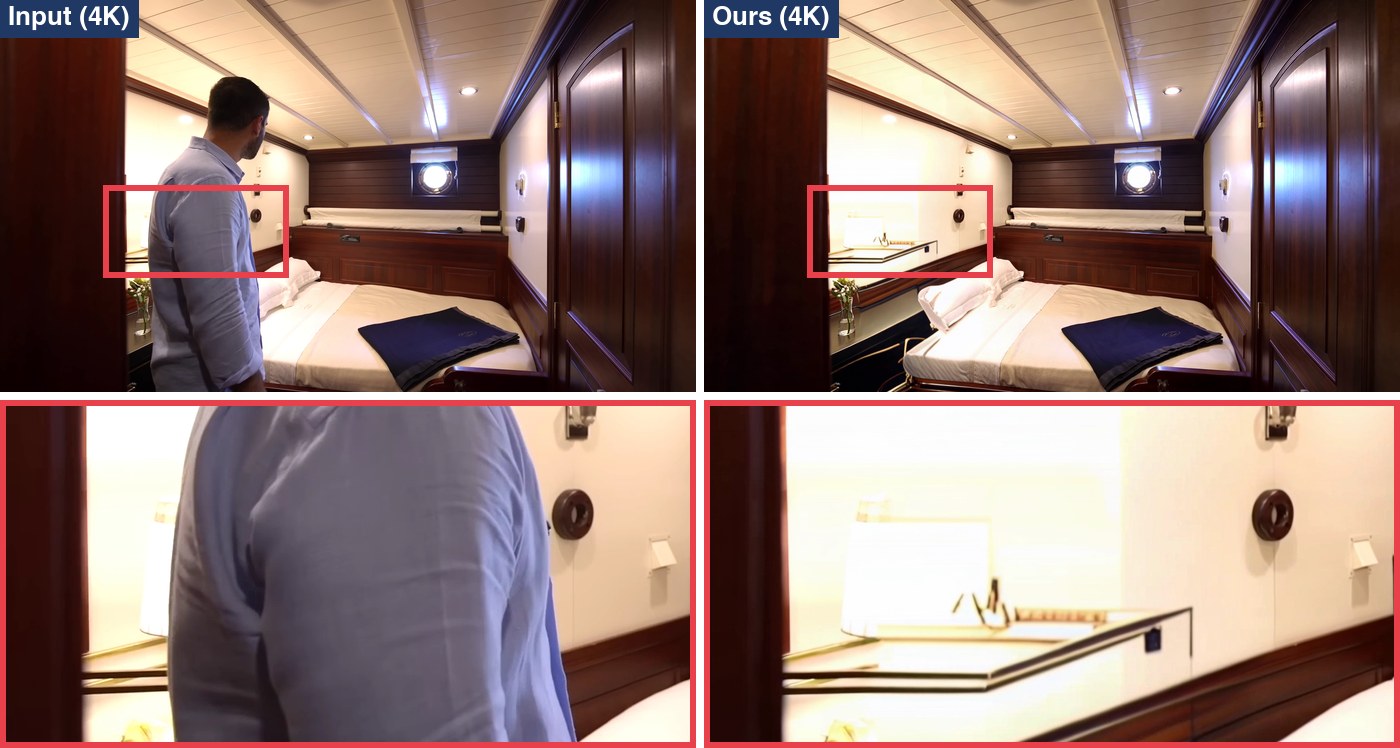}\\[1pt]
    {\footnotesize\itshape ``Remove the person and fill in what was behind them.''}
  \end{minipage}\hfill
  \begin{minipage}[t]{0.495\textwidth}\centering
    \includegraphics[width=\linewidth]{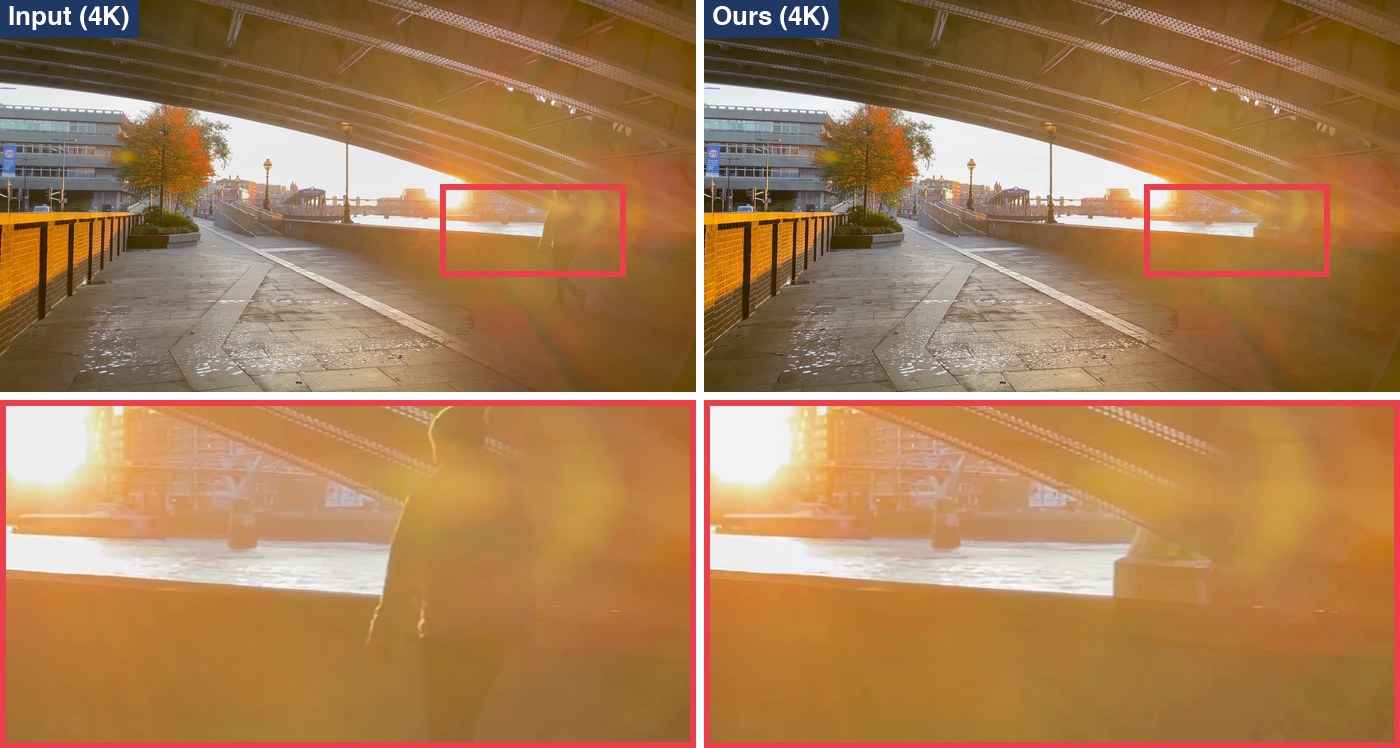}\\[1pt]
    {\footnotesize\itshape ``Remove the person walking next to the wall by the river.''}
  \end{minipage}

  \caption{\textbf{Additional results: remove edits (2/2).} Input and our output at 4K, with native-resolution zoom-ins of the red box below.}
  \label{fig:supp_gallery_remove_2}
\end{figure*}

\begin{figure*}[p]
  \centering
  \begin{minipage}[t]{0.495\textwidth}\centering
    \includegraphics[width=\linewidth]{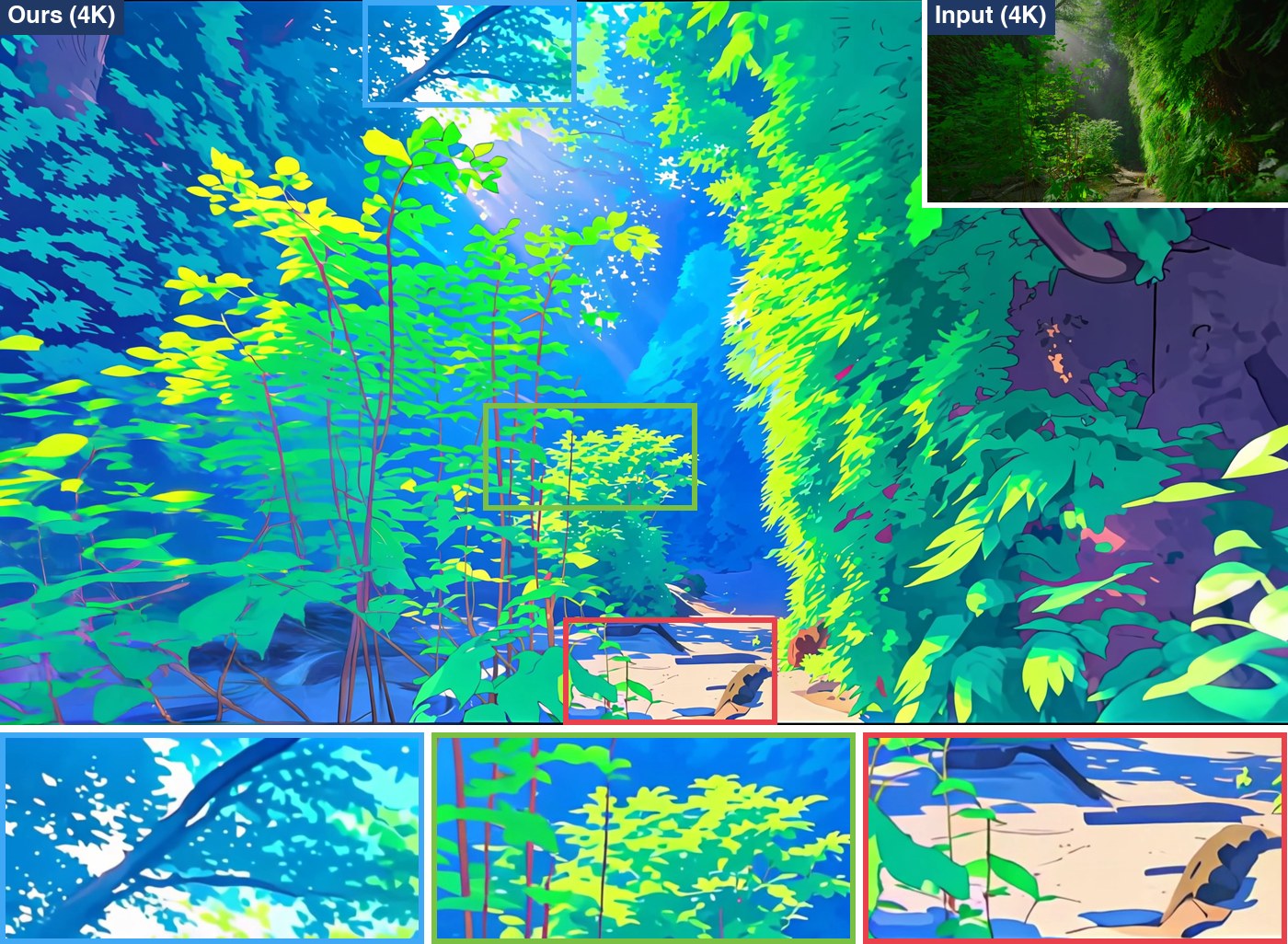}\\[1pt]
    {\footnotesize\itshape ``Redraw the forest path as a Japanese anime scene.''}
  \end{minipage}\hfill
  \begin{minipage}[t]{0.495\textwidth}\centering
    \includegraphics[width=\linewidth]{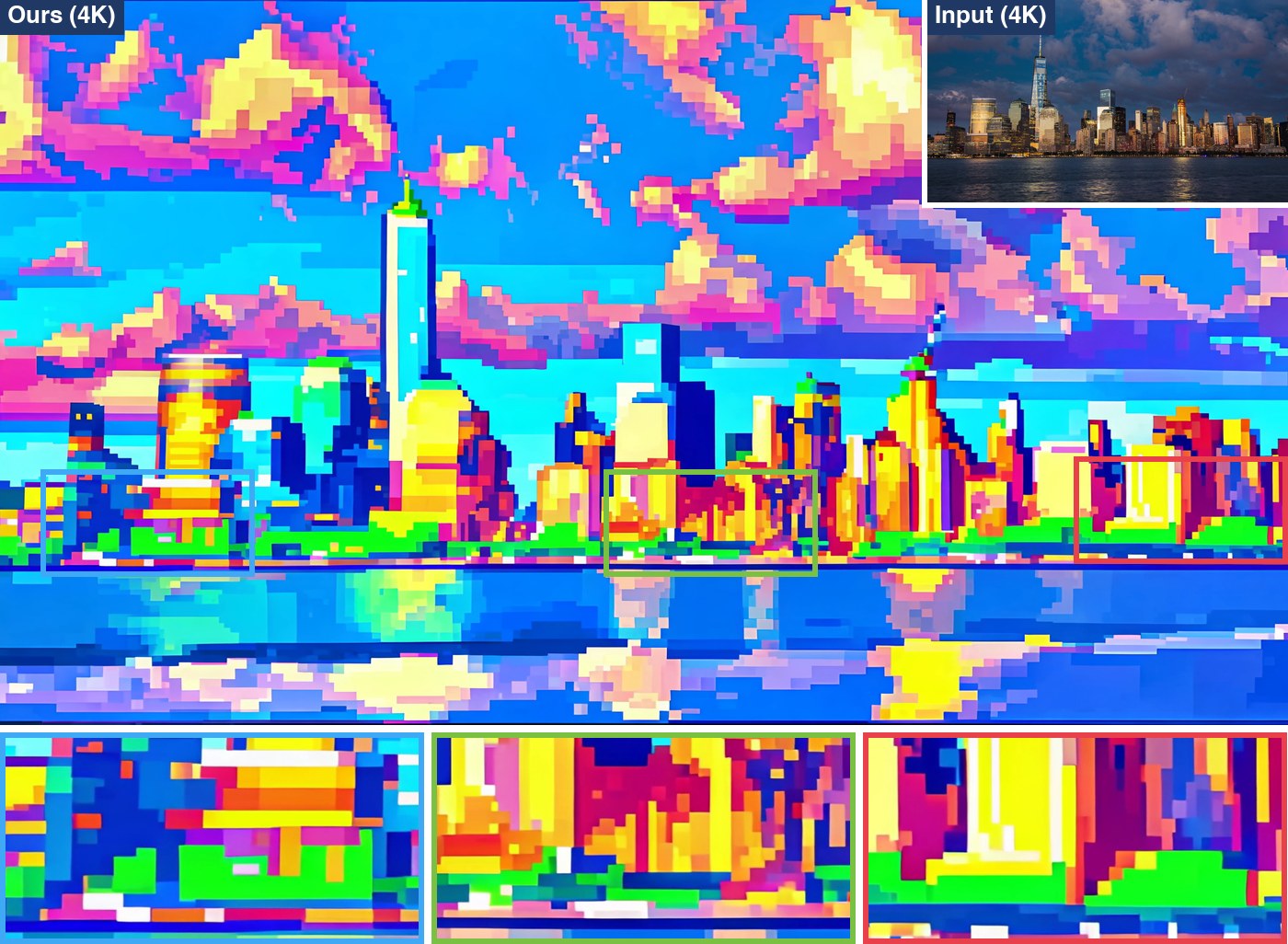}\\[1pt]
    {\footnotesize\itshape ``Render the city skyline as pixel art.''}
  \end{minipage}
  \\[6pt]
  \begin{minipage}[t]{0.495\textwidth}\centering
    \includegraphics[width=\linewidth]{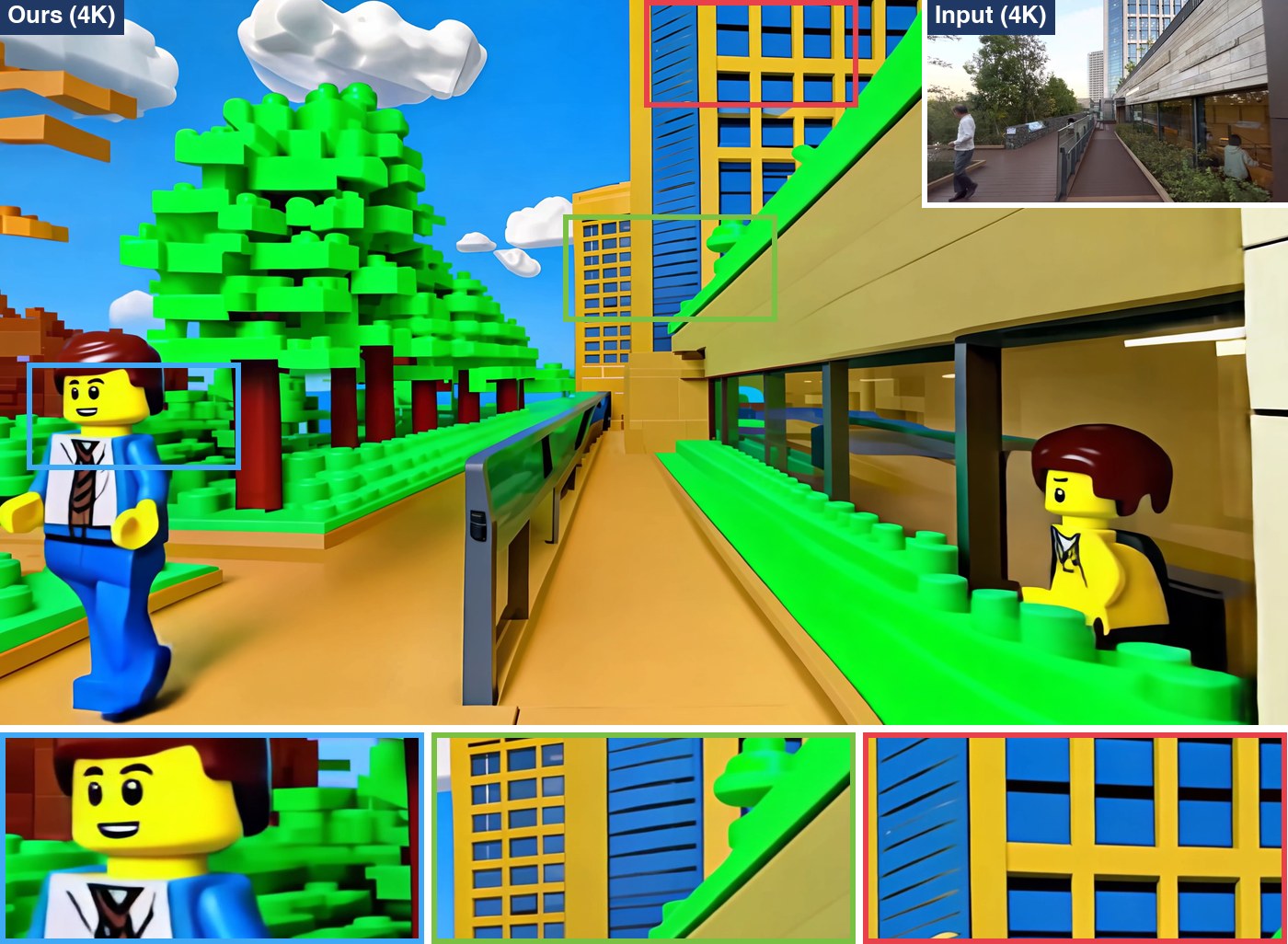}\\[1pt]
    {\footnotesize\itshape ``Rebuild the footpath and the people out of LEGO bricks.''}
  \end{minipage}\hfill
  \begin{minipage}[t]{0.495\textwidth}\centering
    \includegraphics[width=\linewidth]{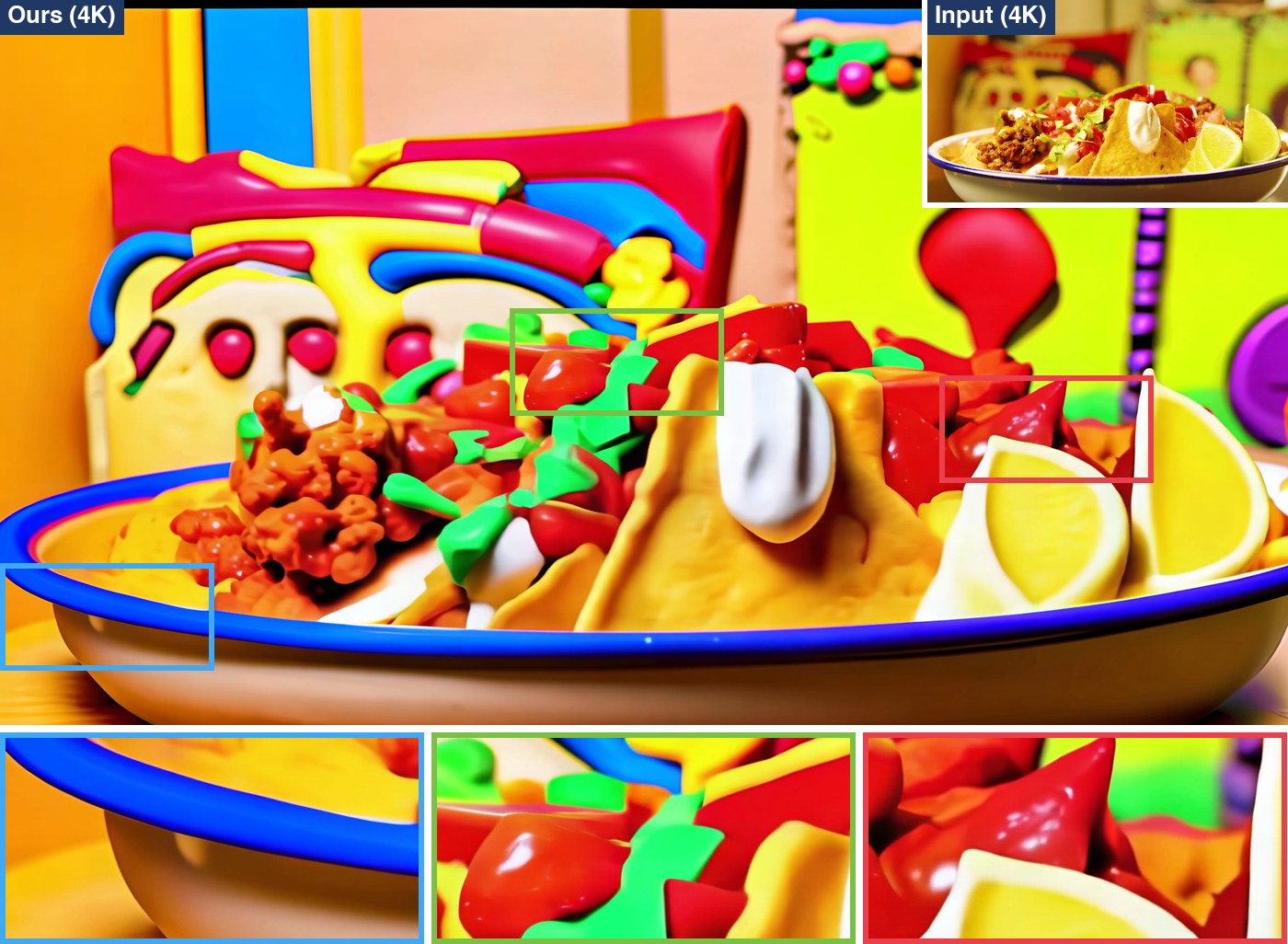}\\[1pt]
    {\footnotesize\itshape ``Make the plate of nachos look like clay animation.''}
  \end{minipage}
  \\[6pt]
  \begin{minipage}[t]{0.495\textwidth}\centering
    \includegraphics[width=\linewidth]{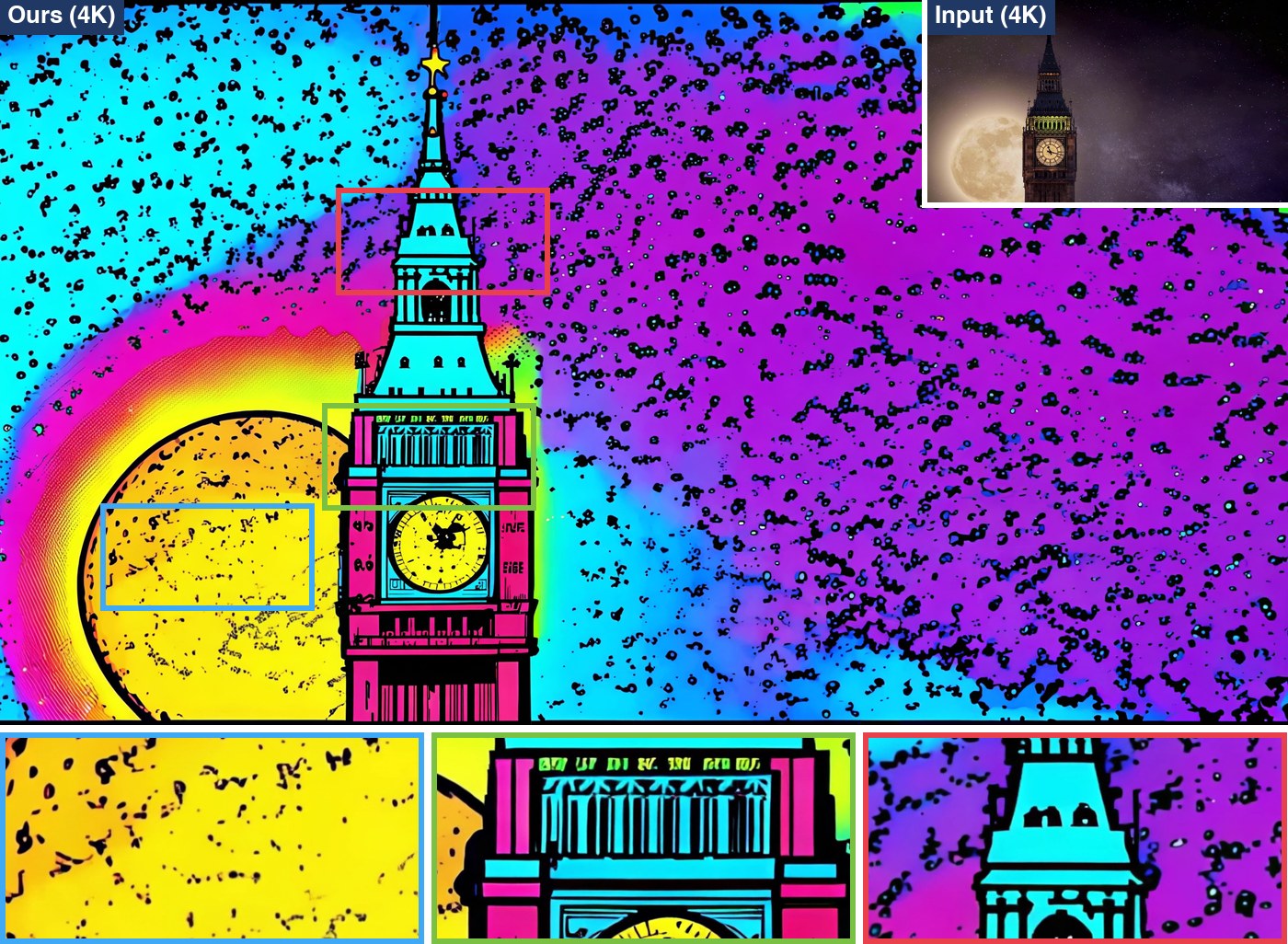}\\[1pt]
    {\footnotesize\itshape ``Give the clock tower and the moon a bright comic-book look.''}
  \end{minipage}\hfill
  \begin{minipage}[t]{0.495\textwidth}\centering
    \includegraphics[width=\linewidth]{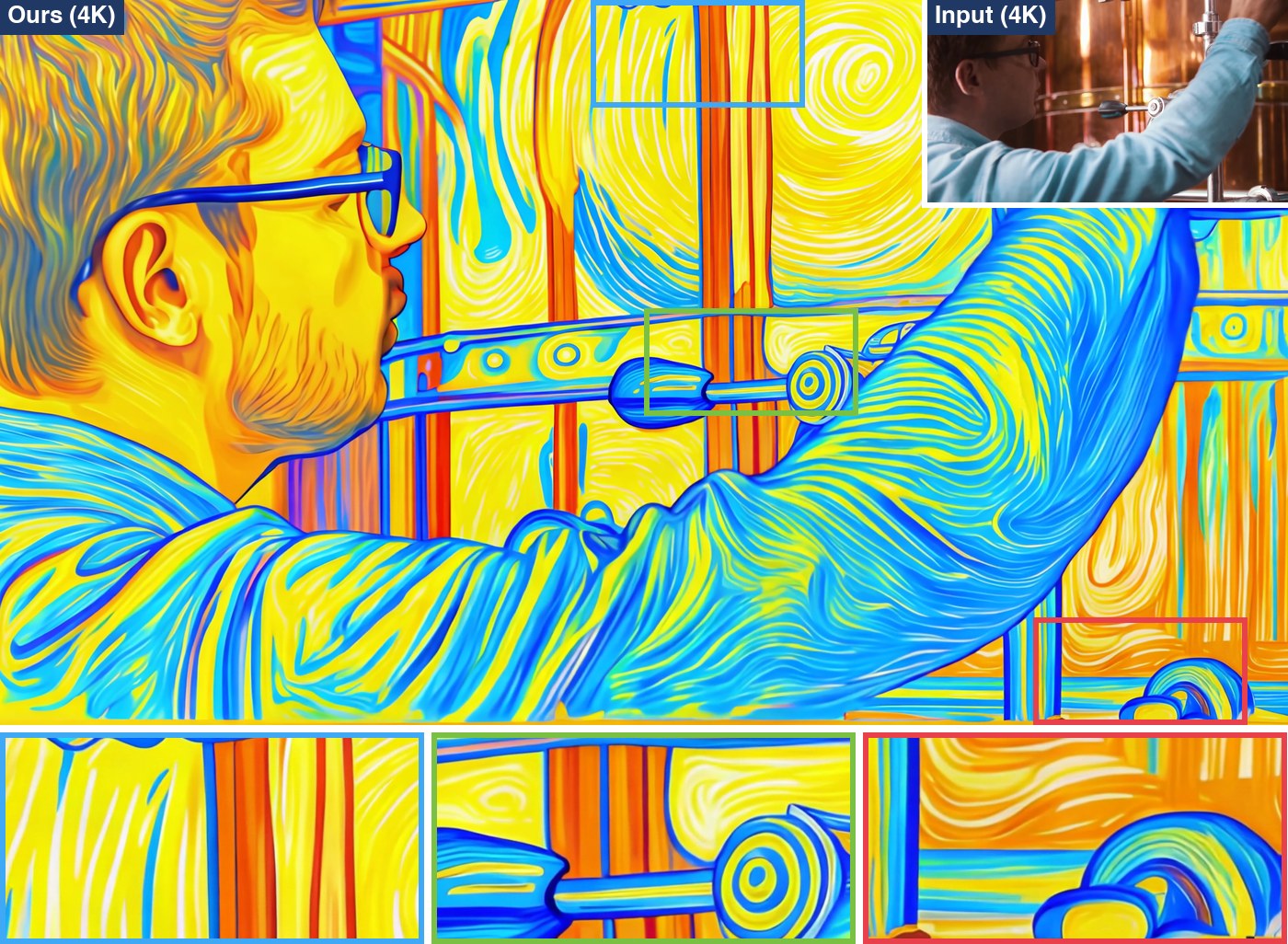}\\[1pt]
    {\footnotesize\itshape ``Paint the man at the machine in the style of Van Gogh.''}
  \end{minipage}

  \caption{\textbf{Additional results: style edits (1/2).} Our output at 4K with the input inset, and native-resolution zoom-ins of the three boxes below.}
  \label{fig:supp_gallery_style_1}
\end{figure*}

\begin{figure*}[p]
  \centering
  \begin{minipage}[t]{0.495\textwidth}\centering
    \includegraphics[width=\linewidth]{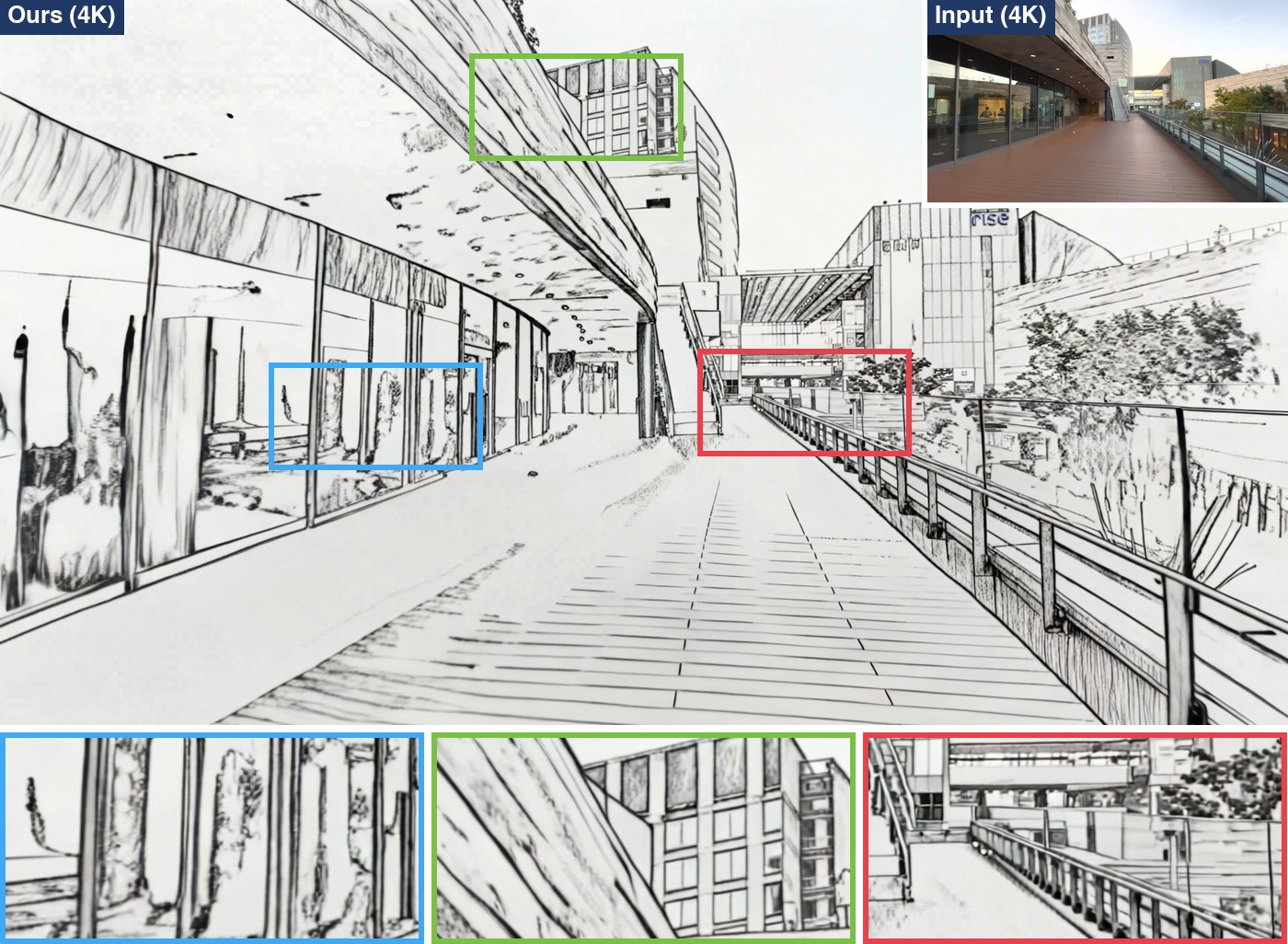}\\[1pt]
    {\footnotesize\itshape ``Redraw the raised footpath as a black pen-and-ink drawing.''}
  \end{minipage}\hfill
  \begin{minipage}[t]{0.495\textwidth}\centering
    \includegraphics[width=\linewidth]{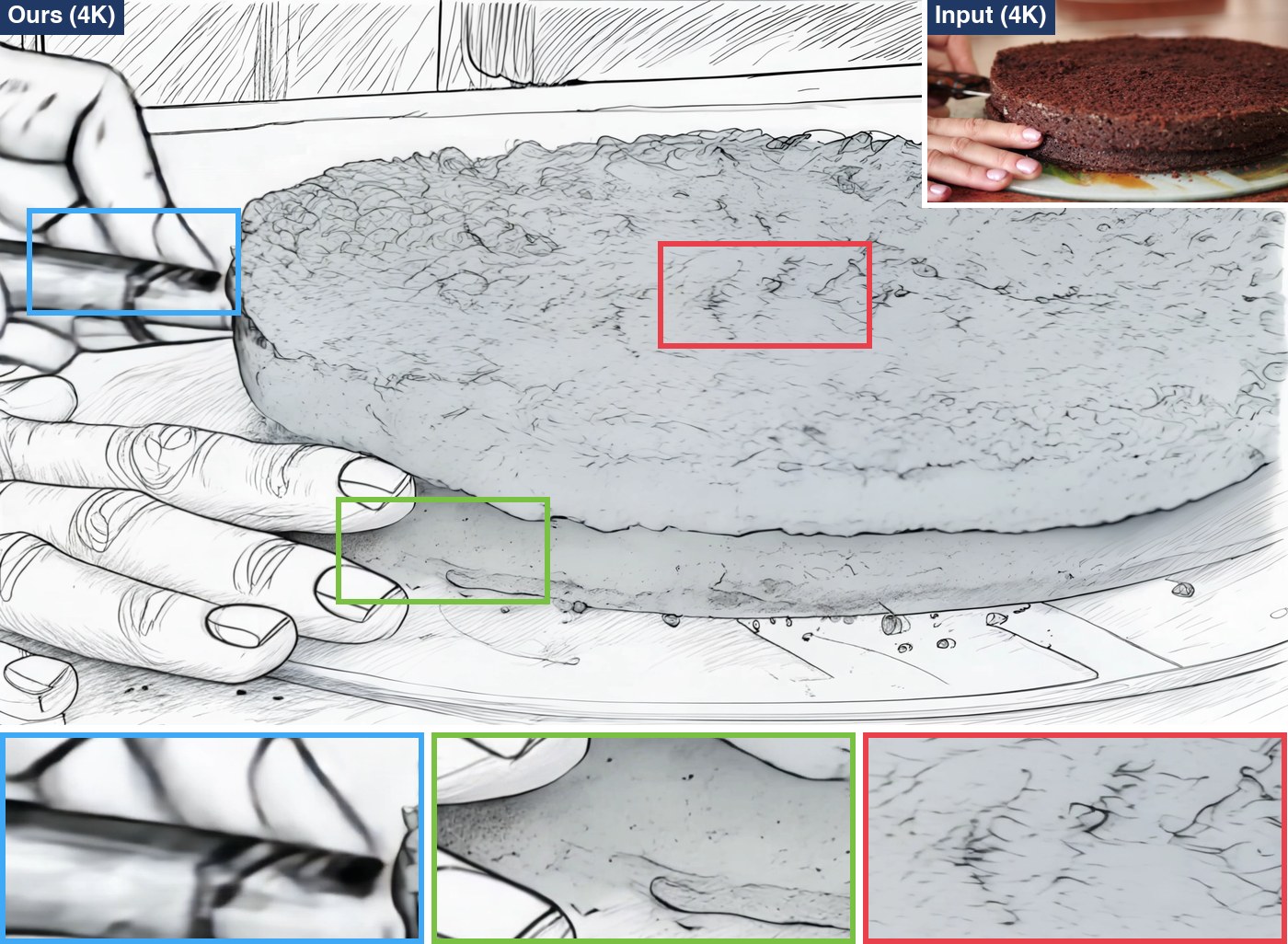}\\[1pt]
    {\footnotesize\itshape ``Turn the cake shot into a pencil sketch.''}
  \end{minipage}
  \\[6pt]
  \begin{minipage}[t]{0.495\textwidth}\centering
    \includegraphics[width=\linewidth]{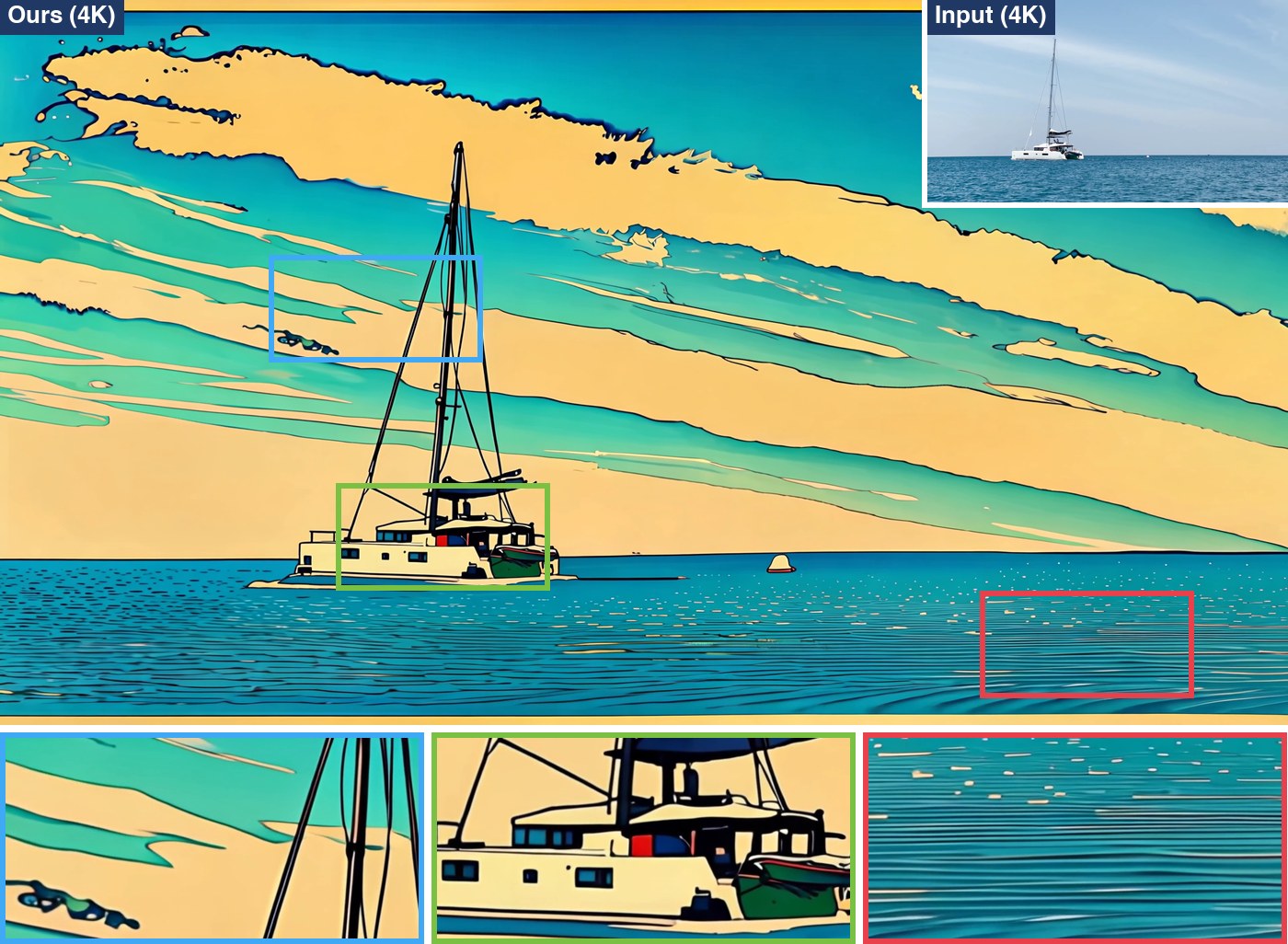}\\[1pt]
    {\footnotesize\itshape ``Make the sailboat scene look like a Japanese woodblock print.''}
  \end{minipage}\hfill
  \begin{minipage}[t]{0.495\textwidth}\centering
    \includegraphics[width=\linewidth]{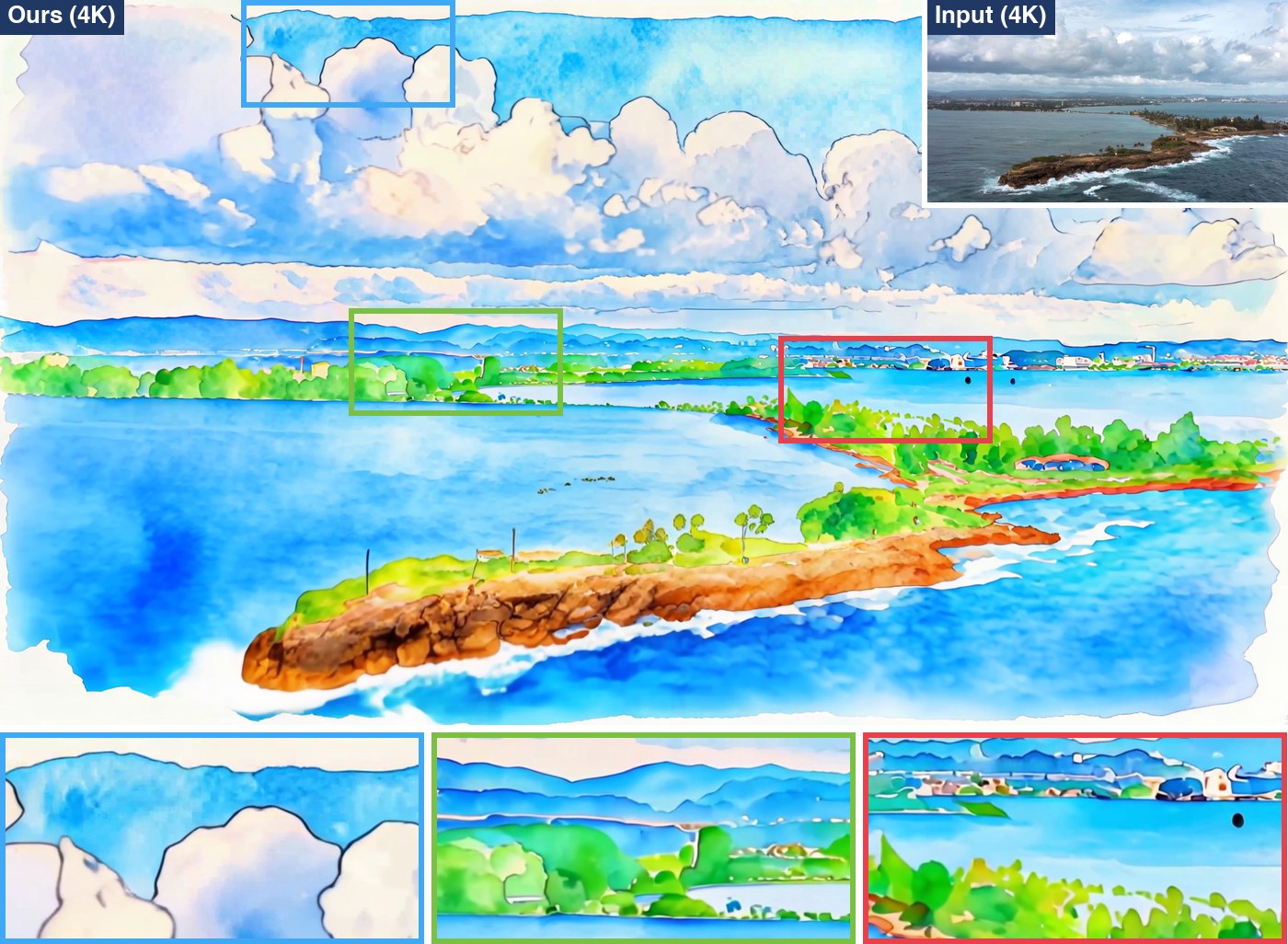}\\[1pt]
    {\footnotesize\itshape ``Paint the coastline as a watercolor.''}
  \end{minipage}
  \\[6pt]
  \begin{minipage}[t]{0.495\textwidth}\centering
    \includegraphics[width=\linewidth]{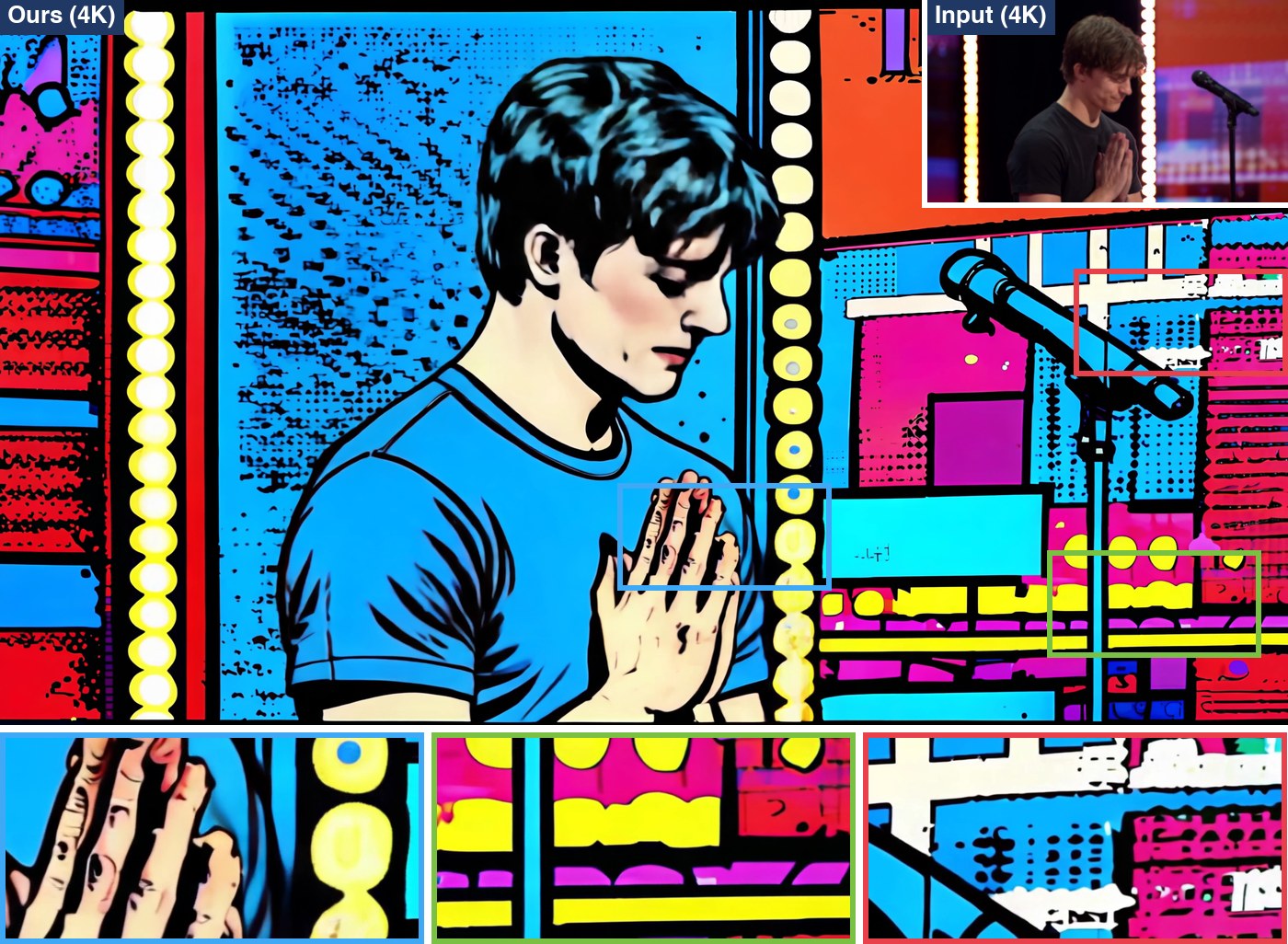}\\[1pt]
    {\footnotesize\itshape ``Make it look like a comic book.''}
  \end{minipage}\hfill
  \begin{minipage}[t]{0.495\textwidth}\centering
    \includegraphics[width=\linewidth]{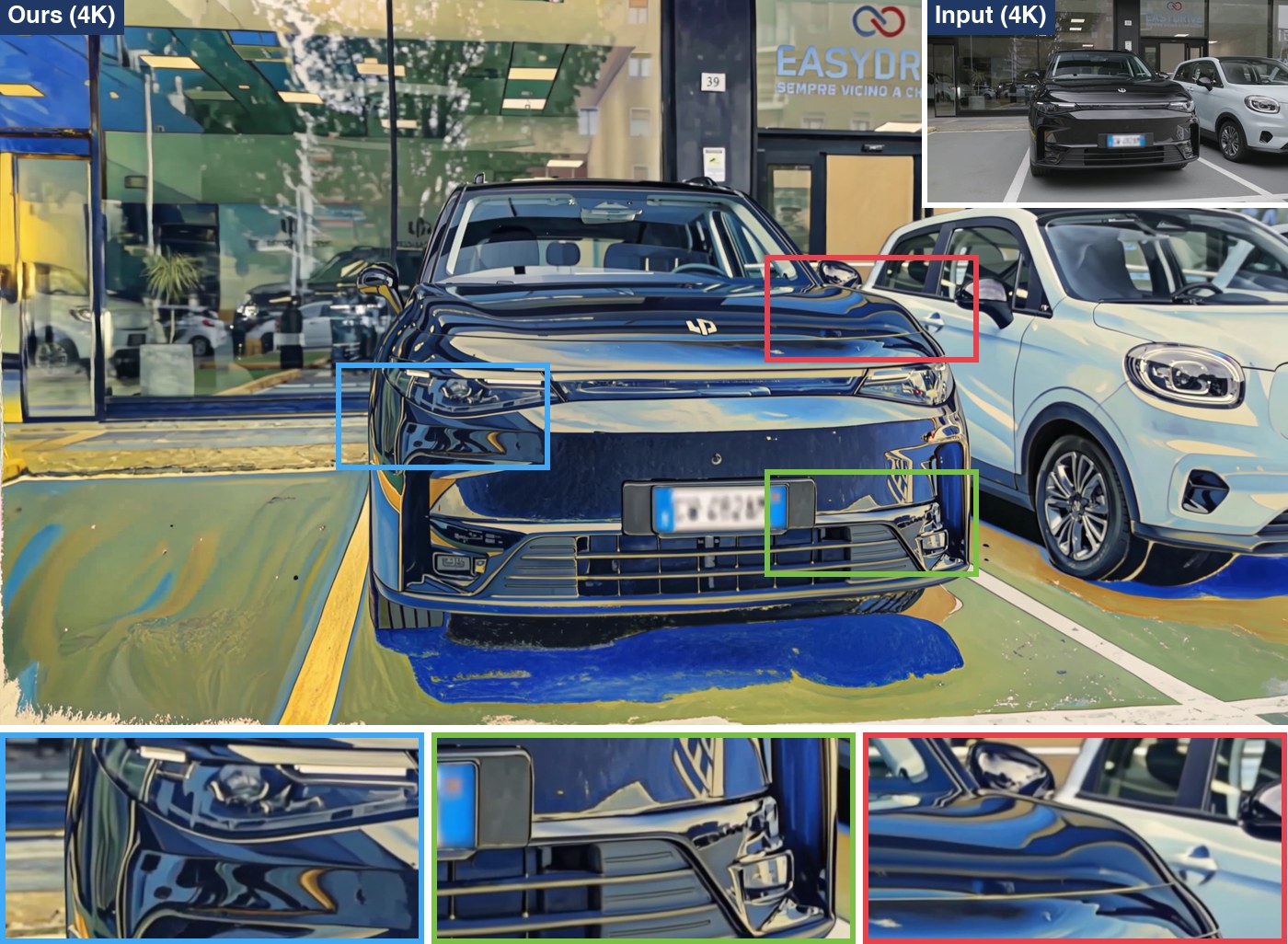}\\[1pt]
    {\footnotesize\itshape ``Make it look like a painting with thick, bold brush strokes.''}
  \end{minipage}

  \caption{\textbf{Additional results: style edits (2/2).} Our output at 4K with the input inset, and native-resolution zoom-ins of the three boxes below.}
  \label{fig:supp_gallery_style_2}
\end{figure*}

\begin{figure*}[p]
  \centering
  \begin{minipage}[t]{0.495\textwidth}\centering
    \includegraphics[width=\linewidth]{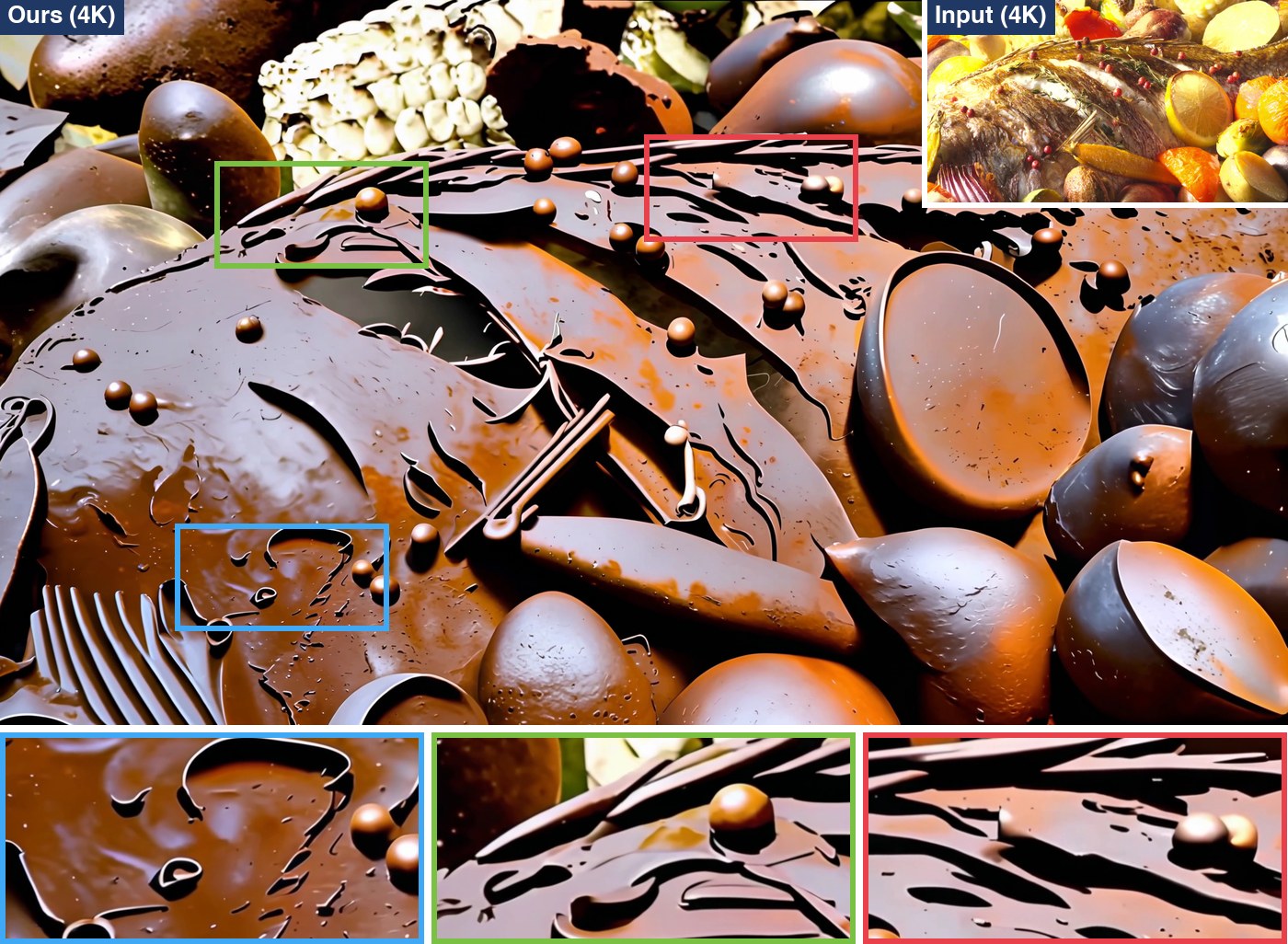}\\[1pt]
    {\footnotesize\itshape ``Make it look like a rusty iron sculpture.''}
  \end{minipage}\hfill
  \begin{minipage}[t]{0.495\textwidth}\centering
    \includegraphics[width=\linewidth]{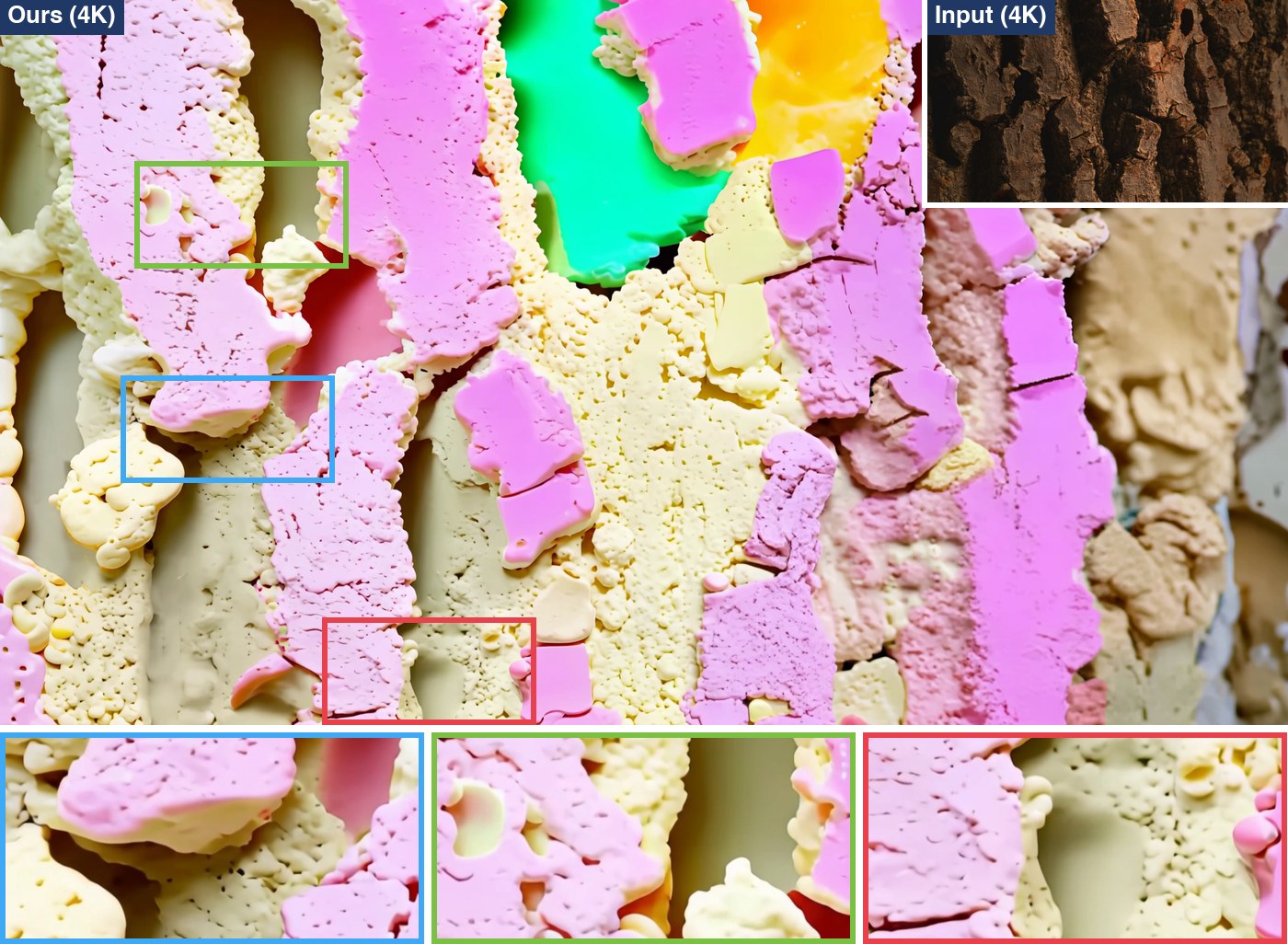}\\[1pt]
    {\footnotesize\itshape ``Build the scene from rainbow candy and cookies.''}
  \end{minipage}
  \\[6pt]
  \begin{minipage}[t]{0.495\textwidth}\centering
    \includegraphics[width=\linewidth]{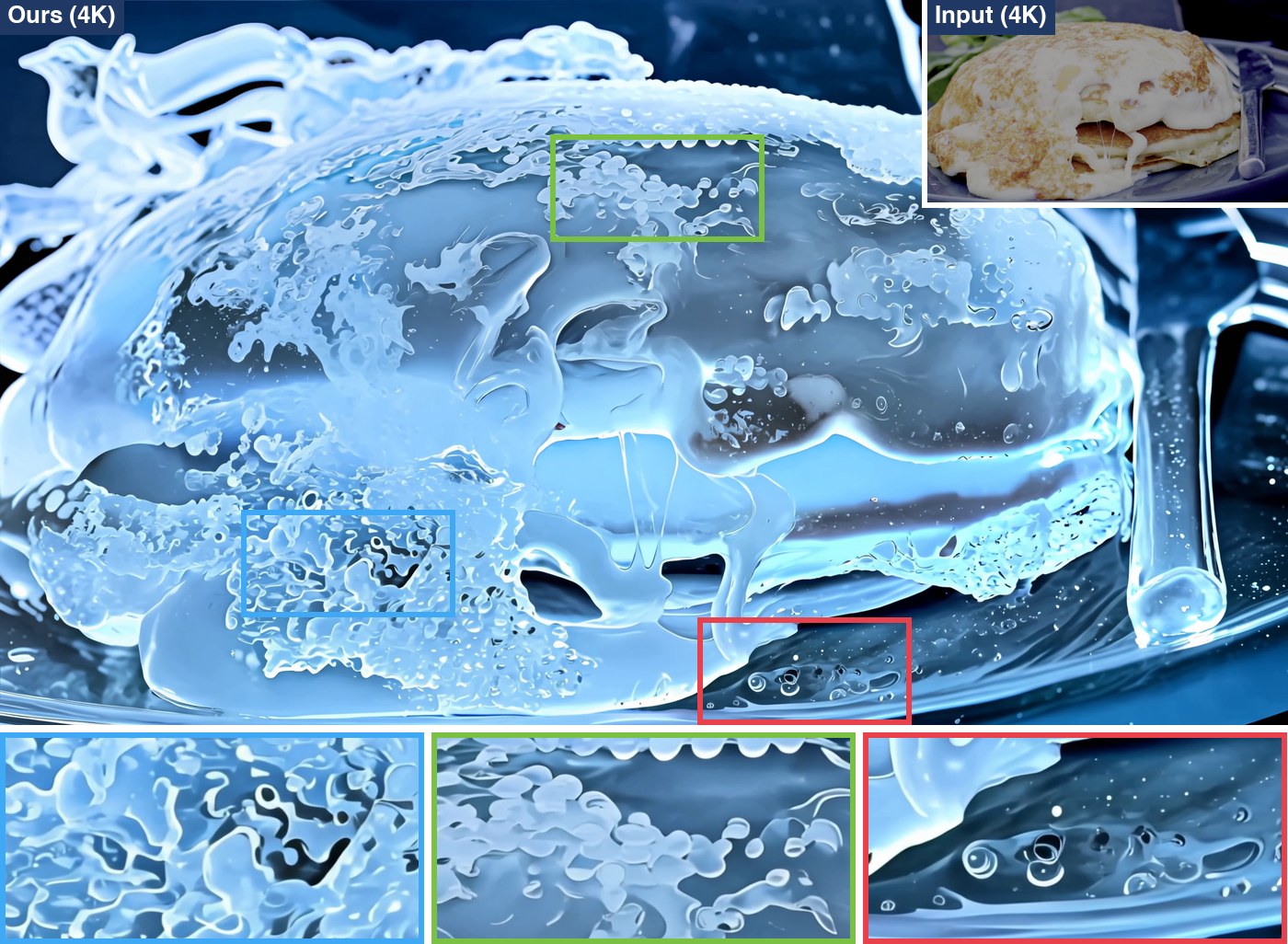}\\[1pt]
    {\footnotesize\itshape ``Carve the scene out of ice.''}
  \end{minipage}\hfill
  \begin{minipage}[t]{0.495\textwidth}\centering
    \includegraphics[width=\linewidth]{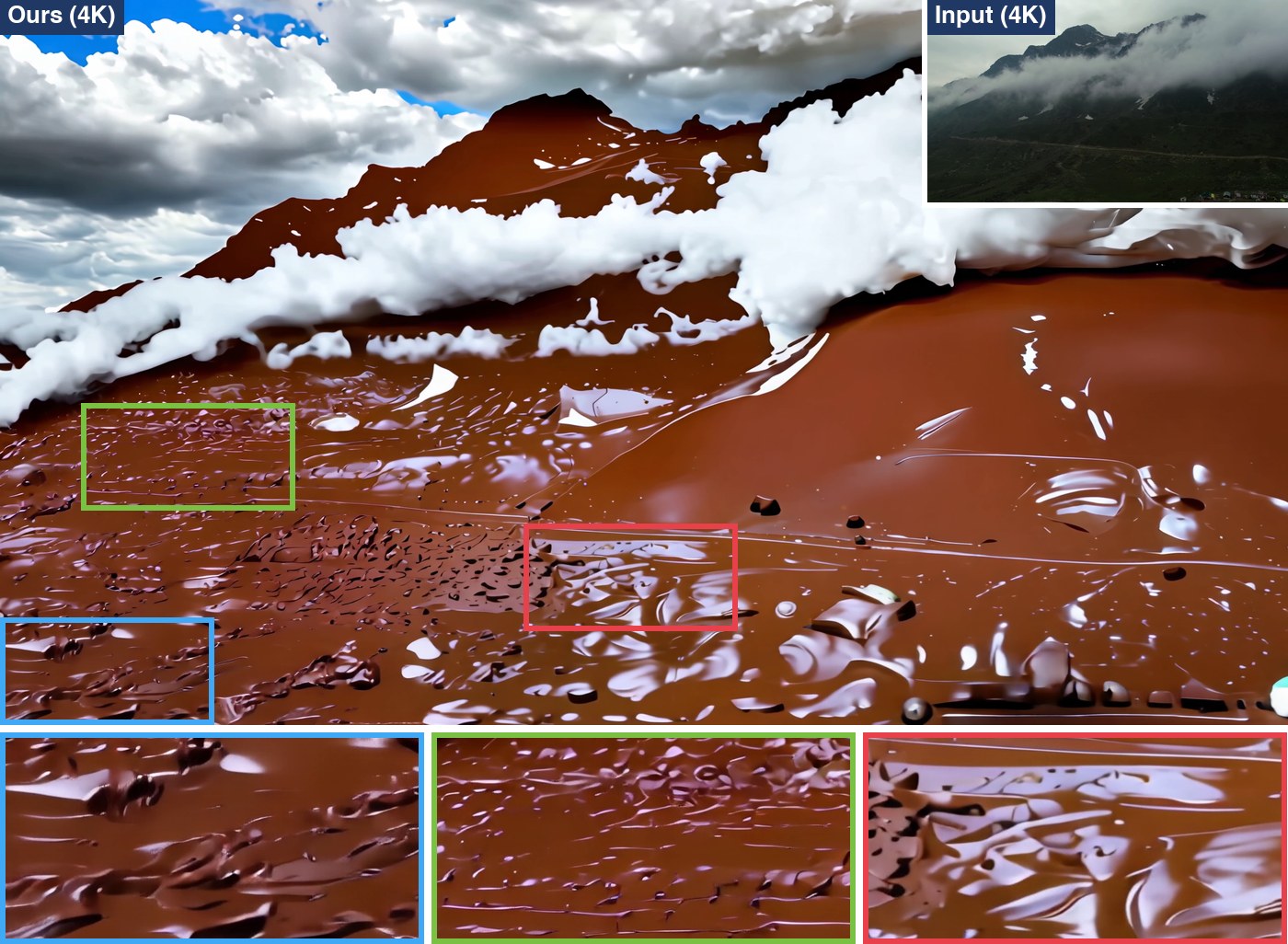}\\[1pt]
    {\footnotesize\itshape ``Make everything out of chocolate.''}
  \end{minipage}

  \caption{\textbf{Additional results: materials (1/2).} Our output at 4K with the input inset, and native-resolution zoom-ins of the three boxes below.}
  \label{fig:supp_truematerial}
\end{figure*}

\begin{figure*}[p]
  \centering
  \begin{minipage}[t]{0.495\textwidth}\centering
    \includegraphics[width=\linewidth]{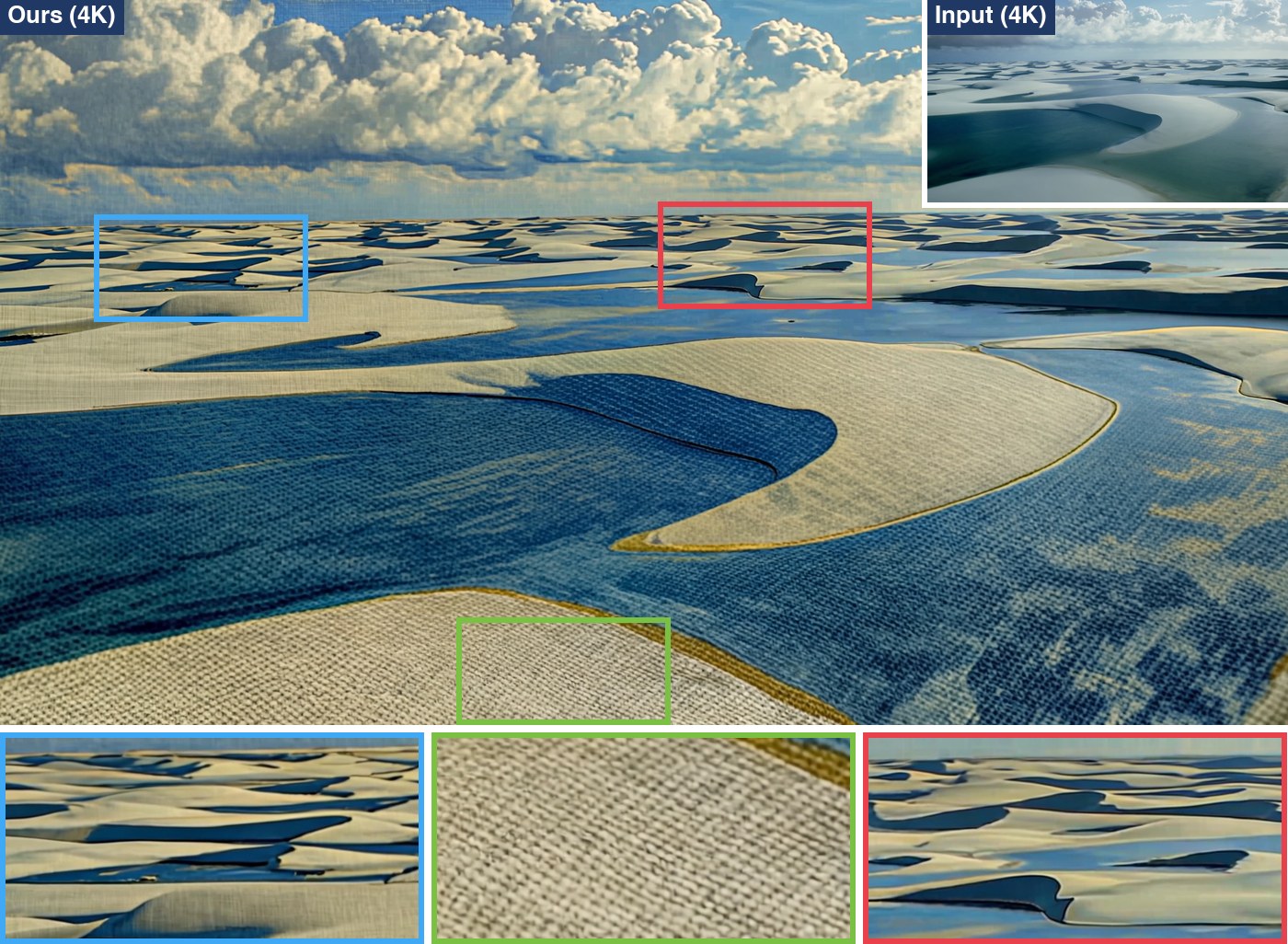}\\[1pt]
    {\footnotesize\itshape ``Make it look like rough woven cloth with a visible grid pattern.''}
  \end{minipage}\hfill
  \begin{minipage}[t]{0.495\textwidth}\centering
    \includegraphics[width=\linewidth]{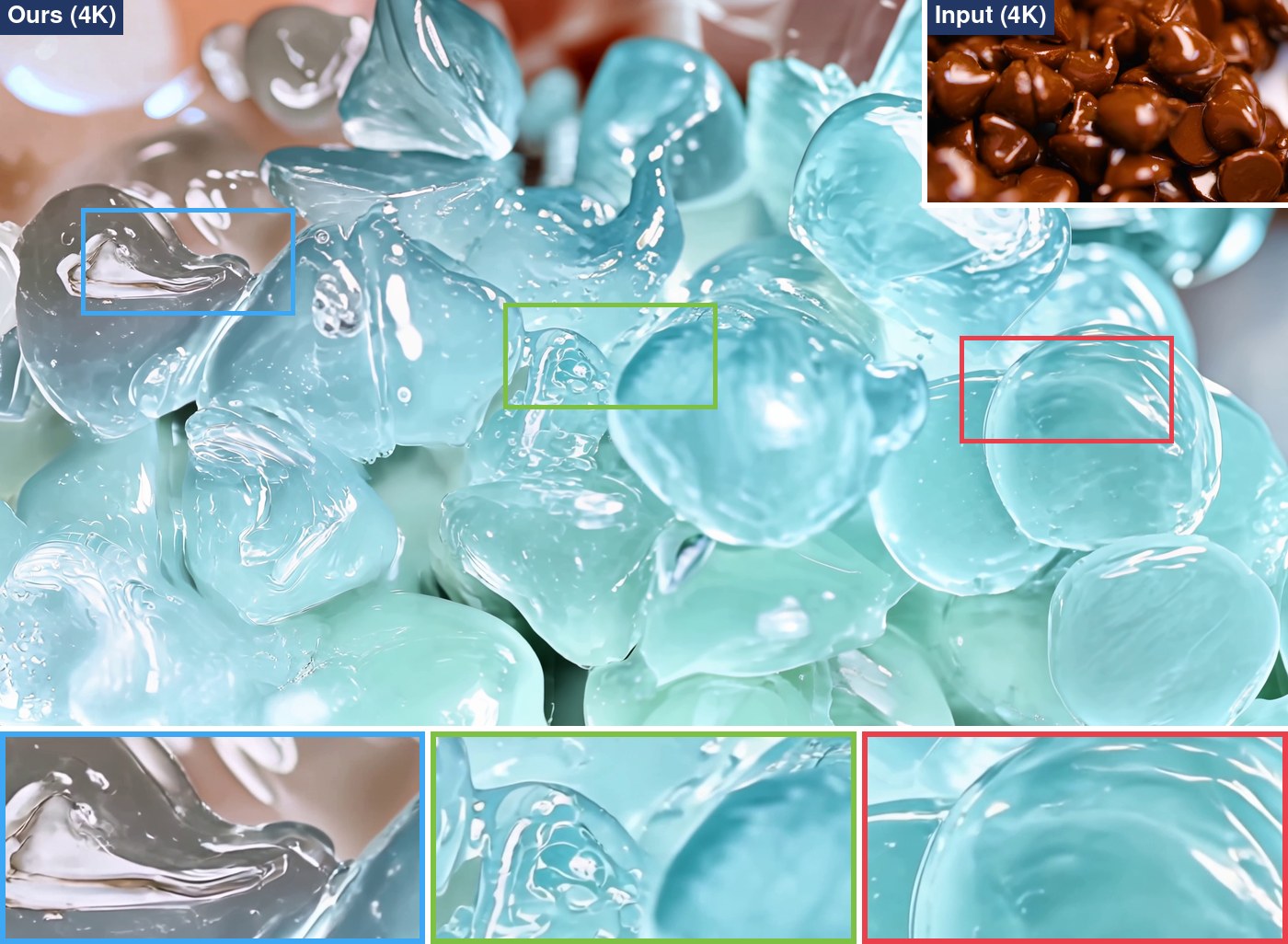}\\[1pt]
    {\footnotesize\itshape ``Turn the chocolate chips into glass.''}
  \end{minipage}
  \\[6pt]
  \begin{minipage}[t]{0.495\textwidth}\centering
    \includegraphics[width=\linewidth]{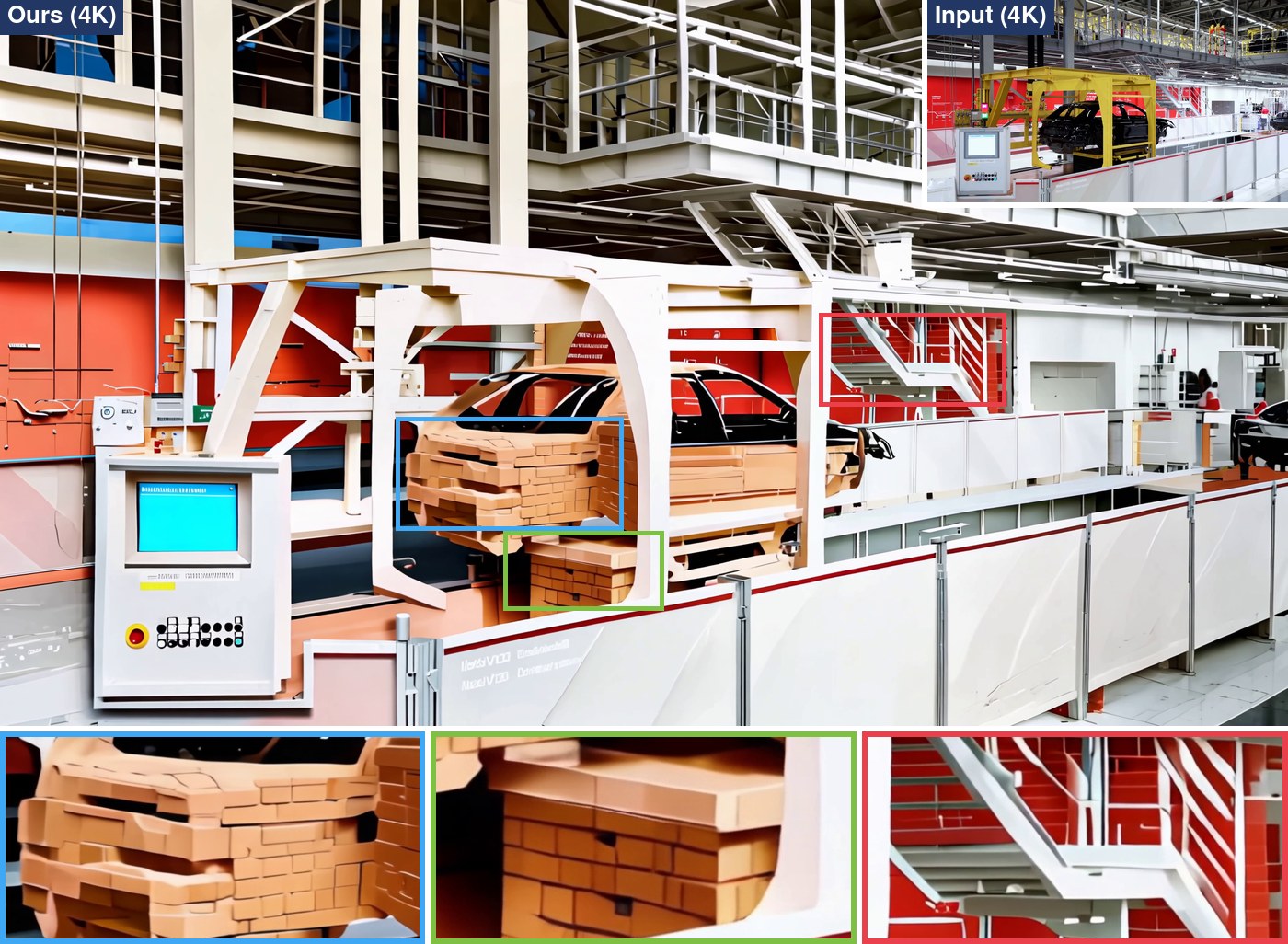}\\[1pt]
    {\footnotesize\itshape ``Rebuild the car out of bricks.''}
  \end{minipage}\hfill
  \begin{minipage}[t]{0.495\textwidth}\centering
    \includegraphics[width=\linewidth]{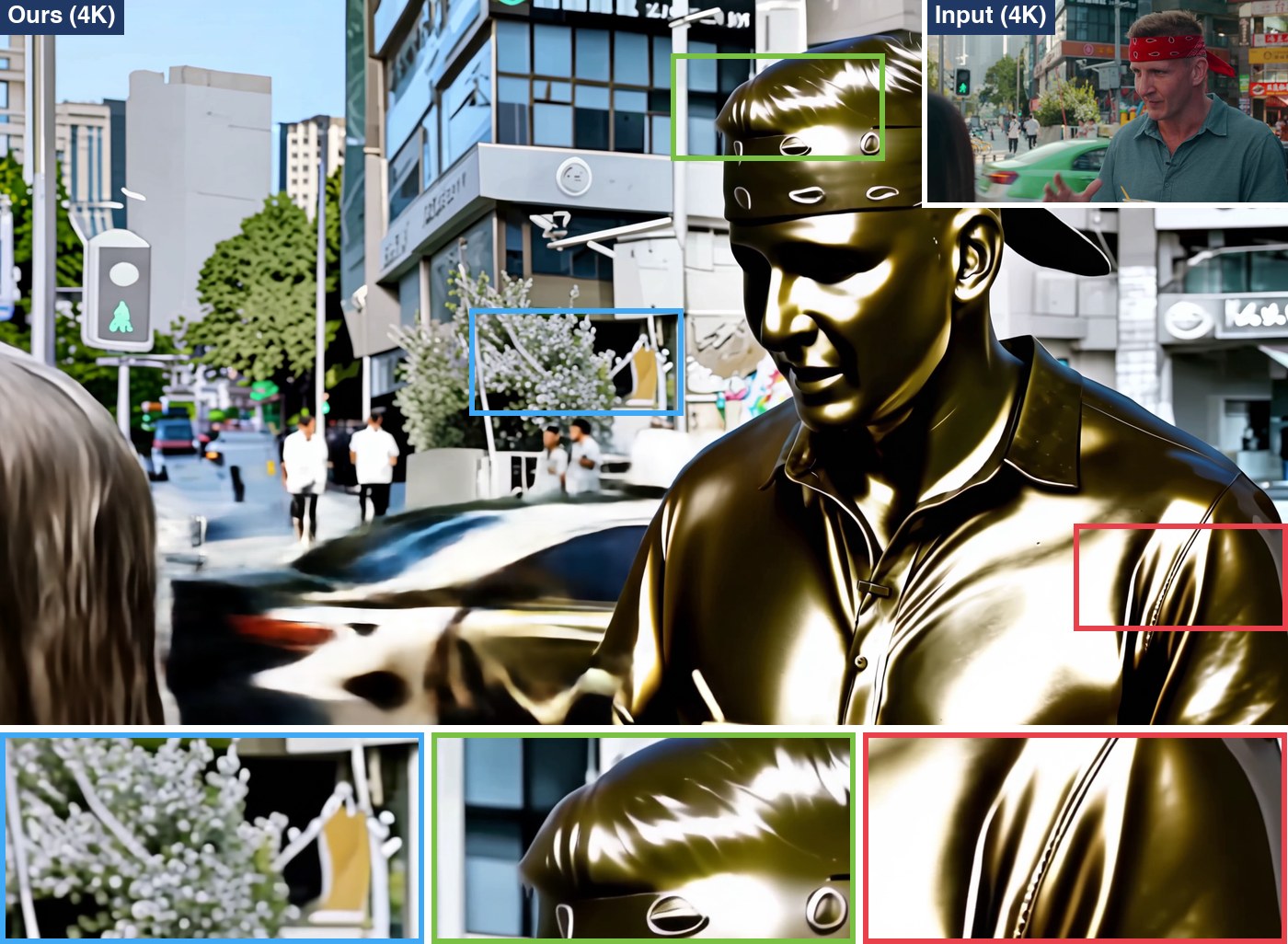}\\[1pt]
    {\footnotesize\itshape ``Turn it into a bronze statue.''}
  \end{minipage}

  \caption{\textbf{Additional results: materials (2/2).} New instructions on pool clips, outside TLK-4K Bench. Our output at 4K with the input inset, and native-resolution zoom-ins of the three boxes below.}
  \label{fig:supp_gallery_material_1}
\end{figure*}

\begin{figure*}[p]
  \centering
  \begin{minipage}[t]{0.495\textwidth}\centering
    \includegraphics[width=\linewidth]{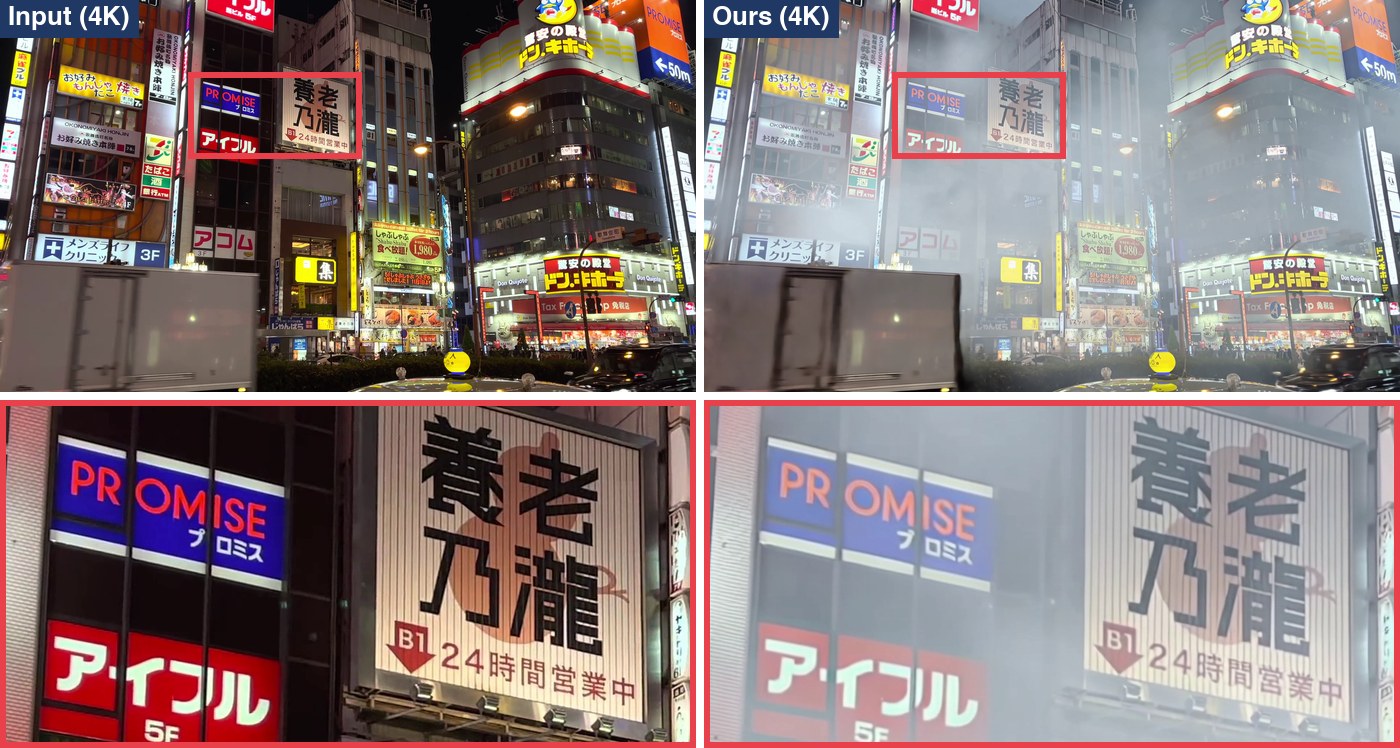}\\[1pt]
    {\footnotesize\itshape ``Fill the scene with thick fog, the bright signs glowing softly through a cool gray mist.''}
  \end{minipage}\hfill
  \begin{minipage}[t]{0.495\textwidth}\centering
    \includegraphics[width=\linewidth]{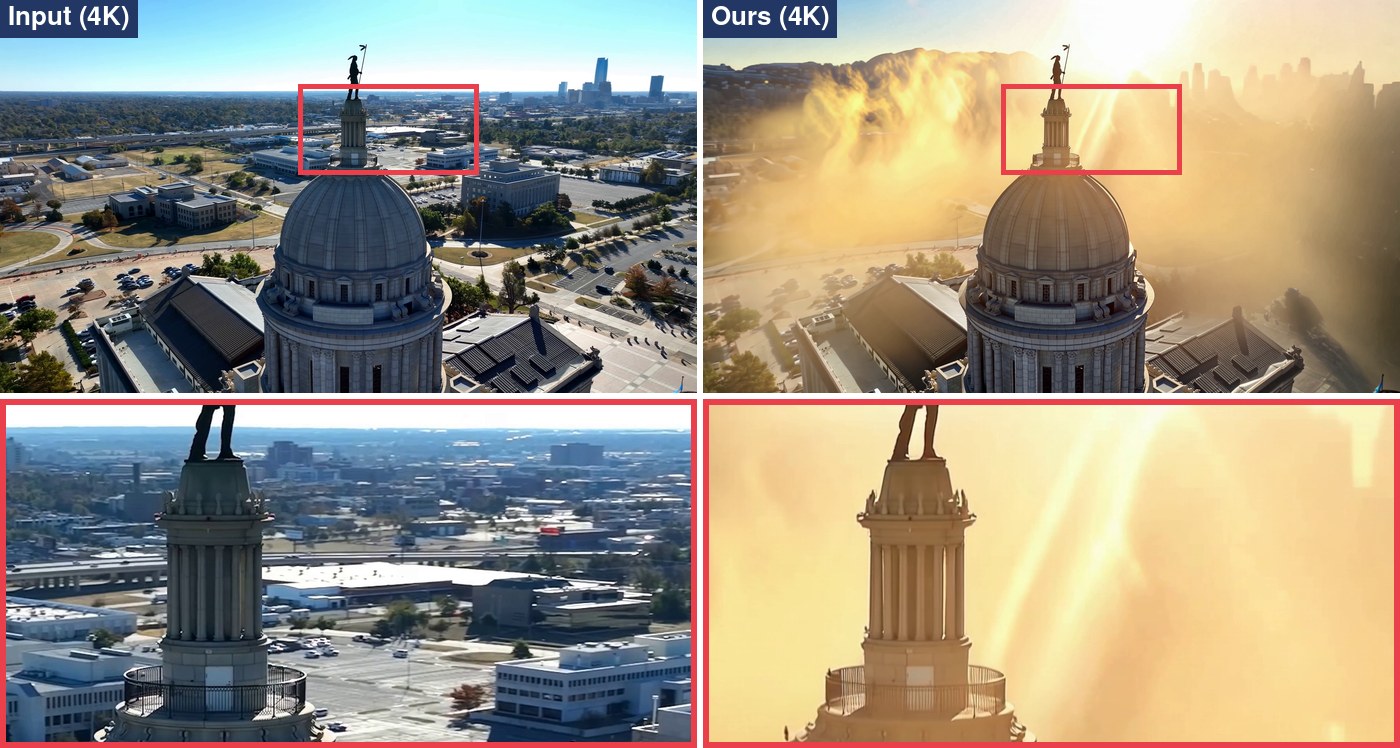}\\[1pt]
    {\footnotesize\itshape ``Turn it into a scorching summer day, with hot golden sunlight pouring over the city.''}
  \end{minipage}
  \\[6pt]
  \begin{minipage}[t]{0.495\textwidth}\centering
    \includegraphics[width=\linewidth]{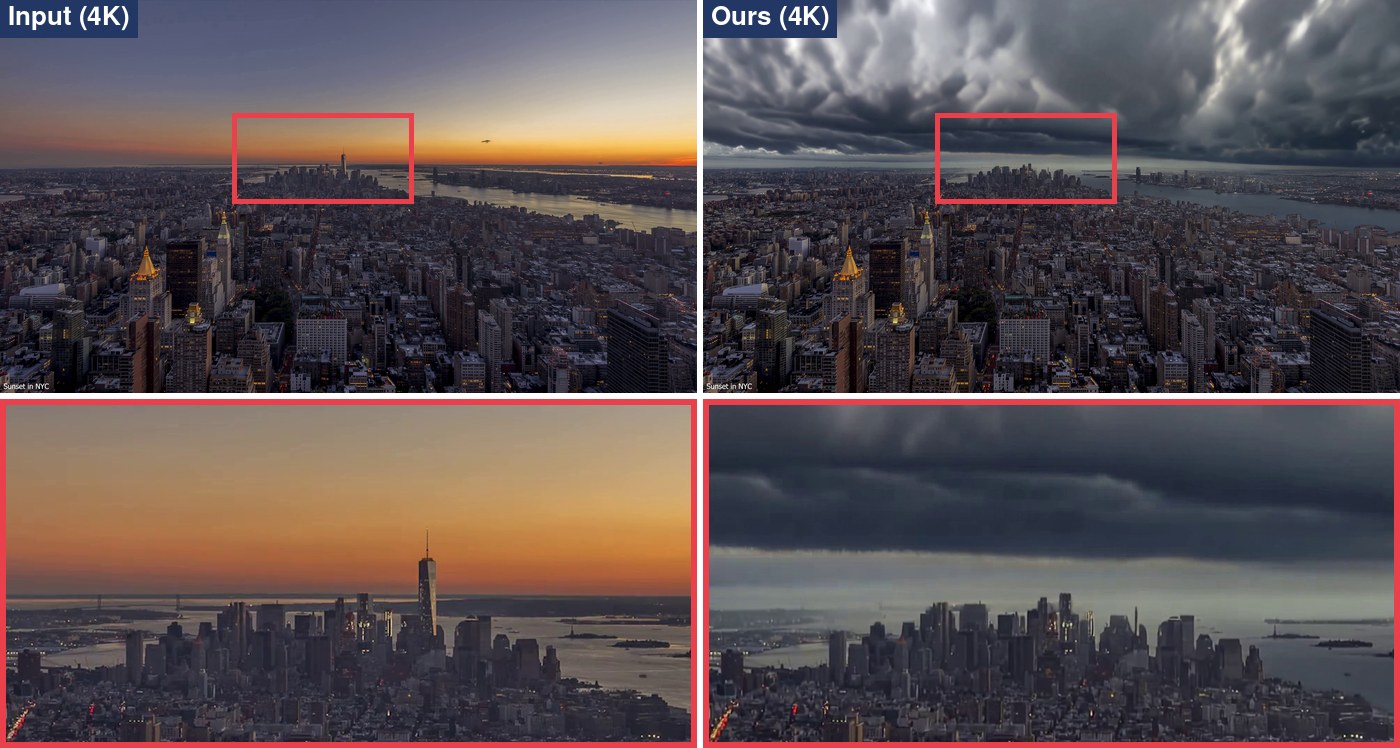}\\[1pt]
    {\footnotesize\itshape ``Roll thick, dark gray clouds in over the city.''}
  \end{minipage}\hfill
  \begin{minipage}[t]{0.495\textwidth}\centering
    \includegraphics[width=\linewidth]{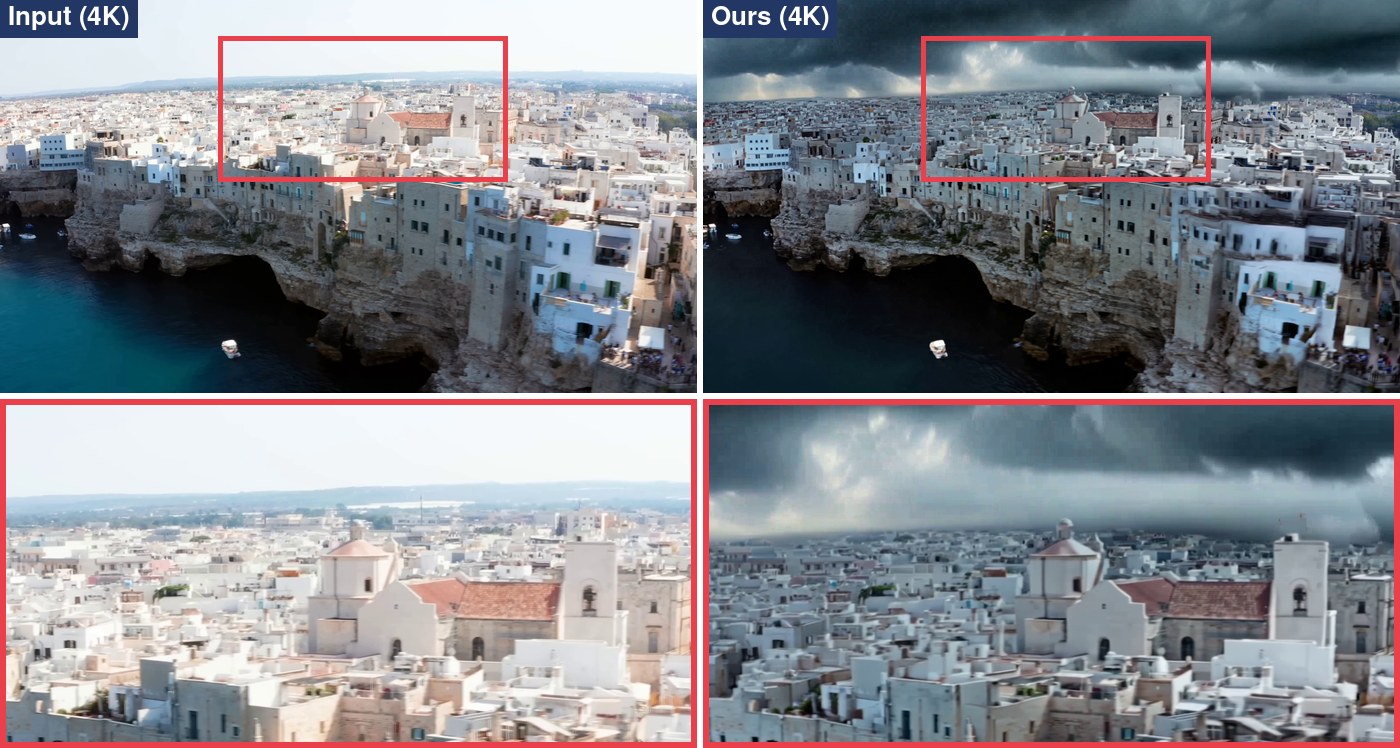}\\[1pt]
    {\footnotesize\itshape ``Darken the sky over the cliffside town with heavy gray clouds.''}
  \end{minipage}
  \\[6pt]
  \begin{minipage}[t]{0.495\textwidth}\centering
    \includegraphics[width=\linewidth]{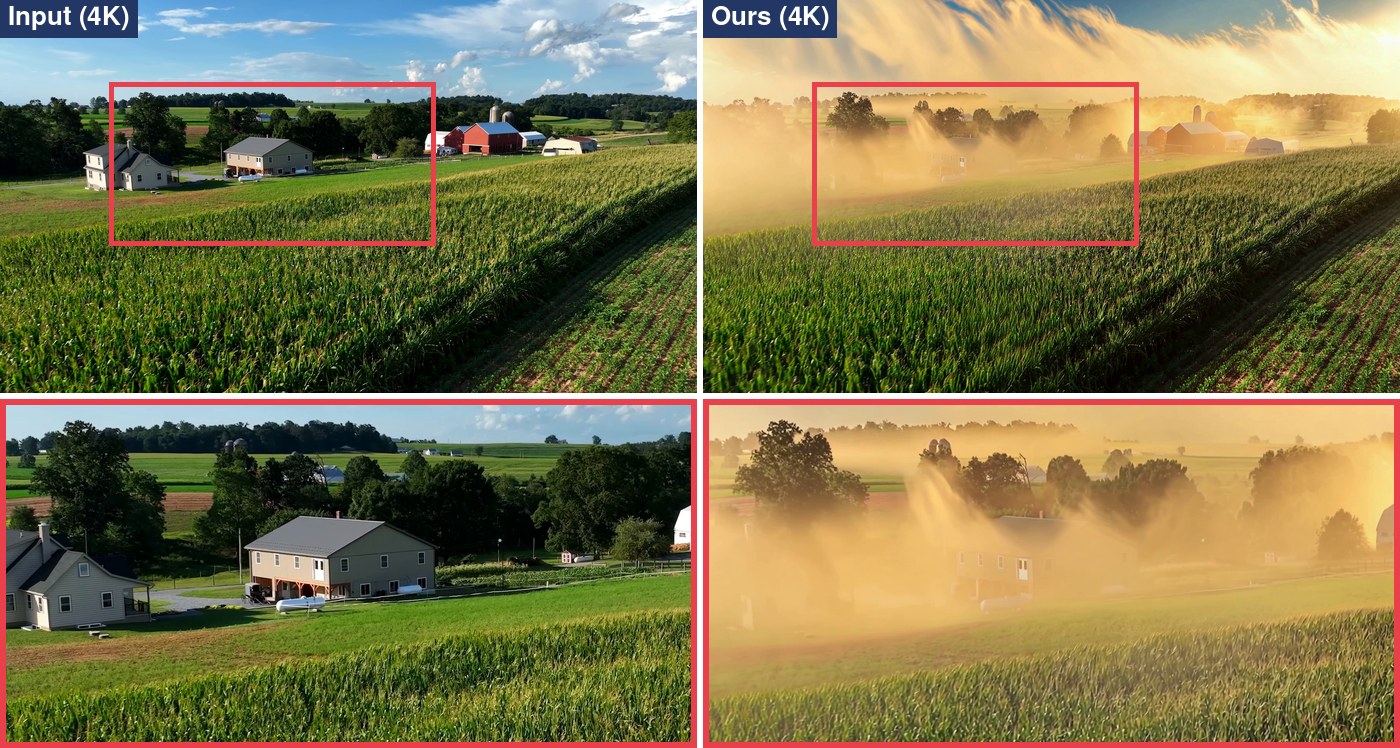}\\[1pt]
    {\footnotesize\itshape ``Fill the farmland with shimmering summer heat and warm golden light.''}
  \end{minipage}\hfill
  \begin{minipage}[t]{0.495\textwidth}\centering
    \includegraphics[width=\linewidth]{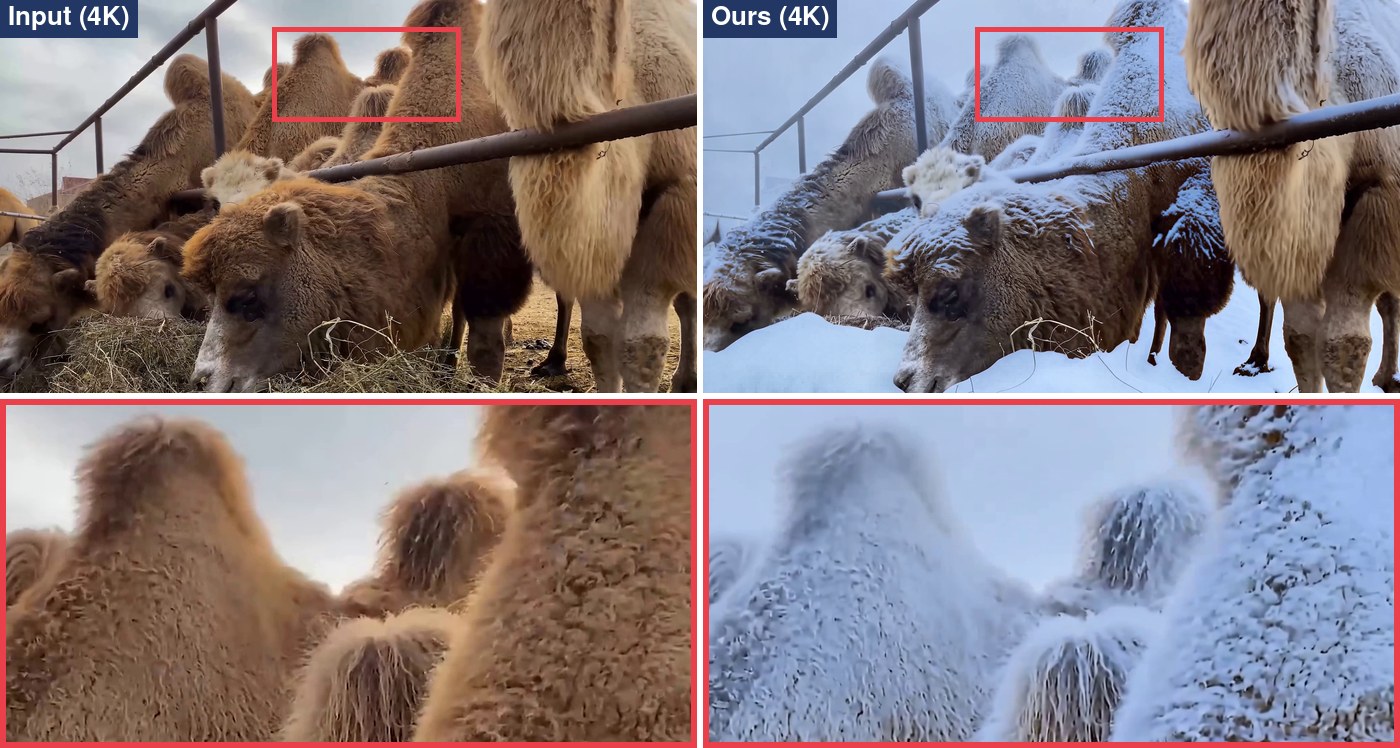}\\[1pt]
    {\footnotesize\itshape ``Bring a heavy snowstorm that covers the camels and the ground in snow.''}
  \end{minipage}

  \caption{\textbf{Additional results: weather edits (1/2).} Input and our output at 4K, with native-resolution zoom-ins of the red box below.}
  \label{fig:supp_gallery_weather_1}
\end{figure*}

\begin{figure*}[p]
  \centering
  \begin{minipage}[t]{0.495\textwidth}\centering
    \includegraphics[width=\linewidth]{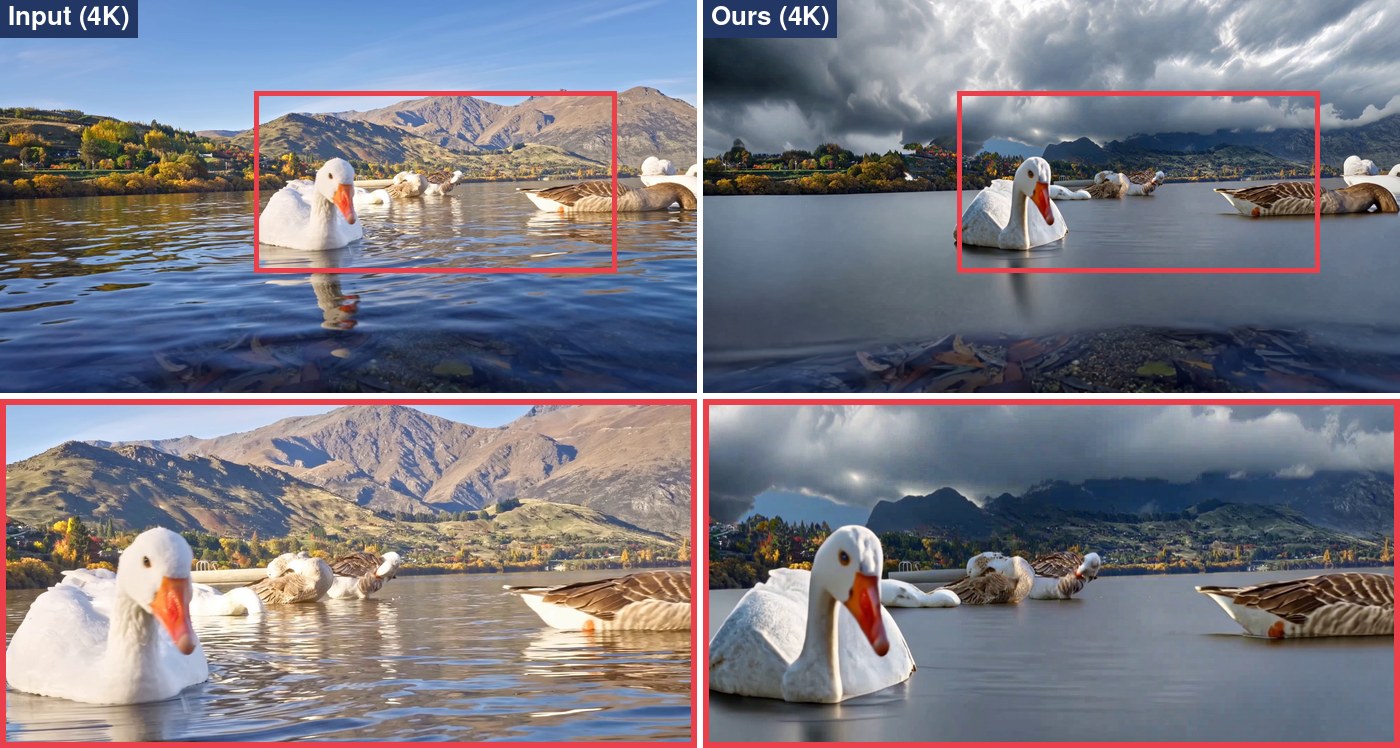}\\[1pt]
    {\footnotesize\itshape ``Make the lake scene gray and overcast, with dim, soft light.''}
  \end{minipage}\hfill
  \begin{minipage}[t]{0.495\textwidth}\centering
    \includegraphics[width=\linewidth]{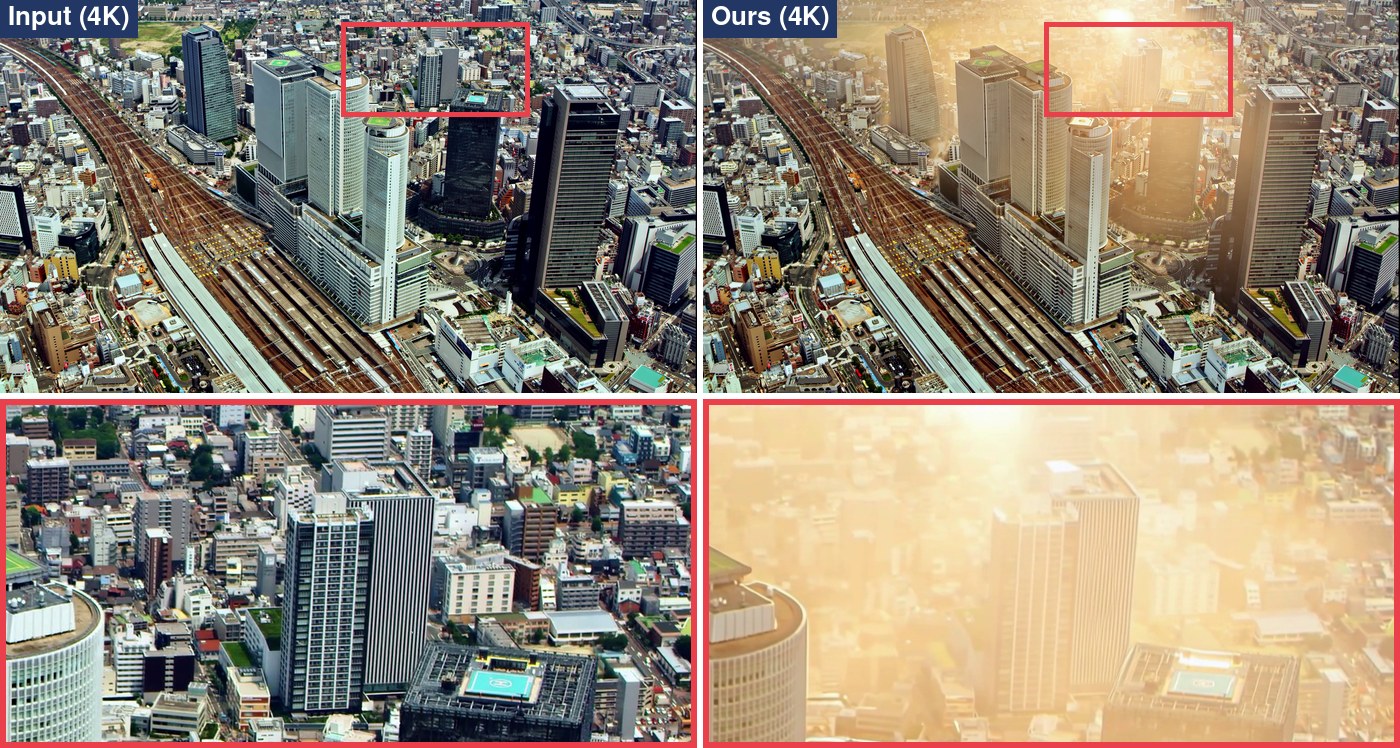}\\[1pt]
    {\footnotesize\itshape ``Make it a hot summer afternoon, with warm golden light glowing over the towers.''}
  \end{minipage}
  \\[6pt]
  \begin{minipage}[t]{0.495\textwidth}\centering
    \includegraphics[width=\linewidth]{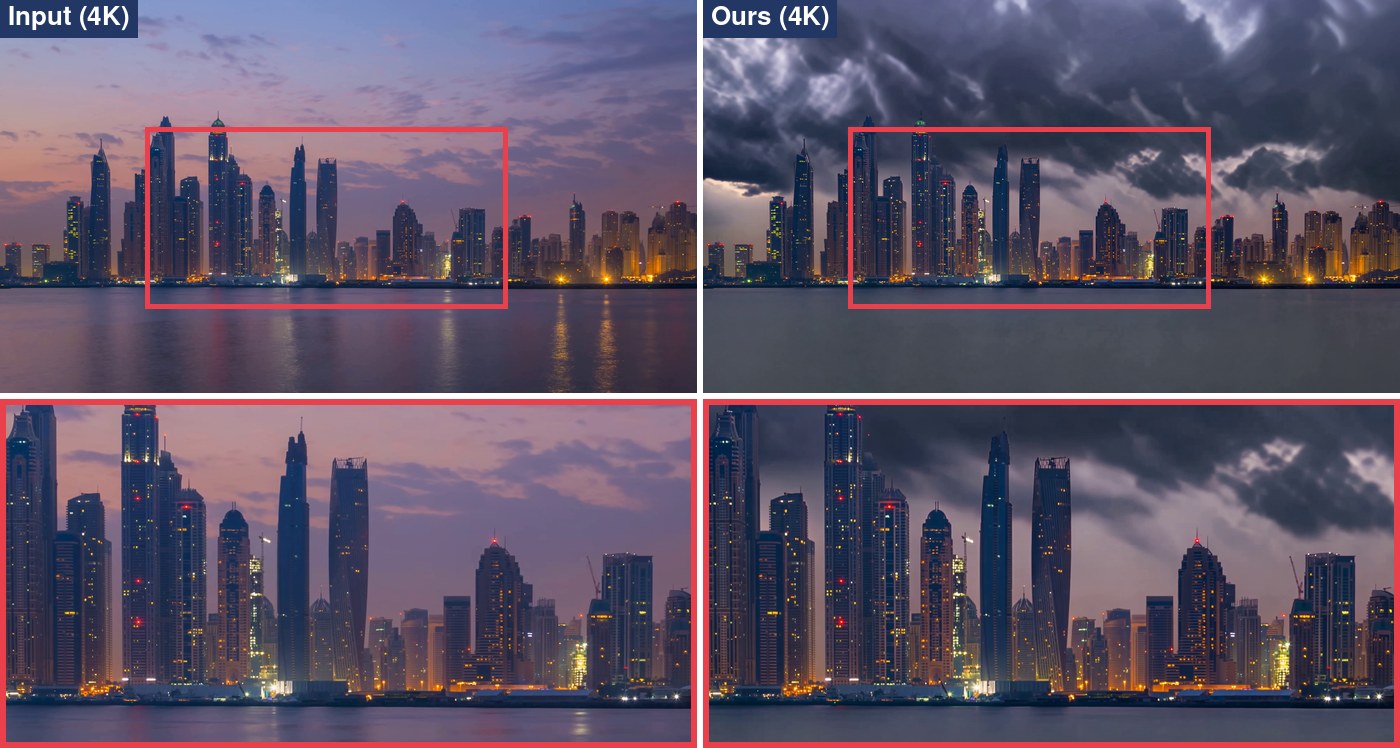}\\[1pt]
    {\footnotesize\itshape ``Bring heavy dark clouds over the city towers.''}
  \end{minipage}\hfill
  \begin{minipage}[t]{0.495\textwidth}\centering
    \includegraphics[width=\linewidth]{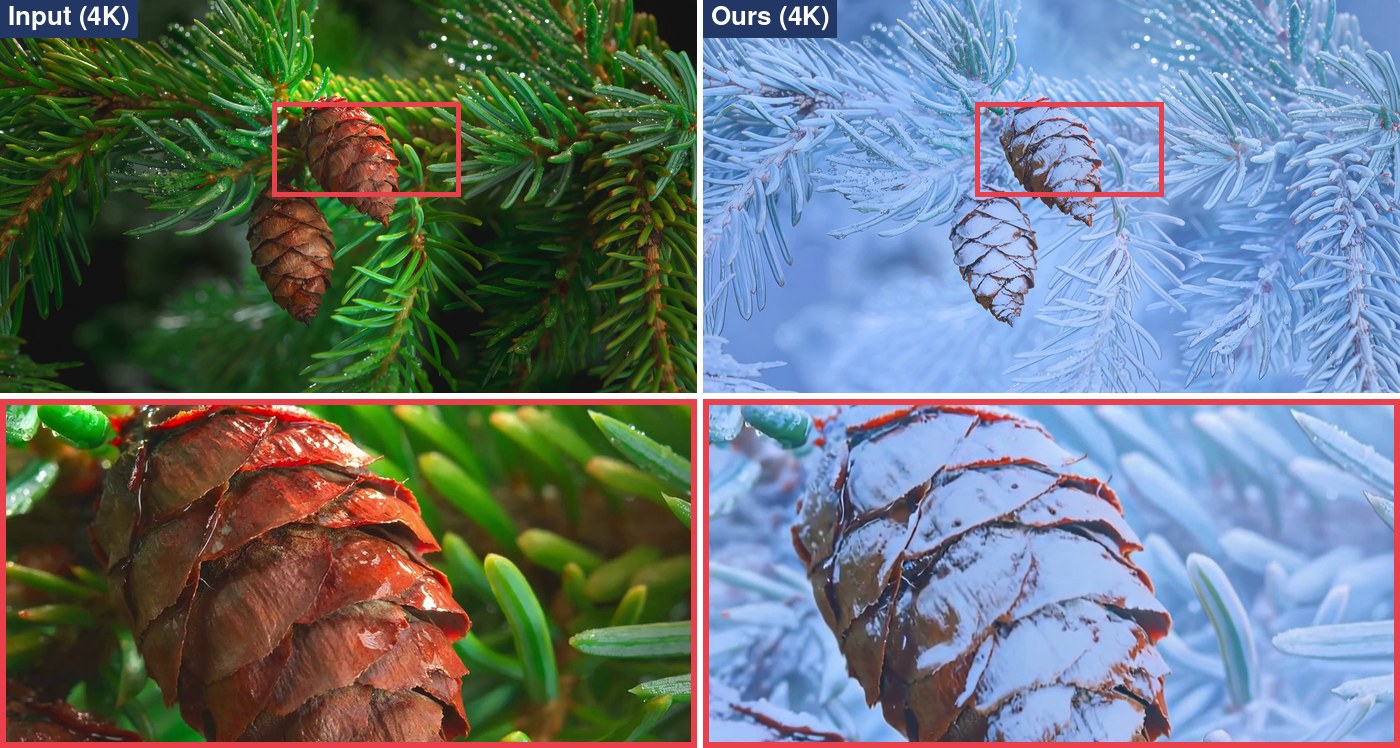}\\[1pt]
    {\footnotesize\itshape ``Dust the pine needles and cones with frost and light snow in cold blue light.''}
  \end{minipage}
  \\[6pt]
  \begin{minipage}[t]{0.495\textwidth}\centering
    \includegraphics[width=\linewidth]{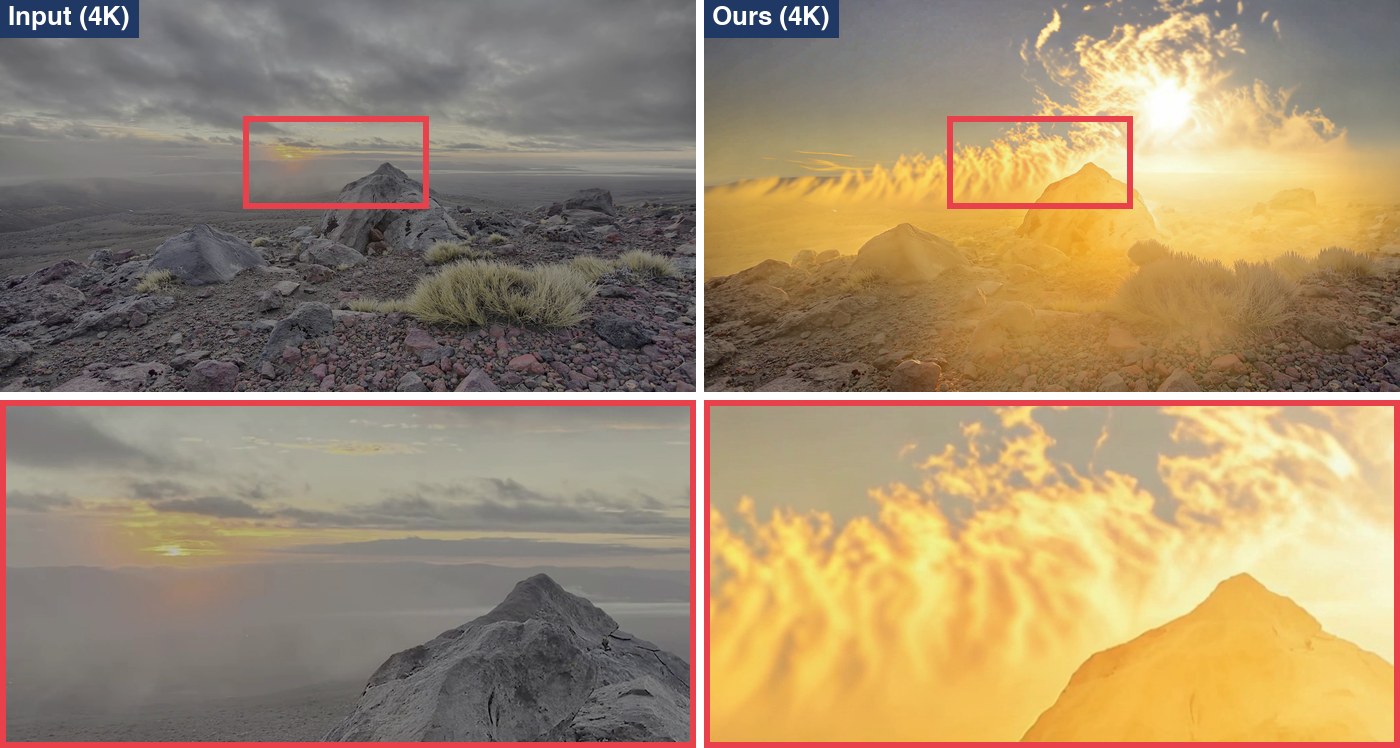}\\[1pt]
    {\footnotesize\itshape ``Make the air above the rocks wavy from strong summer heat, with bright golden sunlight.''}
  \end{minipage}\hfill
  \begin{minipage}[t]{0.495\textwidth}\centering
    \includegraphics[width=\linewidth]{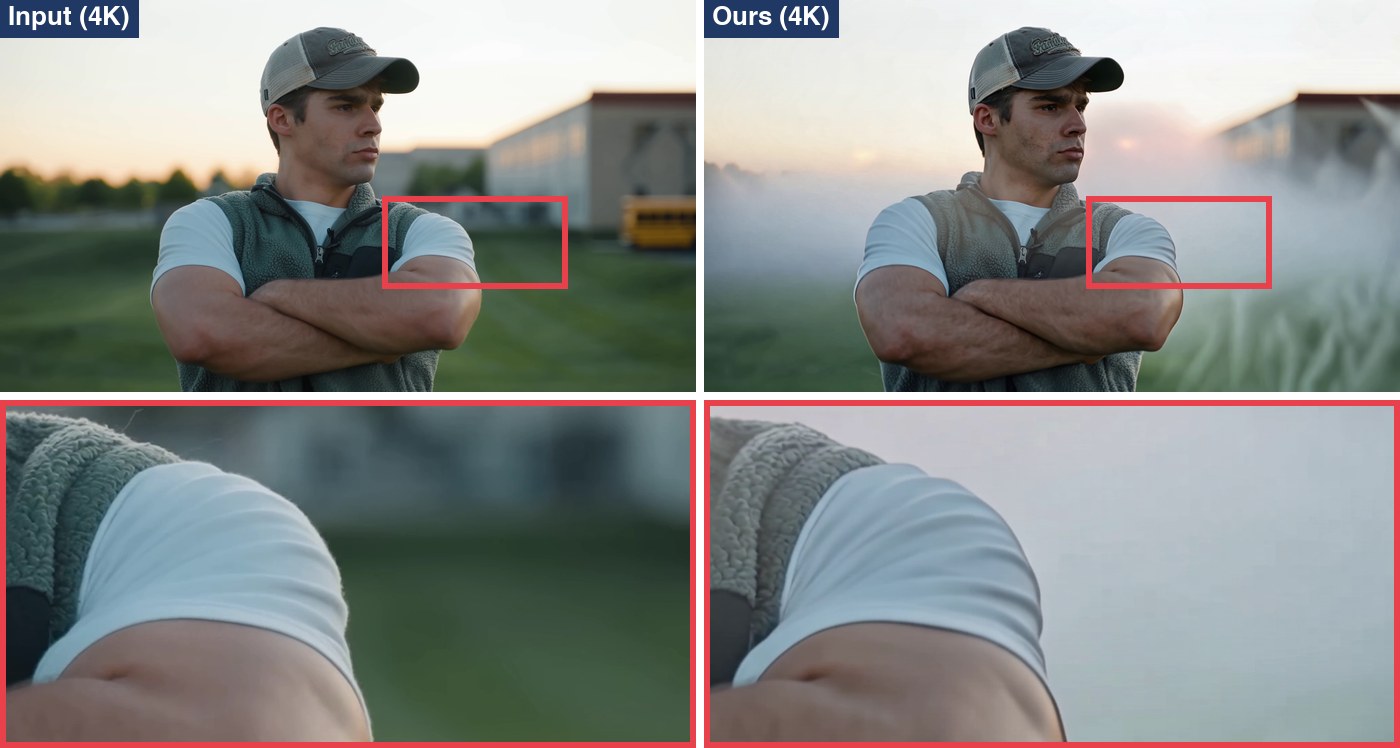}\\[1pt]
    {\footnotesize\itshape ``Add thick fog in the soft sunset light, with gray mist over the grass and trees.''}
  \end{minipage}

  \caption{\textbf{Additional results: weather edits (2/2).} Input and our output at 4K, with native-resolution zoom-ins of the red box below.}
  \label{fig:supp_gallery_weather_2}
\end{figure*}

\begin{figure*}[p]
  \centering
  \begin{minipage}[t]{0.495\textwidth}\centering
    \includegraphics[width=\linewidth]{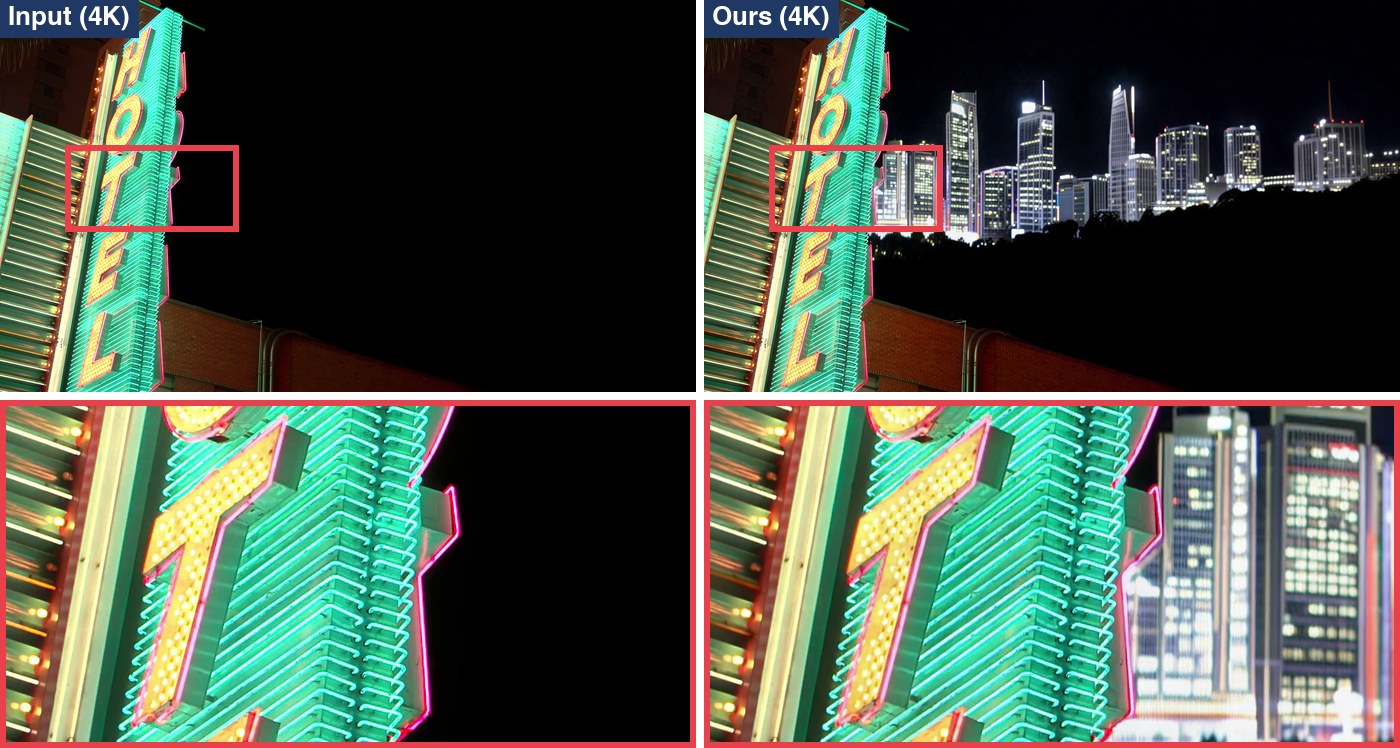}\\[1pt]
    {\footnotesize\itshape ``Replace the black sky behind the hotel sign with a city skyline at night.''}
  \end{minipage}\hfill
  \begin{minipage}[t]{0.495\textwidth}\centering
    \includegraphics[width=\linewidth]{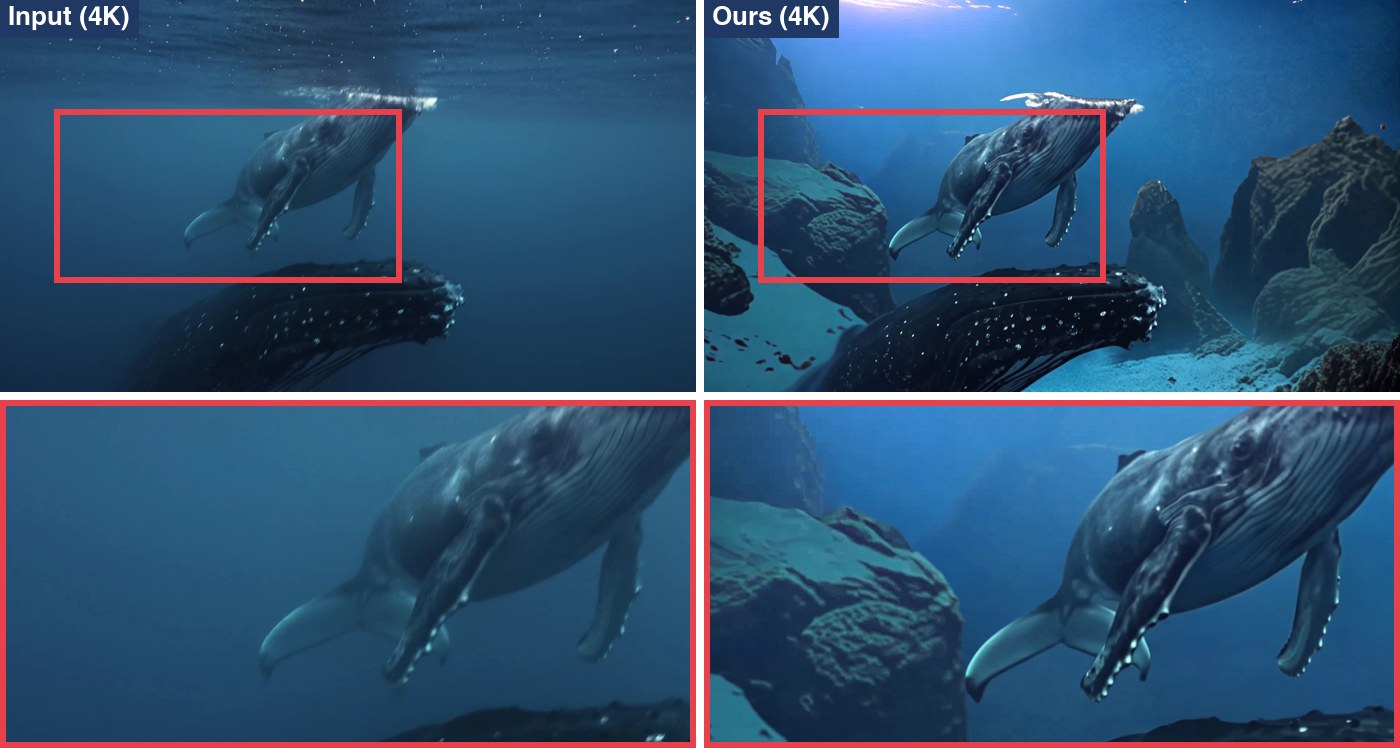}\\[1pt]
    {\footnotesize\itshape ``Put the whales in a deep underwater canyon.''}
  \end{minipage}
  \\[6pt]
  \begin{minipage}[t]{0.495\textwidth}\centering
    \includegraphics[width=\linewidth]{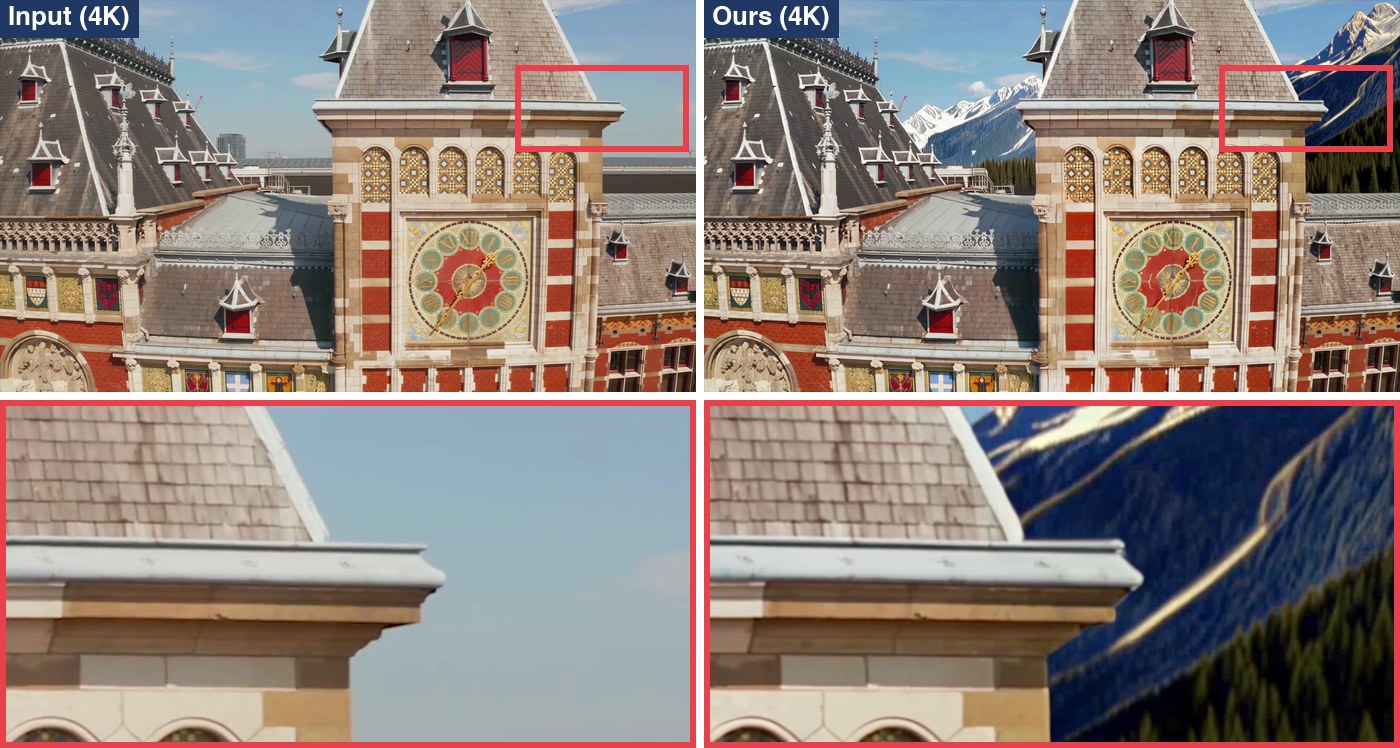}\\[1pt]
    {\footnotesize\itshape ``Set the clock tower against snowy mountains.''}
  \end{minipage}\hfill
  \begin{minipage}[t]{0.495\textwidth}\centering
    \includegraphics[width=\linewidth]{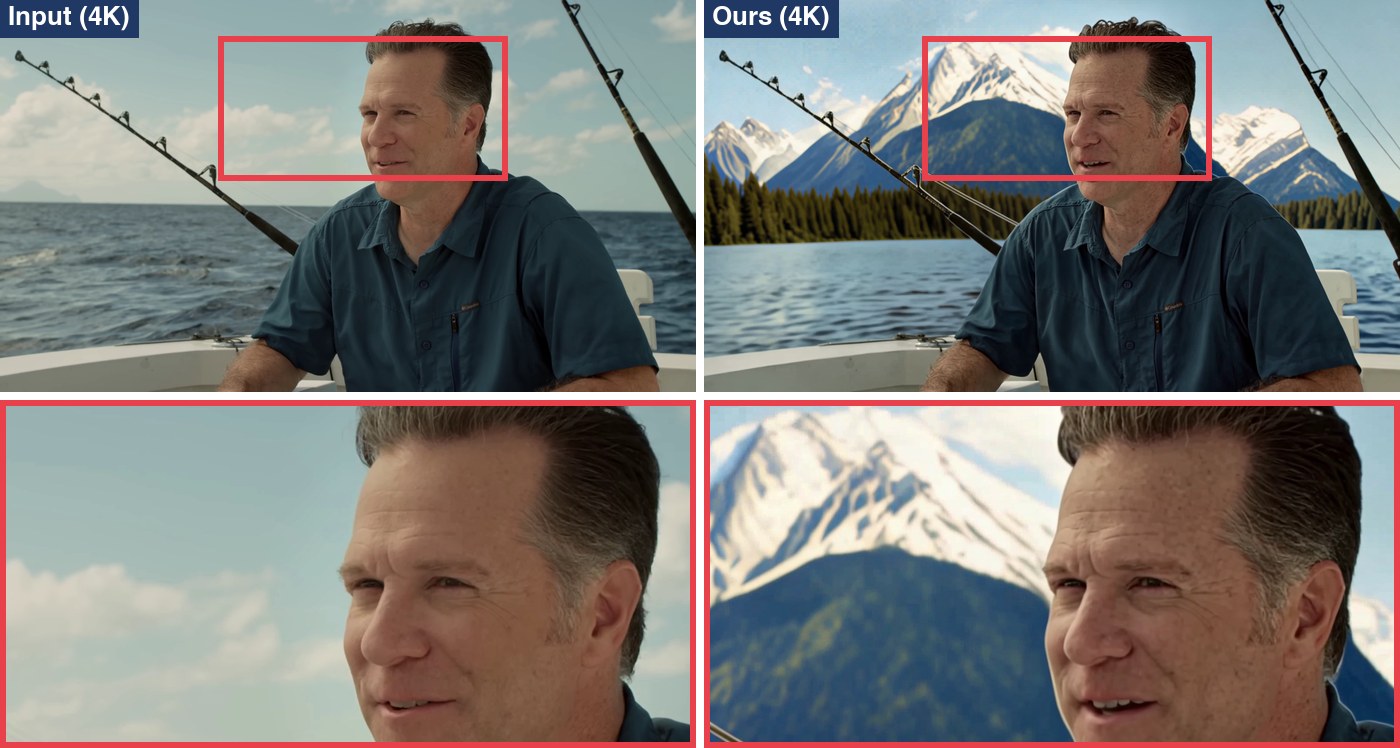}\\[1pt]
    {\footnotesize\itshape ``Swap the open sea for a lake below snowy mountains.''}
  \end{minipage}
  \\[6pt]
  \begin{minipage}[t]{0.495\textwidth}\centering
    \includegraphics[width=\linewidth]{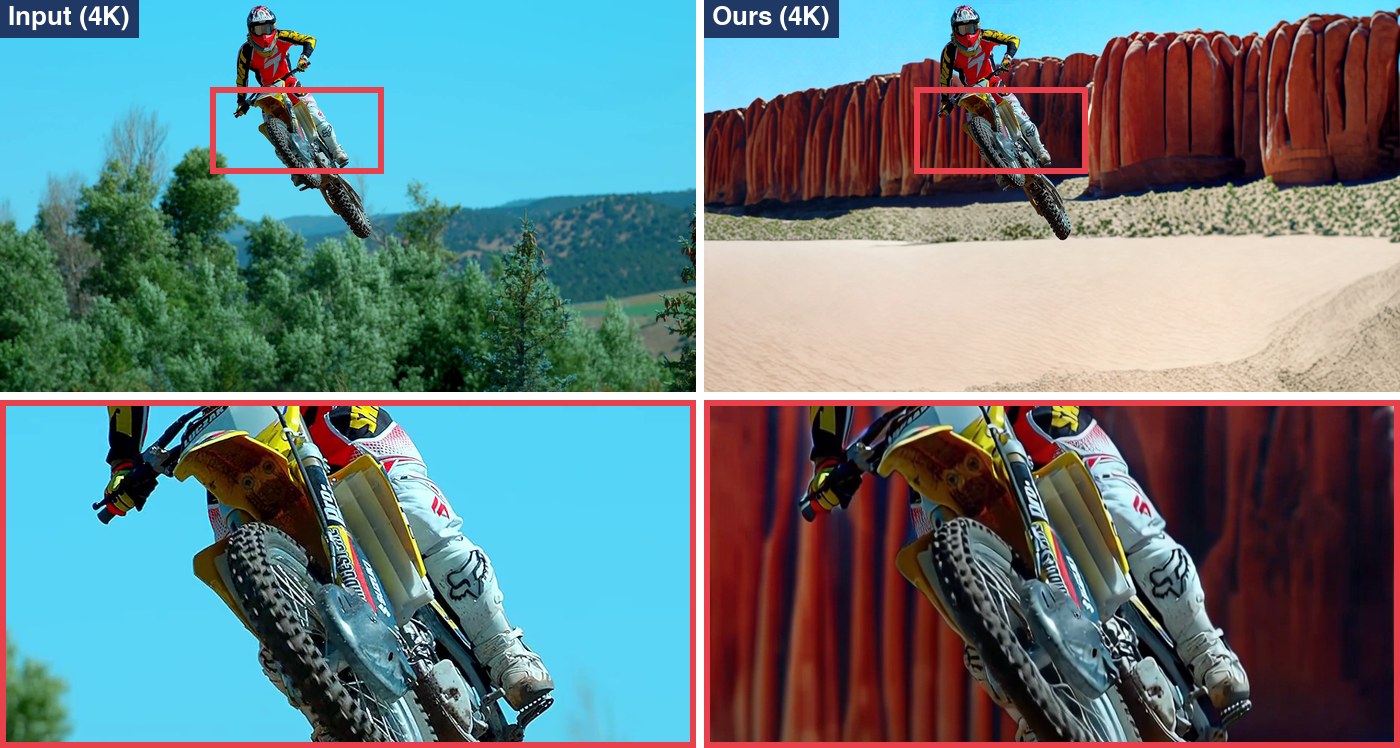}\\[1pt]
    {\footnotesize\itshape ``Move the motocross jump into a red rock desert canyon.''}
  \end{minipage}\hfill
  \begin{minipage}[t]{0.495\textwidth}\centering
    \includegraphics[width=\linewidth]{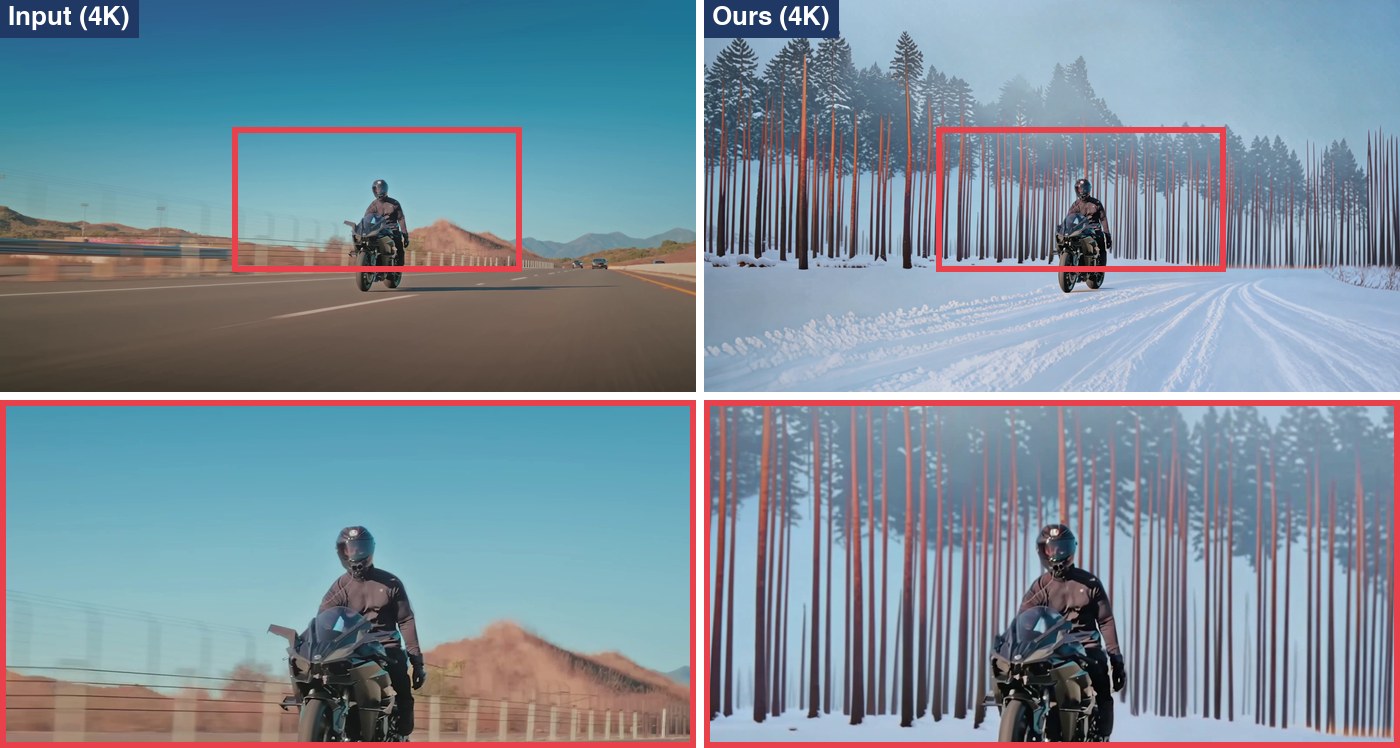}\\[1pt]
    {\footnotesize\itshape ``Place the rider on a snowy road through a pine forest.''}
  \end{minipage}

  \caption{\textbf{Additional results: background edits (1/2).} Input and our output at 4K, with native-resolution zoom-ins of the red box below.}
  \label{fig:supp_gallery_background_1}
\end{figure*}

\begin{figure*}[p]
  \centering
  \begin{minipage}[t]{0.495\textwidth}\centering
    \includegraphics[width=\linewidth]{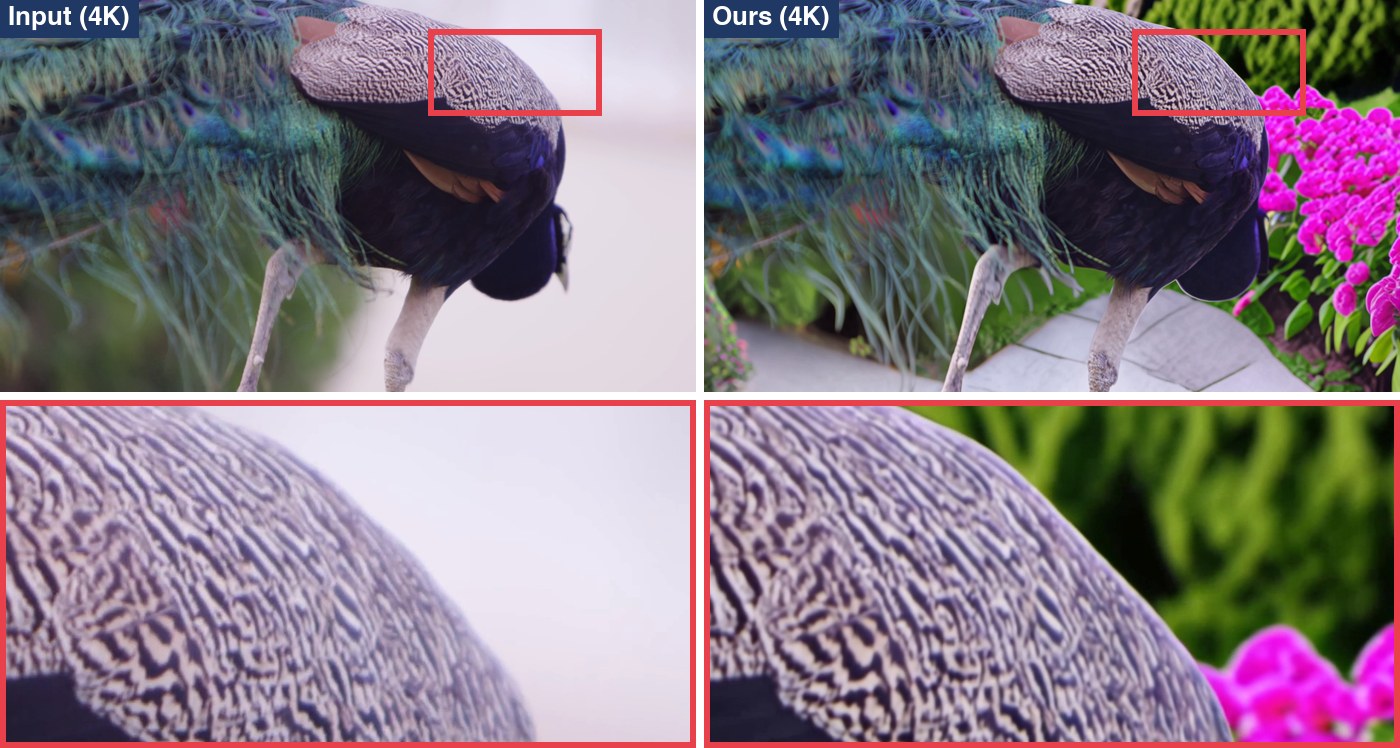}\\[1pt]
    {\footnotesize\itshape ``Change the background to a garden with pink flowers and a stone path.''}
  \end{minipage}\hfill
  \begin{minipage}[t]{0.495\textwidth}\centering
    \includegraphics[width=\linewidth]{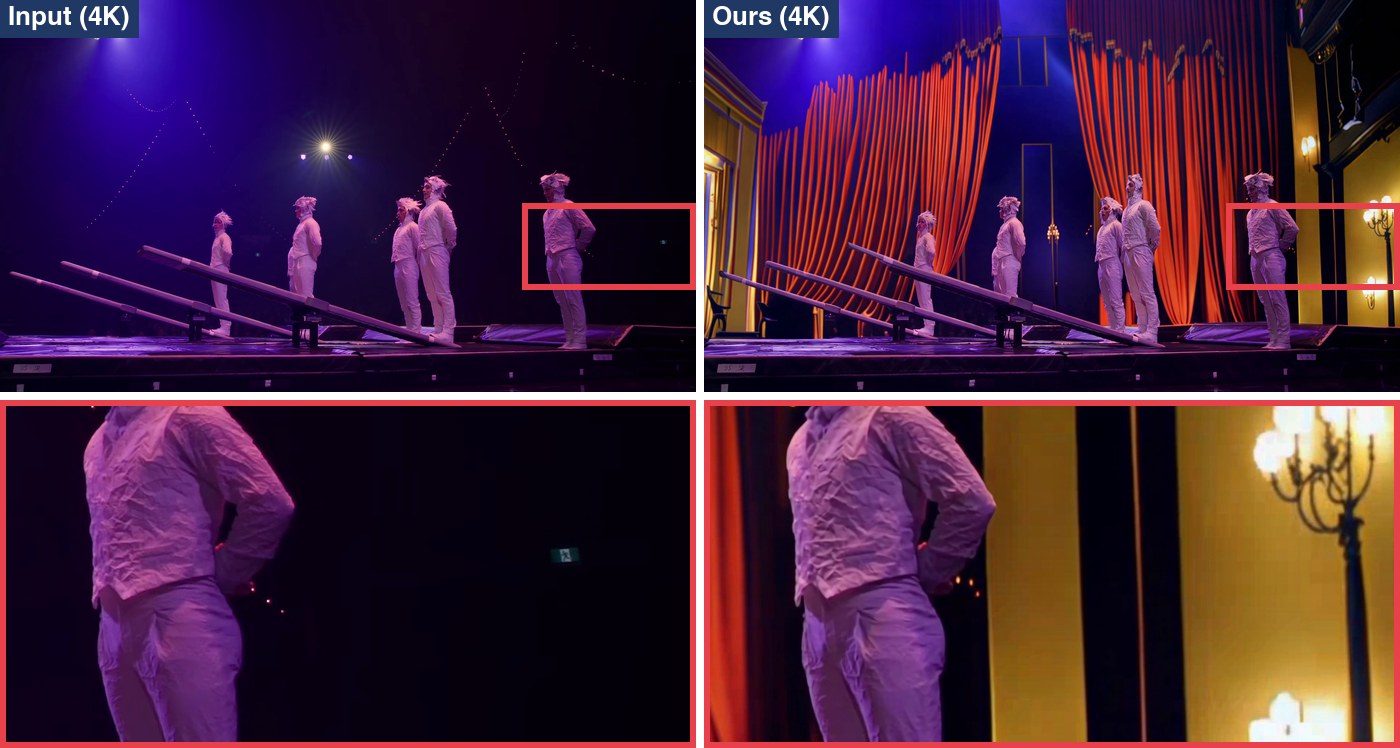}\\[1pt]
    {\footnotesize\itshape ``Stage the performers in front of red theater curtains and gold walls.''}
  \end{minipage}
  \\[6pt]
  \begin{minipage}[t]{0.495\textwidth}\centering
    \includegraphics[width=\linewidth]{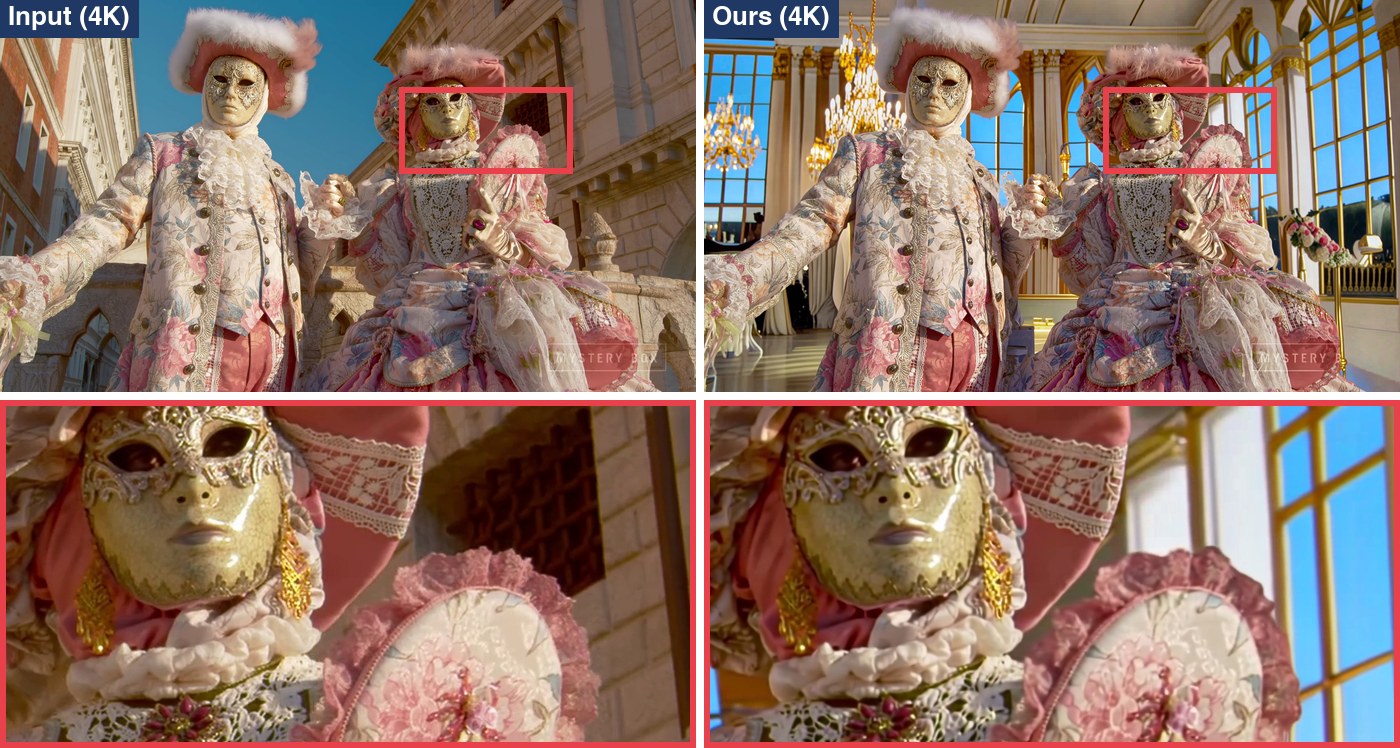}\\[1pt]
    {\footnotesize\itshape ``Bring the two masked figures into a ballroom with tall windows and gold chandeliers.''}
  \end{minipage}\hfill
  \begin{minipage}[t]{0.495\textwidth}\centering
    \includegraphics[width=\linewidth]{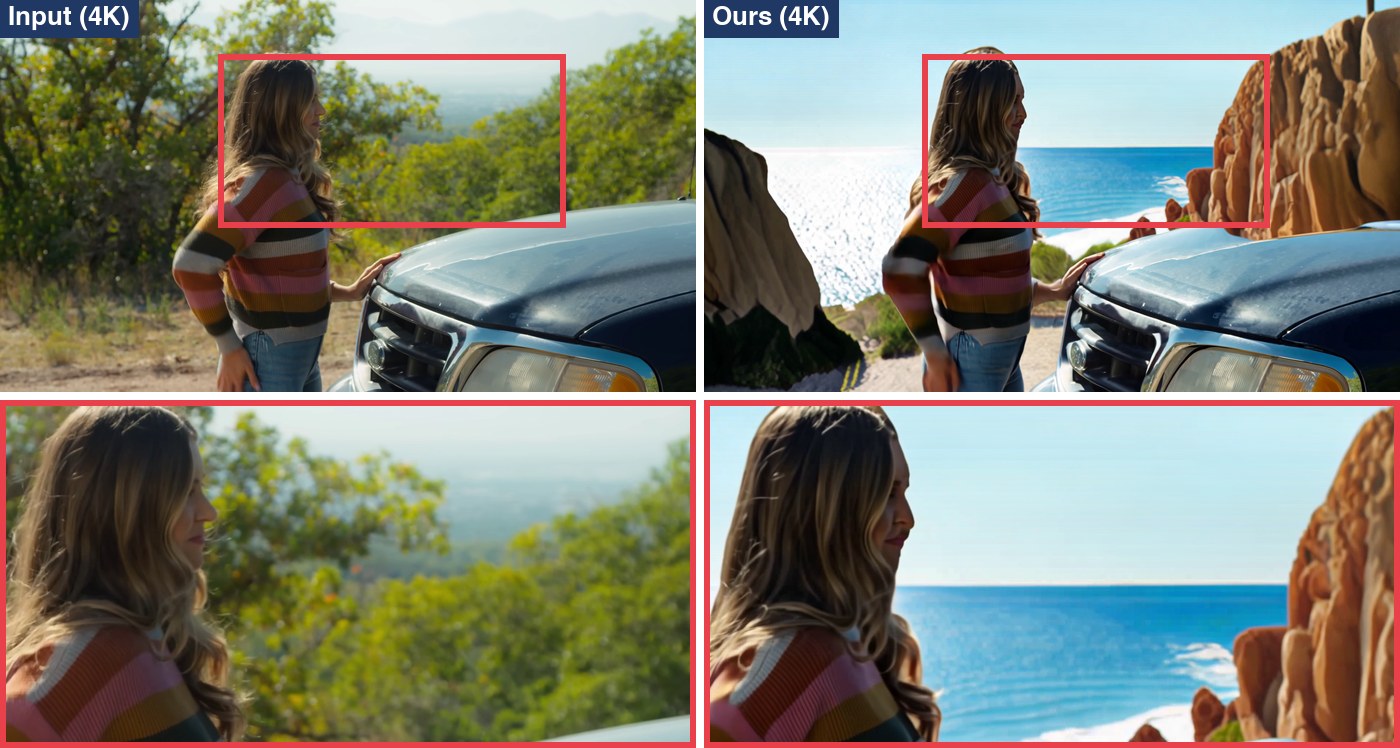}\\[1pt]
    {\footnotesize\itshape ``Swap the bushes for a rocky coast and the blue sea.''}
  \end{minipage}
  \\[6pt]
  \begin{minipage}[t]{0.495\textwidth}\centering
    \includegraphics[width=\linewidth]{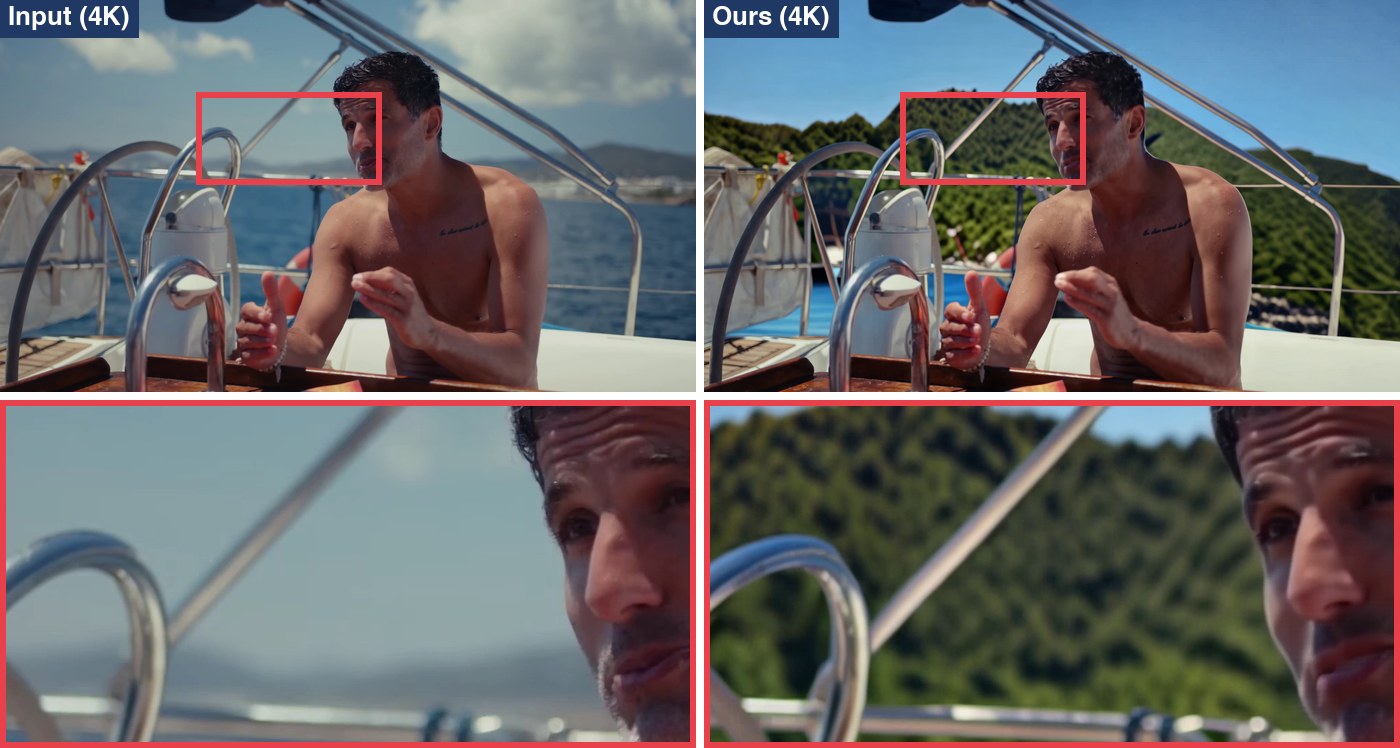}\\[1pt]
    {\footnotesize\itshape ``Put a sunny tropical sea with light blue water and green hills in the background.''}
  \end{minipage}\hfill
  \begin{minipage}[t]{0.495\textwidth}\centering
    \includegraphics[width=\linewidth]{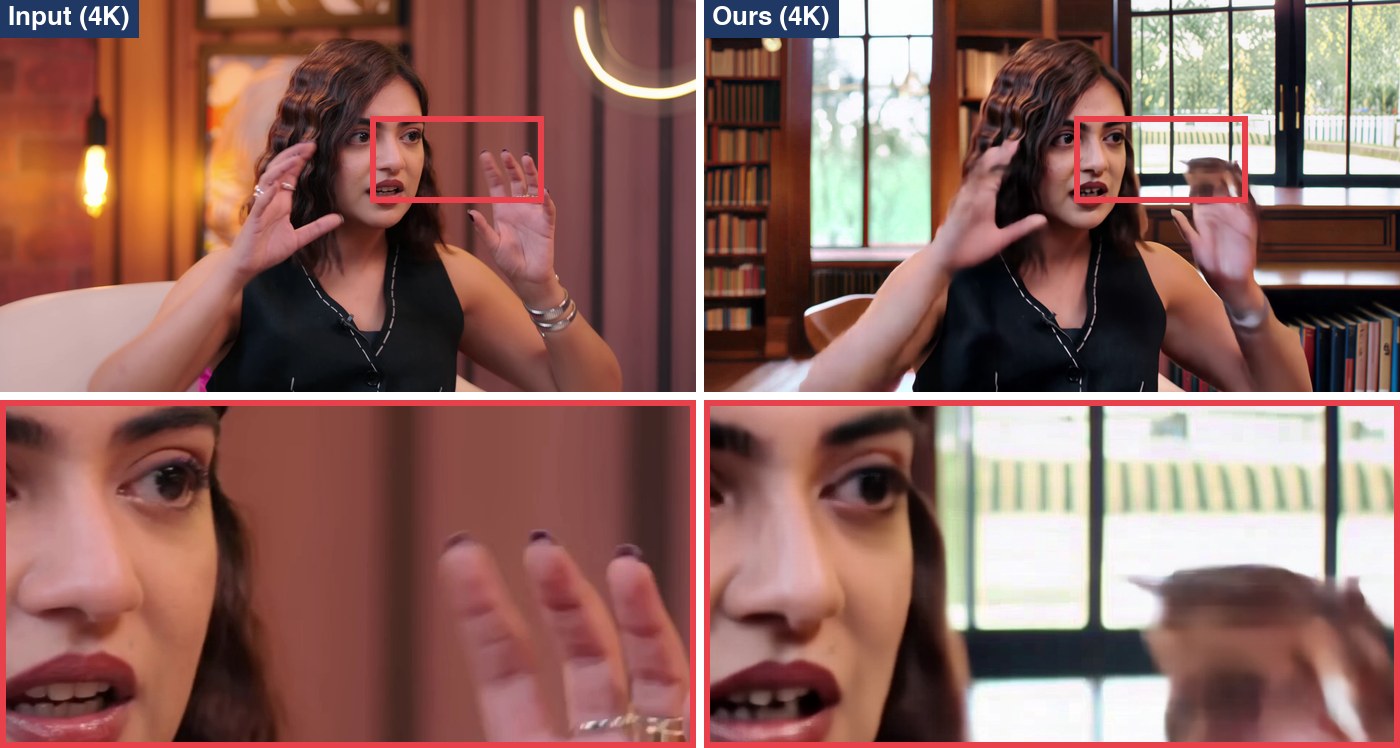}\\[1pt]
    {\footnotesize\itshape ``Replace the background with a warm library with tall wooden bookshelves and soft morning light through the windows.''}
  \end{minipage}

  \caption{\textbf{Additional results: background edits (2/2).} Input and our output at 4K, with native-resolution zoom-ins of the red box below.}
  \label{fig:supp_gallery_background_2}
\end{figure*}

\clearpage

\begin{figure*}[p]
  \centering
  \includegraphics[width=0.88\textwidth]{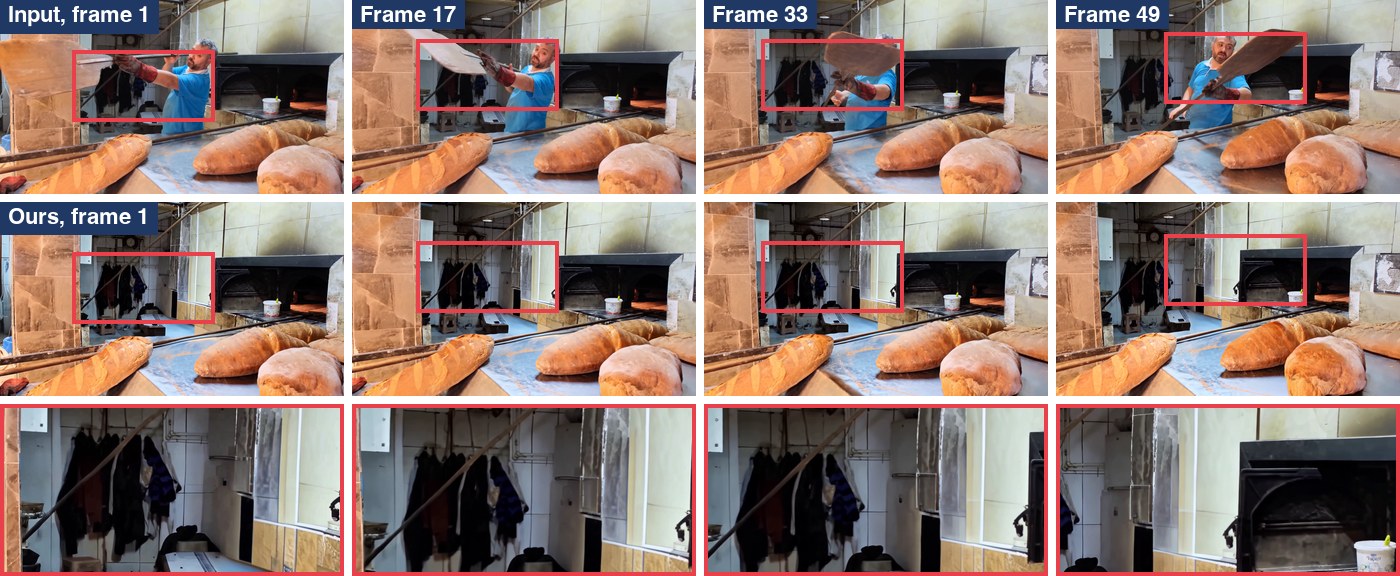}\\[1pt]
  {\footnotesize Remove. \itshape ``Make the person disappear and fill in the background.''}\\[8pt]
  \includegraphics[width=0.88\textwidth]{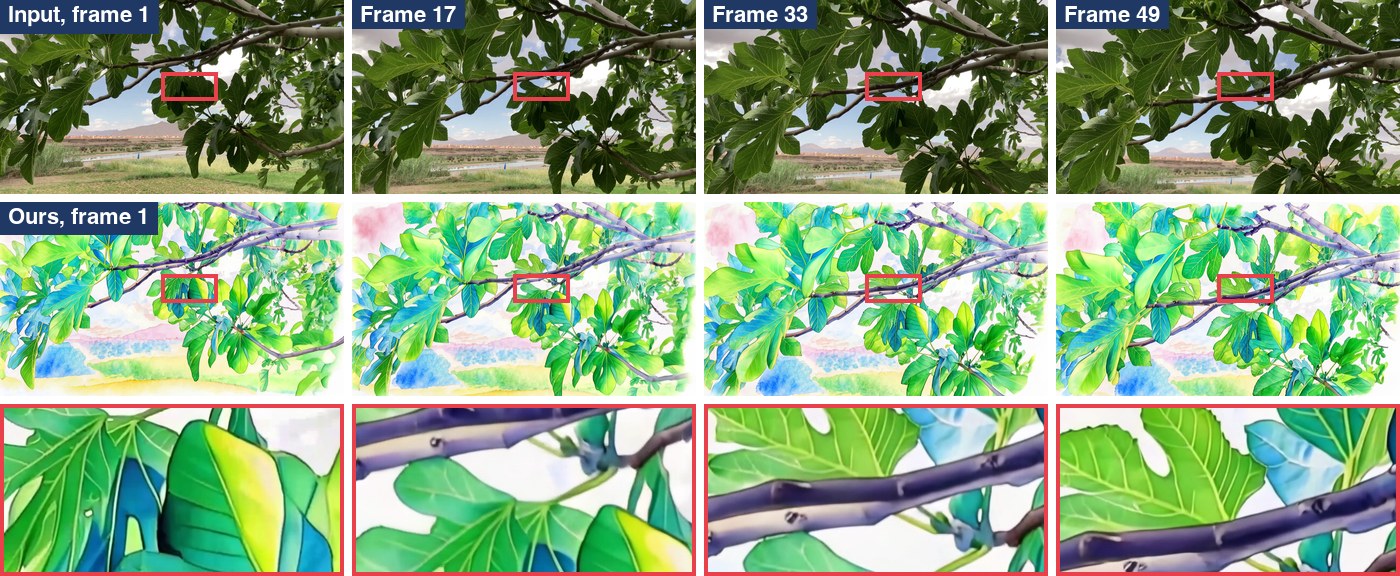}\\[1pt]
  {\footnotesize Style. \itshape ``Give the video a watercolor look.''}
  \caption{\textbf{Additional results: videos with large motion (1/2).} Clips of the same pool with large camera or object motion. Input (top) and our output (middle) at frames 1, 17, 33 and 49 of 49, with native-resolution zoom-ins of our output (bottom). For add and remove edits, the red box follows the edited region. For the other edits, it stays fixed in the frame.}
  \label{fig:supp_motion_1}
\end{figure*}

\begin{figure*}[p]
  \centering
  \includegraphics[width=0.88\textwidth]{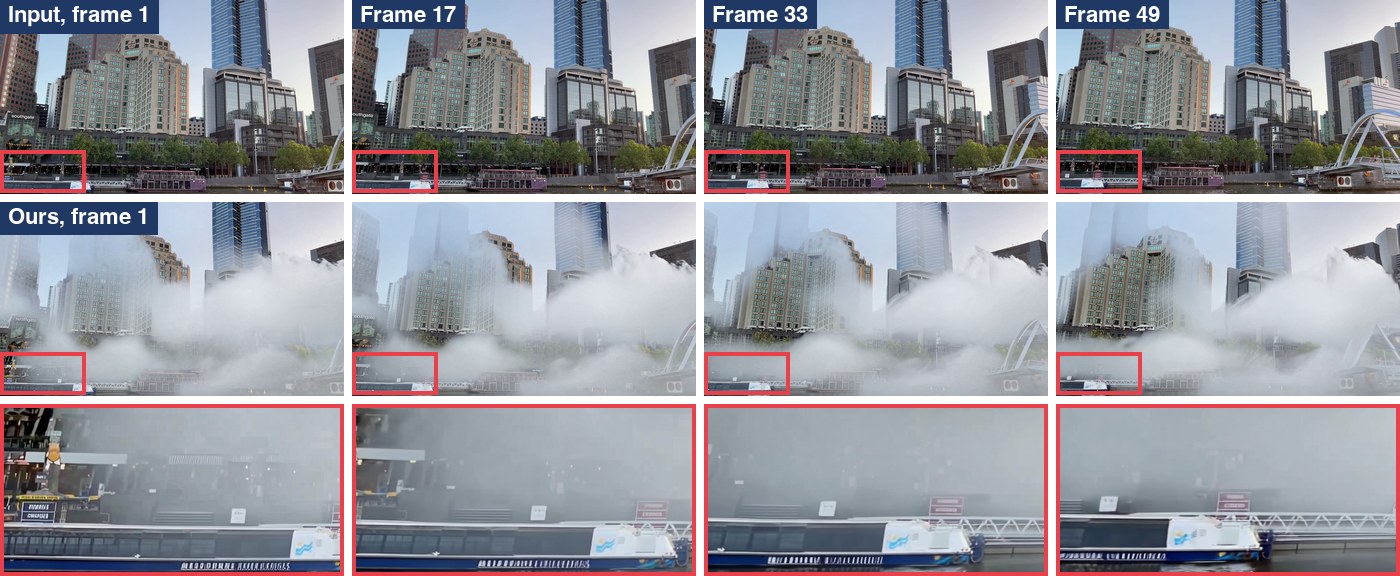}\\[1pt]
  {\footnotesize Weather. \itshape ``Surround the tall city buildings with dense fog and thick white mist.''}
  \caption{\textbf{Additional results: videos with large motion (2/2).} Input (top) and our output (middle) at frames 1, 17, 33 and 49 of 49, with native-resolution zoom-ins of our output (bottom). For add and remove edits, the red box follows the edited region. For the other edits, it stays fixed in the frame.}
  \label{fig:supp_motion_2}
\end{figure*}

\begin{figure*}[p]
  \centering
  \includegraphics[width=0.88\textwidth]{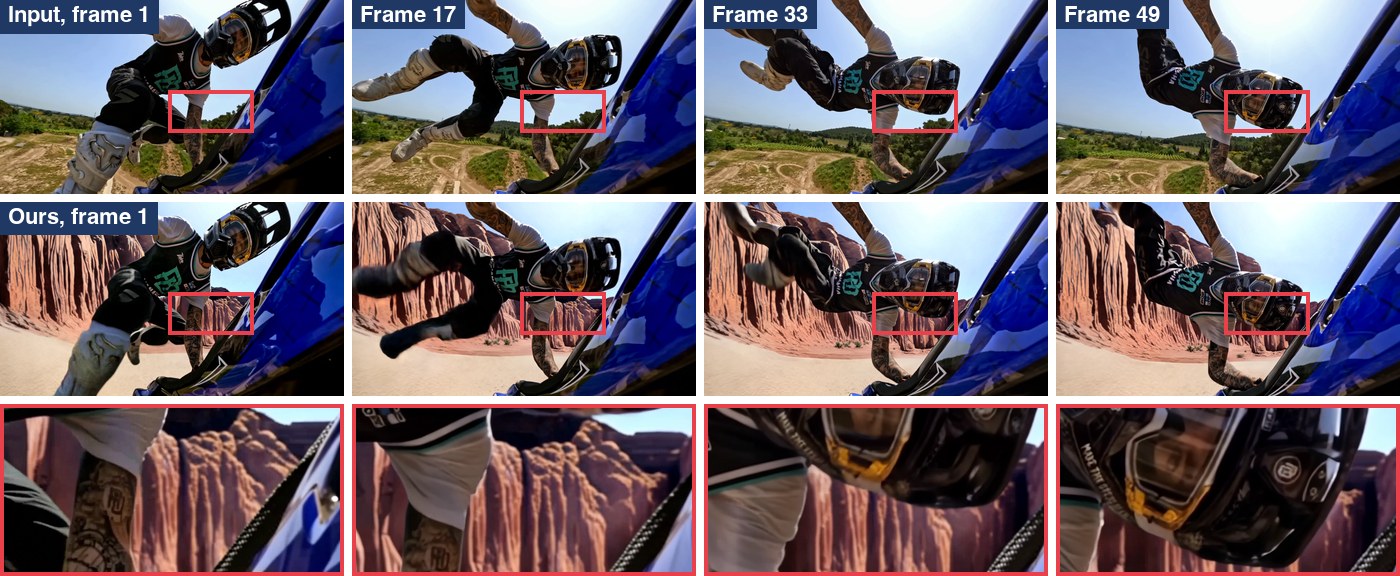}\\[1pt]
  {\footnotesize\itshape ``Change the background to a sunny canyon with tall red rock walls and light brown sand.''}
  \caption{\textbf{Failure case: large motion.} Input (top), output (middle) and native-resolution zoom-ins (bottom) at frames 1, 17, 33 and 49. The new backdrop follows the camera, but the rider's light legs and boots turn dark and smeared where motion is largest.}
  \label{fig:supp_failure_motion}
\end{figure*}

\end{document}